\documentclass{article}
\usepackage{array}
\usepackage{tabularx}
\newcolumntype{Y}{>{\raggedright\arraybackslash}X}
\usepackage[authoryear,sort&compress,round]{natbib}
\setcitestyle{citesep={,}}
\usepackage[preprint]{agibot_enerverse}

\usepackage{amsmath,amsfonts,bm}

\def\1{\bm{1}}

\DeclareMathAlphabet{\mathsfit}{\encodingdefault}{\sfdefault}{m}{sl}
\SetMathAlphabet{\mathsfit}{bold}{\encodingdefault}{\sfdefault}{bx}{n}

\usepackage[utf8]{inputenc}
\usepackage[T1]{fontenc}

\usepackage{amsmath}
\usepackage{amssymb}
\usepackage{amsfonts}
\usepackage{amsthm}
\usepackage{mathtools}
\usepackage{mathrsfs}

\usepackage{graphicx}
\usepackage{booktabs}
\usepackage{multirow}
\usepackage{array}
\usepackage{makecell}
\usepackage{colortbl}
\usepackage{arydshln}

\usepackage{xcolor}
\usepackage{pifont}

\usepackage{subcaption}
\usepackage{wrapfig}

\usepackage{algorithm}
\usepackage{algorithmic}
\renewcommand{\algorithmicrequire}{\textbf{Input}}
\renewcommand{\algorithmicensure}{\textbf{Output}}

\usepackage{microtype}
\usepackage{nicefrac}
\usepackage{enumitem}
\usepackage{needspace}
\usepackage{csquotes}

\usepackage{tikz}
\usetikzlibrary{
    shapes,
    arrows.meta,
    positioning,
    calc,
    fit,
    backgrounds
}

\usepackage{tcolorbox}

\usepackage{hyperref}
\usepackage{url}

\usepackage[capitalize,noabbrev]{cleveref}
\crefname{equation}{Eq.}{Eqs.}
\renewcommand{\eqref}[1]{\textup{(\ref{#1})}}

\newtheorem{theorem}{Theorem}[section]
\newtheorem{lemma}[theorem]{Lemma}
\newtheorem{proposition}[theorem]{Proposition}
\newtheorem{corollary}[theorem]{Corollary}

\theoremstyle{definition}

\newtheorem{assumption}[theorem]{Assumption}

\theoremstyle{remark}

\definecolor{cvprblue}{RGB}{0,102,204}
\definecolor{graybg}{gray}{0.9}

\newif\ifshowrevisions
\showrevisionsfalse
\definecolor{revisionblue}{RGB}{25,64,155}
\definecolor{feedbackpurple}{RGB}{113,39,133}
\newcommand{\rev}[1]{{\ifshowrevisions\color{revisionblue}\fi#1}}
\newenvironment{revision}{\begingroup\ifshowrevisions\color{revisionblue}\fi}{\endgroup}
\newcommand{\newrev}[1]{{\ifshowrevisions\color{feedbackpurple}\fi#1}}
\newenvironment{newrevision}{\begingroup\ifshowrevisions\color{feedbackpurple}\fi}{\endgroup}
\definecolor{cycleteal}{RGB}{0,104,100}

\newenvironment{cyclerevision}{\begingroup\ifshowrevisions\color{cycleteal}\fi}{\endgroup}
\definecolor{polishbrown}{RGB}{113,59,20}
\newcommand{\polishrev}[1]{{\ifshowrevisions\color{polishbrown}\fi#1}}
\newenvironment{polishrevision}{\begingroup\ifshowrevisions\color{polishbrown}\fi}{\endgroup}
\usepackage{tabularx}
\usepackage{longtable}
\newcolumntype{P}[1]{>{\raggedright\arraybackslash}p{#1}}

\fancypagestyle{firststyle}{%
  \fancyhf{}
  \fancyhead[L]{%
    \hspace{-5pt}%
    \includegraphics[width=120pt]{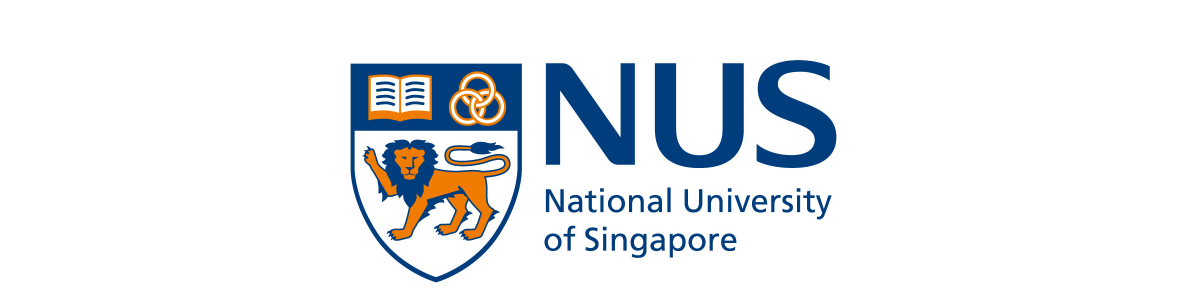}%
  }
  \fancyfoot[C]{\thepage}
  \renewcommand{\headrulewidth}{0pt}
  \renewcommand{\footrulewidth}{0pt}
}
\newcommand{\codeurl}{https://github.com/thos314/LIFT}
\title{Shaping Gradient Feedback through\\Parameter Interventions for Language Model Pretraining}
\author{%
 Hanzhen Zhao$^{1}$\quad Anji Liu$^{1}$\quad Pan Zhou$^{2}$\quad Shuicheng Yan$^{1}$\\[3pt]
 {\normalfont\normalsize $^{1}$School of Computing, National University of Singapore}\\
 {\normalfont\normalsize $^{2}$School of Computing and Information Systems, Singapore Management University}\\[3pt]
 {\normalfont\normalsize\href{\codeurl}{Code repository}}%
}
\RemoveFromHook{begindocument}[agibot_enerverse]
\AtBeginDocument{%
  \newgeometry{left=2.5cm,right=2.5cm,top=2.5cm,bottom=2.5cm,
    headheight=12pt,headsep=25pt,footskip=30pt}%
}
\makeatletter
\renewcommand{\@notice}{}
\makeatother
\crefname{section}{Section}{Sections}
\Crefname{section}{Section}{Sections}
\crefname{subsection}{Section}{Sections}
\Crefname{subsection}{Section}{Sections}
\crefname{subsubsection}{Section}{Sections}
\Crefname{subsubsection}{Section}{Sections}
\crefname{figure}{Figure}{Figures}
\Crefname{figure}{Figure}{Figures}
\hypersetup{pdftitle={LIFT Shaping Gradient Feedback through Parameter Interventions for Language Model Pretraining},
 pdfauthor={Hanzhen Zhao, Anji Liu, Pan Zhou, Shuicheng Yan},colorlinks=true,linkcolor=cvprblue,citecolor=cvprblue,urlcolor=cvprblue}

\begin{document}
\maketitle
\thispagestyle{firststyle}
\begin{abstract}
\begin{cyclerevision}
\polishrev{Language model pretraining requires learning predictive relationships beyond those already represented by the current parameters. We study how parameter geometry affects the corrective signals returned by subsequent batches. We introduce LIFT, an adaptive parameter intervention that couples spectral redistribution with bounded radial compensation after a base optimizer step. In a streaming model with two independently trained matrices and correlated inputs, we show that small interventions strengthen the next gradient's corrective projection per unit remaining error when covariance interference is controlled. This gain leads to a larger fractional error reduction after a joint SGD step on the next batch. Our analysis retains the change in the residual and the variability of the batch gradient. Moreover, it permits different recovery errors across responses. An initially zero response can benefit from the next update even when the intervention leaves its current prediction unchanged. We also establish immediate prediction benefits and compare finite sample test risk under a stable fitting map. In six C4 pretraining comparisons, LIFT lowers training and validation loss with Muon as the common base optimizer. The models include five dense configurations from 130M to 1.3B parameters and a MoE with 3.65B total and 1.10B active parameters per token.}
\end{cyclerevision}
\end{abstract}

\section{Introduction}
\label{sec:introduction}

\begin{revision}
\polishrev{Language model pretraining aims to learn predictive structure that transfers from training tokens to unseen data. Under a fixed compute budget, a model needs to acquire patterns beyond those that already dominate its predictions. These patterns can be learned at different rates. Frequent or strongly expressed relationships may be learned early, while other predictive relationships remain incomplete. Analyses of deep linear networks and feature learning describe such differences in learning dynamics \citep{saxe2014exact,allenzhu2023towards}. Therefore, we ask whether we can help a model use subsequent data to learn predictive structure that its current parameters express only weakly.}

\polishrev{The current parameters influence how a training example becomes a learning signal. Through the chain rule, neighboring matrices transform forward activations and backward errors before they enter a parameter gradient. The same matrices determine how an update changes prediction. Therefore, a parameter structure that primarily expresses previously learned patterns can make other predictive relationships difficult to acquire, even when later batches contain relevant evidence. This creates feedback between the patterns already represented and those that subsequent updates can learn. We investigate whether changing the parameter geometry can improve this process. However, small parameter directions can carry sampling fluctuations or label noise as well as useful signal. Any intervention must be assessed by its effect on prediction.}

\polishrev{One way to address uneven learning is to redistribute the optimizer's updates. For example, Muon approximately normalizes the singular amplitudes of matrix updates, allowing less dominant update directions to contribute \citep{jordan2024muon,liu2025muon}. We consider the parameter matrices through which the next gradient is formed and its update reaches the output. Small parameter amplitudes can limit the effect of an update even after its singular amplitudes have been normalized. Therefore, we study when adapting the parameter spectrum improves the response to predictive relationships that remain incomplete.}

\end{revision}
\begin{cyclerevision}
\polishrev{First, we analyze this feedback in a streaming model with correlated inputs and two independently trained matrices. Under a condition that controls covariance interference, a small parameter intervention increases the next gradient's projection onto a fixed direction that corrects a weak response, measured per unit remaining error. We then show that the next batch removes a larger fraction of this error after a joint SGD step. Both results retain the change in the residual caused by the intervention, and the next step comparison includes sampling variability. Moreover, when a current response is zero, the intervention can leave its prediction unchanged while improving its next learning step. This distinguishes a benefit to subsequent learning from an immediate prediction gain. In the same model, we also establish immediate prediction benefits under partial recovery and compare test risk under a stable fitting map.}
\end{cyclerevision}
\begin{cyclerevision}

\polishrev{Second, we use this transmission perspective to design \emph{LIFT}, an adaptive intervention after an ordinary optimizer step. LIFT couples a cubic transformation of relative spectral energy with a budget for radial compensation. This joint map supports less dominant positive directions while keeping the radial displacement below both the task update and a reference scale set by weight decay. Therefore, its compensation adapts to the current update without a prescribed fraction for each matrix. A shared schedule allows predictive structure to develop before introducing the intervention and reducing it toward the end of training. The method uses the actual displacement of the base update and does not require a particular rule for processing gradients.}

\end{cyclerevision}
\begin{cyclerevision}
\polishrev{Third, we evaluate prediction and downstream transfer within fixed pretraining budgets. Our six C4 comparisons include LLaMA models with 130M, 350M, and 1.3B parameters, Qwen2.5-0.5B, Qwen3-0.6B, and a Mixtral style MoE with 3.65B total and approximately 1.10B active parameters per token. With Muon as the common base optimizer, LIFT lowers training and validation loss in every configuration.}
\end{cyclerevision}

% One streaming model; directional gradient feedback and direct/statistical effects.
\section{\newrev{Motivation Through a Parameter and Gradient Feedback Cycle}}
\label{sec:pullback-example}

\begin{newrevision}
A useful data pattern can remain difficult to learn when the current parameters weakly transmit its remaining prediction error to the gradient. We analyze a single two-matrix streaming model. We first follow a complete conditional cycle in Sections~\ref{subsec:feedback-return} and~\ref{subsec:feedback-correction}. A parameter intervention changes the next batch's returned corrective signal, and this signal improves the next prediction correction. We then establish complementary direct prediction and finite-sample risk benefits in Sections~\ref{subsec:pbv4-local-prediction} and~\ref{subsec:pbv4-generalization}, using the same model. The two factors keep separate singular bases throughout the comparisons. Proofs are in Appendix~\ref{app:lift-motivation-proofs}.
\end{newrevision}

\subsection{Data Patterns and a Two-Matrix Learning Problem}
\label{subsec:pbv4-formulation}

\noindent\textbf{Data and prediction.}
Let $\mathbf A^*,\mathbf B^*\in\mathbb R^{d\times d}$ be fixed target parameters. We consider independent data pairs $(\mathbf x,\mathbf y)$ satisfying
\begin{equation}
 \mathbf y=\mathbf B^*\mathbf A^*\mathbf x+\boldsymbol\xi.
\label{eq:pbv4-data}
\end{equation}
Here $\mathbf x\sim\mathcal N(\mathbf0,\boldsymbol\Sigma)$, and $\boldsymbol\xi\sim\mathcal N(\mathbf0,\sigma^2\mathbf I_d)$ is independent of $\mathbf x$, with $\sigma>0$. To give the input covariance a pattern interpretation, fix $\rev{0\le r<d}$ unit vectors $\mathbf u_1,\ldots,\mathbf u_r\in\mathbb R^d$ and positive strengths $\nu_1,\ldots,\nu_r$. For a background variance $\lambda_0>0$, set
\begin{equation}
 \boldsymbol\Sigma
 =\lambda_0\mathbf I_d
  +\sum_{k=1}^{r}\nu_k\mathbf u_k\mathbf u_k^\top.
\label{eq:pbv4-covariance}
\end{equation}
This distribution can be generated by $\mathbf x=\sqrt{\lambda_0}\mathbf z_0+\sum_{k=1}^{r}\sqrt{\nu_k}z_k\mathbf u_k$, where $\mathbf z_0\sim\mathcal N(\mathbf0,\mathbf I_d)$ and the $z_k\sim\mathcal N(0,1)$ are mutually independent. Each latent factor adds variation along a fixed input pattern. The vectors $\mathbf u_k$ may overlap, so the covariance can be dense. Their strengths describe input energy. Their predictive relevance also depends on the target responses $\mathbf B^*\mathbf A^*\mathbf u_k$. The remaining, lower-energy input subspace may carry useful predictive relationships as well.

We train two independent parameters $\mathbf A,\mathbf B\in\mathbb R^{d\times d}$ using the prediction $\mathbf B\mathbf A\mathbf x$. Our objective is the population risk $f(\mathbf A,\mathbf B)=\mathbb E_{(\mathbf x,\mathbf y)}F(\mathbf A,\mathbf B;\mathbf x,\mathbf y)$, where the sample loss is $F(\mathbf A,\mathbf B;\mathbf x,\mathbf y)=\frac12\|\mathbf B\mathbf A\mathbf x-\mathbf y\|_2^2$. Substituting the data model gives
\begin{equation}
 \begin{aligned}
 f(\mathbf A,\mathbf B)
 &=\frac12\| (\mathbf B\mathbf A-\mathbf B^*\mathbf A^*)
                    \boldsymbol\Sigma^{1/2}\|_F^2+\frac{d\sigma^2}{2}\\
 &=\frac{\lambda_0}{2}\|\mathbf B\mathbf A-\mathbf B^*\mathbf A^*\|_F^2
   +\frac12\sum_{k=1}^{r}\nu_k
       \|(\mathbf B\mathbf A-\mathbf B^*\mathbf A^*)\mathbf u_k\|_2^2
   +\frac{d\sigma^2}{2}.
 \end{aligned}
\label{eq:pbv4-risk}
\end{equation}
The second line separates the background prediction error from the extra cost of errors on dominant input patterns. The optimization variables remain the two factors. Observing the relationship between inputs and outputs does not identify a unique target factorization.

\noindent\textbf{Streaming updates.}
At iteration $t$, we draw a fresh batch of $q$ examples and average their sample losses to obtain $\widehat f_t$. Its gradients $\widehat{\mathbf G}_{A,t}=\nabla_{\mathbf A}\widehat f_t$ and $\widehat{\mathbf G}_{B,t}=\nabla_{\mathbf B}\widehat f_t$ are conditionally unbiased.

\noindent\textbf{Current predictive responses.}
Write the SVD of the first factor as $\mathbf A=\mathbf U_A\operatorname{diag}(\alpha_1,\ldots,\alpha_d)\mathbf V_A^\top$, and that of the second as $\mathbf B=\mathbf U_B\operatorname{diag}(\beta_1,\ldots,\beta_d)\mathbf V_B^\top$. The singular values are nonnegative, and we impose no alignment between $\mathbf U_A$ and $\mathbf V_B$. For input direction $\mathbf v_{A,j}$ and output direction $\mathbf u_{B,i}$, the current mapping coefficient is $m_{ij}=\mathbf u_{B,i}^\top\mathbf B\mathbf A\mathbf v_{A,j}$. Its target value is $t_{ij}=\mathbf u_{B,i}^\top\mathbf B^*\mathbf A^*\mathbf v_{A,j}$. Expanding the current coefficient gives $m_{ij}=\beta_i\alpha_j\mathbf v_{B,i}^\top\mathbf u_{A,j}$, so its amplitude depends on both factors and their hidden-direction overlap.

These coefficients express prediction in the current parameter bases. The data patterns $\mathbf u_k$ were fixed before choosing the current parameters and need not coincide with these bases. Orthonormality gives $\|\mathbf B\mathbf A-\mathbf B^*\mathbf A^*\|_F^2=\sum_{i,j}(m_{ij}-t_{ij})^2$, which describes the first prediction-error term in Eq.~\eqref{eq:pbv4-risk}. The full risk also contains the dominant-pattern term. In each local comparison below, the bases are fixed at the reference state. They may rotate during later training updates.

\begin{newrevision}
The chain rule also constrains how a task update reaches prediction. Along population gradient flow, the instantaneous response change in these fixed directions is
\begin{equation}
 \mathbf u_{B,i}^\top\frac{\mathrm d(\mathbf B\mathbf A)}{\mathrm dt}\mathbf v_{A,j}
 = (\beta_i^2+\alpha_j^2)
    \mathbf u_{B,i}^\top(\mathbf B^*\mathbf A^*-\mathbf B\mathbf A)
                 \boldsymbol\Sigma\mathbf v_{A,j}.
\label{eq:pbv4-flow}
\end{equation}
Small amplitudes in both factors can suppress a predictive response even when its residual signal is present. Normalizing an available matrix update does not necessarily remove this parameter-dependent limitation. Appendix~\ref{app:lift-bottleneck} gives a finite-batch exact-polar comparison. Our main analysis intervenes on the factors that form and transmit the next gradient.
\end{newrevision}

\begin{cyclerevision}
\noindent\textbf{Weak response paths.}
Write $p_j^A=\alpha_j^2/\|\mathbf A\|_F^2$ and $p_i^B=\beta_i^2/\|\mathbf B\|_F^2$. We call a response path weak when both amplitudes lie below their spectral-energy thresholds, and set $\mathcal W=\{(i,j):p_j^A<\sum_k(p_k^A)^2,\ p_i^B<\sum_k(p_k^B)^2\}$. A path with positive amplitudes can still have $m_{ij}=0$ when its two hidden directions are orthogonal. These are current predictive coordinates, not a count of semantic patterns.

\medskip
We first examine parameter intervention and subsequent learning.

\subsection{How an Intervention Changes the Next Gradient}
\label{subsec:pbv4-shaping}
\label{subsec:feedback-return}

An intervention changes the matrices through which the next batch propagates. We first identify the resulting change in the actual gradient and then examine whether it helps the next update correct prediction.

For a nonzero matrix $\mathbf W$ and $0\le\kappa<1$, use the spectral map
\begin{equation}
 \Phi_\kappa(\mathbf W)
 =\|\mathbf W\|_F
 \frac{\mathbf W-\kappa\mathbf W\mathbf W^\top\mathbf W/\|\mathbf W\|_F^2}
      {\|\mathbf W-\kappa\mathbf W\mathbf W^\top\mathbf W/\|\mathbf W\|_F^2\|_F}.
\label{eq:pbv4-shaping-map}
\end{equation}
We obtain this map by normalizing the input before the cubic operation and restoring its original norm afterward. Its singular directions are unchanged. If $p_i^W=\sigma_i(\mathbf W)^2/\|\mathbf W\|_F^2$, the amplitude multiplier is $g_{W,i}(\kappa)=(1-\kappa p_i^W)/[\sum_kp_k^W(1-\kappa p_k^W)^2]^{1/2}$. Since $g_{W,i}'(0)=\sum_k(p_k^W)^2-p_i^W$, a sufficiently small positive strength increases each positive weak amplitude. Zero singular amplitudes remain zero.

We analyze a joint parameter intervention that couples this redistribution with nonnegative radial additions. For $0\le\kappa_A,\kappa_B<1$ and $\delta_A,\delta_B\ge0$, it produces
\begin{equation}
 \bar{\mathbf A}=(1+\delta_A)\Phi_{\kappa_A}(\mathbf A),
 \qquad
 \bar{\mathbf B}=(1+\delta_B)\Phi_{\kappa_B}(\mathbf B).
\label{eq:feedback-joint-map}
\end{equation}
The reference $\mathbf A,\mathbf B$ is the state after the current ordinary update. The coefficients are selected before drawing the next batch, and their total size is $\zeta=\kappa_A+\kappa_B+\delta_A+\delta_B$. Their relative proportions are unrestricted.

\noindent\textbf{The actual returned signal.}
Let $\mathbf R=\mathbf B^*\mathbf A^*-\mathbf B\mathbf A$. On a fresh batch, write $\widehat{\mathbf H}=q^{-1}\sum_n(\mathbf y_n-\mathbf B\mathbf A\mathbf x_n)\mathbf x_n^\top$ and $\widehat{\mathbf C}=q^{-1}\sum_n\mathbf x_n\mathbf x_n^\top$. With $\Delta\mathbf M=\bar{\mathbf B}\bar{\mathbf A}-\mathbf B\mathbf A$, the intervened gradients satisfy
\begin{equation}
 \begin{aligned}
 -\widehat{\mathbf G}_A^{\mathrm L}
 &=\bar{\mathbf B}^{\top}(\widehat{\mathbf H}-\Delta\mathbf M\widehat{\mathbf C}),\\
 -\widehat{\mathbf G}_B^{\mathrm L}
 &=(\widehat{\mathbf H}-\Delta\mathbf M\widehat{\mathbf C})\bar{\mathbf A}^{\top}.
 \end{aligned}
\label{eq:feedback-exact-next-gradient}
\end{equation}
The changed factors alter transmission, while $\Delta\mathbf M\widehat{\mathbf C}$ retains the changed prediction error. Thus, the comparison does not hold a residual branch fixed. In expectation, $\mathbf R\boldsymbol\Sigma=\lambda_0\mathbf R+\sum_k\nu_k(\mathbf R\mathbf u_k)\mathbf u_k^\top$. Each input pattern contributes its unfinished output response, which the current factors transform before it reaches a parameter gradient.

For a response $(i,j)$, the fixed parameter direction $(\beta_i\mathbf v_{B,i}\mathbf v_{A,j}^{\top},\alpha_j\mathbf u_{B,i}\mathbf u_{A,j}^{\top})$ changes only that response to first order. Write $r_{ij}=t_{ij}-m_{ij}$, $\bar m_{ij}=\mathbf u_{B,i}^{\top}\bar{\mathbf B}\bar{\mathbf A}\mathbf v_{A,j}$, and $\bar r_{ij}=t_{ij}-\bar m_{ij}$. The next gradient's alignment with this direction, per unit unfinished error, is
\begin{equation}
 \chi_{ij}^{\mathrm L}
 =-\frac{
 \beta_i\mathbf v_{B,i}^{\top}\mathbb E\widehat{\mathbf G}_A^{\mathrm L}\mathbf v_{A,j}
 +\alpha_j\mathbf u_{B,i}^{\top}\mathbb E\widehat{\mathbf G}_B^{\mathrm L}\mathbf u_{A,j}}
 {\bar r_{ij}}.
\label{eq:feedback-directed-return}
\end{equation}
Let $\chi_{ij}^{0}$ denote its value without intervention. Positivity means that the gradient supports correcting the remaining error. Normalizing by each state's own remaining error separates transmission from prediction error already removed by the intervention. The comparison of the next step gives this coefficient its learning interpretation.

\noindent\textbf{Residual signal and data correlation.}
Let $\boldsymbol\Sigma_{\mathrm p}=\sum_k\nu_k\mathbf u_k\mathbf u_k^\top$. In output direction $\mathbf u_{B,i}$, the error on dominant data patterns is measured by $\delta_{i,\mathrm p}=[\sum_k\nu_k(\mathbf u_{B,i}^{\top}\mathbf R\mathbf u_k)^2]^{1/2}$. For a positive weak path, define the spectral margin
\begin{equation}
 \mu_{ij}
 =\frac{\min\!\left\{
 \alpha_j^2\big[\sum_k(p_k^A)^2-p_j^A\big],\,
 \beta_i^2\big[\sum_k(p_k^B)^2-p_i^B\big]\right\}}
 {\alpha_j^2+\beta_i^2}>0.
\label{eq:feedback-spectral-margin}
\end{equation}

\begin{assumption}[Unfinished responses with controlled covariance interference]
\label{ass:feedback-residual-margin}
Fix a nonempty set $\mathcal I\subseteq\mathcal W$ with $\alpha_j,\beta_i>0$ and $r_{ij}\ne0$. For every $(i,j)\in\mathcal I$,
\begin{equation}
 \frac{\|\mathbf A\|_{\mathrm{op}}\|\mathbf B\|_{\mathrm{op}}
              \|\boldsymbol\Sigma_{\mathrm p}\mathbf v_{A,j}\|_2}{|r_{ij}|}
 +\frac{\delta_{i,\mathrm p}
        \sqrt{\mathbf v_{A,j}^{\top}\boldsymbol\Sigma_{\mathrm p}\mathbf v_{A,j}}}
       {|r_{ij}|}
       \left(1+\frac{|m_{ij}|}{|r_{ij}|}\right)
 <\lambda_0\mu_{ij}.
\label{eq:feedback-primitive-margin}
\end{equation}
\end{assumption}

The condition compares interference through dominant input patterns with the transmission available to an unfinished weak response. It permits different recovery levels, sign errors, and imperfect responses outside $\mathcal I$. It is stated in terms of current parameters, prediction errors, and the data covariance, rather than a hypothesized improvement of the next gradient.

\begin{theorem}[Stronger corrective gradient feedback]
\label{thm:feedback-gradient}
Under Assumption~\ref{ass:feedback-residual-margin}, some $\zeta_0>0$ gives, for every nonnegative intervention with $0<\zeta<\zeta_0$,
\begin{equation}
 \chi_{ij}^{\mathrm L}>\chi_{ij}^{0}>0,
 \qquad(i,j)\in\mathcal I.
\label{eq:feedback-gradient-benefit}
\end{equation}
\end{theorem}

The next gradient has a stronger corrective projection relative to the error it still needs to remove. A common shrinkage factor for the weak responses is unnecessary. Nor must every other response be fitted. The displayed condition is a conservative sufficient condition. Appendix~\ref{app:feedback-gradient} gives the exact signed first-order criterion, which can permit greater covariance overlap through cancellation.

If $\boldsymbol\Sigma_{\mathrm p}\mathbf v_{A,j}=\mathbf0$, the condition holds automatically for a positive weak path with nonzero error, irrespective of the other prediction errors. In that case, the exact identity is $\chi_{ij}^{\mathrm L}=\lambda_0(\beta_i\bar\beta_i+\alpha_j\bar\alpha_j)$. Other input directions can remain strongly correlated. Thus, the relevant quantity is the directional coupling to dominant patterns rather than a global covariance condition number.

\subsection{How the Returned Gradient Improves the Next Correction}
\label{subsec:feedback-correction}

Take a joint SGD step from the intervened state using the next fresh batch, with $\bar{\mathbf A}^{+}=\bar{\mathbf A}-\eta\widehat{\mathbf G}_A^{\mathrm L}$ and $\bar{\mathbf B}^{+}=\bar{\mathbf B}-\eta\widehat{\mathbf G}_B^{\mathrm L}$. Let $\mathbf A^{+},\mathbf B^{+}$ use the same learning rate without the intervention. Both factors are trained. Project the resulting predictions onto the fixed response directions to obtain $\bar m_{ij}^{+}$ and $m_{ij}^{+}$.

With $\bar{\mathbf R}=\mathbf B^*\mathbf A^*-\bar{\mathbf B}\bar{\mathbf A}$, the first-order prediction correction is
\begin{equation}
 \mathbb E[\bar m_{ij}^{+}-\bar m_{ij}]
 =\eta(\bar\beta_i^2+\bar\alpha_j^2)
       \mathbf u_{B,i}^{\top}\bar{\mathbf R}\boldsymbol\Sigma\mathbf v_{A,j}
       +O(\eta^2).
\label{eq:feedback-next-correction}
\end{equation}
The partner factors act twice. They transmit the residual into the gradient and then transmit the parameter update back into prediction. The first theorem controls the returned signal, and the enlarged weak amplitudes increase its predictive effect.

\begin{theorem}[Better correction by the next fresh batch]
\label{thm:feedback-future-risk}
Under Assumption~\ref{ass:feedback-residual-margin}, some $\zeta_0,\eta_0>0$ give, for $0<\zeta<\zeta_0$ and $0<\eta<\eta_0$,
\begin{equation}
 \frac{\mathbb E[(t_{ij}-\bar m_{ij}^{+})^2]}{(t_{ij}-\bar m_{ij})^2}
 <\frac{\mathbb E[(t_{ij}-m_{ij}^{+})^2]}{(t_{ij}-m_{ij})^2}
 <1,
 \qquad(i,j)\in\mathcal I.
\label{eq:feedback-future-risk}
\end{equation}
\end{theorem}

Both branches learn from the next batch, but the intervened branch removes a larger fraction of the remaining squared error. This conclusion uses the actual simultaneous updates, including their bilinear product and finite-batch variability. It is not inferred from a larger mean-gradient norm. Amplifying transmission can also amplify sampling noise, which limits the useful step size. No general improvement in signal-to-noise ratio is asserted. The bounds are uniform over the relative proportions of sufficiently small nonnegative intervention coefficients.

\begin{corollary}[Learning gain without an immediate response gain]
\label{cor:feedback-zero-response}
Under the preceding theorem's conditions, if an analyzed response has $m_{ij}=0$, then $\bar m_{ij}=0$ and
\begin{equation}
 \mathbb E[(t_{ij}-\bar m_{ij}^{+})^2]
 <\mathbb E[(t_{ij}-m_{ij}^{+})^2]<t_{ij}^2.
\label{eq:feedback-zero-response}
\end{equation}
\end{corollary}

This occurs within the same two-factor model when the hidden directions of a positive weak path are orthogonal. The next gradient step can change their overlap, with the enlarged weak amplitudes increasing the response to that change. The intervention leaves the present prediction unchanged, yet improves the next learning step. Since the pre-step errors are equal here, the gradient's actual projection along the correctly oriented fixed response direction also increases.

\noindent\textbf{The additional cycle.}
Let $\widetilde\theta_t$ be the state after the ordinary update on batch $t$. A parameter intervention followed by the next independent batch gives
\begin{equation}
 \theta_t=\mathcal T_t(\widetilde\theta_t),\qquad
 \widetilde\theta_{t+1}=\theta_t-\eta_{t+1}\widehat g_{t+1}(\theta_t).
\label{eq:feedback-cycle}
\end{equation}
Conditional on the history and the selected intervention, the two theorems apply to this next step. If their conditions continue to hold, the same comparison applies at the next cycle with its new reference state. This describes how parameter intervention changes subsequent learning. The statement does not identify these reference states with those of a separately trained baseline trajectory, nor does it multiply gains measured in rotating bases.

The data patterns $\mathbf u_k$ remain fixed, while the response coordinates describe how their predictive relationships are represented by the parameters. Overlapping patterns can affect several coordinates, so the result does not claim an independent improvement for every $\mathbf u_k$. The analyzed response errors contribute to the background prediction-risk term in Eq.~\eqref{eq:pbv4-risk}. We next examine full prediction risk and its finite-sample statistical cost.
\end{cyclerevision}

We next examine direct prediction benefits and finite-sample risk in the same model.

\subsection{\newrev{Direct Prediction Benefits of Rebalancing and Compensation}}
\label{subsec:pbv4-local-prediction}

\begin{cyclerevision}
This analysis concerns prediction before another batch is drawn. In the same data model, consider a partially recovered weak mapping with small errors elsewhere. Write $\mathcal W_+=\{(i,j)\in\mathcal W:m_{ij}\ne0\}$.

\begin{assumption}[Partial recovery of weak responses]
\label{ass:pbv4-partial-recovery}
For a fixed $0<s<1$, the current and target coefficients satisfy $m_{ij}=s\,t_{ij}+e_{ij}$ on $\mathcal W$ and $m_{ij}=t_{ij}+e_{ij}$ elsewhere. The set $\mathcal W_+$ is nonempty, $\sum_{i,j}e_{ij}^2\le\epsilon^2$, and $\sum_{k=1}^{r}\nu_k\|(\mathbf B\mathbf A-\mathbf B^*\mathbf A^*)\mathbf u_k\|_2^2\le\epsilon^2$.
\end{assumption}

The factor $s$ describes incomplete weak responses, while the deviations permit imperfect predictions in every coordinate. The condition on dominant patterns controls their remaining contribution to the full risk. Unlike the feedback condition, this learning-state description is used to establish an immediate prediction benefit.
\end{cyclerevision}

Fix $\rho_A,\rho_B>0$ and write $\mathbf A_h=\Phi_{h\rho_A}(\mathbf A)$ and $\mathbf B_h=\Phi_{h\rho_B}(\mathbf B)$. The separate singular bases give
\begin{equation}
 m_{ij}^{\mathrm{shape}}(h)
 =g_{B,i}(h\rho_B)g_{A,j}(h\rho_A)m_{ij}.
\label{eq:pbv4-shaped-response}
\end{equation}
\begin{newrevision}
For a weak response, the multiplier initially increases its magnitude. Therefore, a partially recovered target response has a smaller deficit. The other responses and the dominant input patterns may be perturbed, so their error contributions must be included in the comparison.
\end{newrevision}

\begin{theorem}[Local benefit with imperfectly learned responses]
\label{thm:pbv4-shaping-benefit}
Under Assumption~\ref{ass:pbv4-partial-recovery}, fix the nonzero current factors, $s$, and $\rho_A,\rho_B>0$. There exist $\epsilon_0,h_0>0$ such that, whenever $\epsilon<\epsilon_0$,
\begin{equation}
 f(\mathbf A_h,\mathbf B_h)<f(\mathbf A,\mathbf B),
 \qquad 0<h<h_0.
\label{eq:pbv4-shaping-benefit}
\end{equation}
\end{theorem}

Rebalancing enlarges predictive relationships whose amplitudes are still insufficient. Errors elsewhere need not vanish. A sufficiently small deviation from partial recovery leaves a strict local benefit. At a fitted dominant pattern, the disturbance has only a quadratic loss cost, so it does not cancel the first-order improvement of the unfinished component. The admissible error and intervention sizes depend on the remaining signal and the current spectrum.

\noindent\textbf{\newrev{The joint spectral and radial map.}}
\label{subsec:pbv4-compensation}
Norm preservation couples weak-direction growth to a reduction of some larger amplitudes. Use the reference coefficient $c_W^*(\kappa)=[\sum_kp_k^W(1-\kappa p_k^W)^2]^{1/2}/(1-\kappa\max_kp_k^W)$. Its combination with rebalancing has the directional multiplier
\begin{equation}
 c_W^*(\kappa)g_{W,i}(\kappa)
 =\frac{1-\kappa p_i^W}{1-\kappa\max_kp_k^W}\ge1.
\label{eq:pbv4-compensated-gains}
\end{equation}
Directions with maximal original singular values retain their amplitudes, while smaller positive amplitudes increase. Zero values remain zero. Write $\mathbf A_h^{\mathrm c}=c_A^*(h\rho_A)\mathbf A_h$ and $\mathbf B_h^{\mathrm c}=c_B^*(h\rho_B)\mathbf B_h$.

\begin{theorem}[An additional local benefit from compensation]
\label{thm:pbv4-compensation-benefit}
Under Assumption~\ref{ass:pbv4-partial-recovery}, there exist $\epsilon_0,h_0>0$ such that, for $\epsilon<\epsilon_0$,
\begin{equation}
 f(\mathbf A_h^{\mathrm c},\mathbf B_h^{\mathrm c})
 <f(\mathbf A_h,\mathbf B_h)
 <f(\mathbf A,\mathbf B),
 \qquad 0<h<h_0.
\label{eq:pbv4-compensation-ordering}
\end{equation}
\end{theorem}

\begin{newrevision}
The amplitude deficit leaves room for a small radial expansion after relative spectral support has been redistributed. These roles are complementary. Shaping changes relative transmission across directions, while compensation supplies additional absolute response scale. A fitted dominant pattern can move at first order while its loss changes only at second order, permitting a local improvement of the full population risk. However, a large expansion can overshoot, so the useful radial range is finite.
\end{newrevision}

For a nonzero shaped predictor $\mathbf M_{\mathrm{sh}}=\Phi_{\kappa_B}(\mathbf B)\Phi_{\kappa_A}(\mathbf A)$, let $C=c_Ac_B$ and $C_{\mathrm{opt}}=\langle\mathbf M_{\mathrm{sh}}\boldsymbol\Sigma^{1/2},\mathbf B^*\mathbf A^*\boldsymbol\Sigma^{1/2}\rangle_F/\|\mathbf M_{\mathrm{sh}}\boldsymbol\Sigma^{1/2}\|_F^2$. The interval $1<C<2C_{\mathrm{opt}}-1$, when nonempty, guarantees improvement over shaping alone. It is nonempty for sufficiently small shaping strengths under the preceding theorem.

\begin{newrevision}
The direct-risk advantage under partial recovery also survives a sufficiently small subsequent joint SGD step (Corollary~\ref{cor:feedback-complete-cycle}). That full-risk comparison includes the immediate benefit. Theorem~\ref{thm:feedback-future-risk} separately isolates improved subsequent learning under its more general residual condition, and Corollary~\ref{cor:feedback-zero-response} demonstrates that benefit without an immediate change to the analyzed response.
\end{newrevision}

\subsection{\newrev{Finite-Sample Test Risk of the Joint Intervention}}
\label{subsec:pbv4-generalization}

\begin{newrevision}
The preceding comparisons use the population risk of the same two-factor data model. For this statistical comparison, we use the reference joint transformation defined above with fixed strengths. To account for estimation noise in a fitted model,\end{newrevision} consider a training sample $\mathcal S$ of $n>d+1$ independent pairs from Eq.~\eqref{eq:pbv4-data}. Collect its inputs and labels in $\mathbf X,\mathbf Y\in\mathbb R^{d\times n}$. The Gram matrix $\mathbf X\mathbf X^\top$ is invertible almost surely. The least-squares reference, expressed in the test covariance metric, is $\mathbf Z=\mathbf Y\mathbf X^\top(\mathbf X\mathbf X^\top)^{-1}\boldsymbol\Sigma^{1/2}$. We use this change of coordinates for the statistical analysis. The two parameter matrices are still trained in their original coordinates.

Conditional on $\mathbf X$, the label component orthogonal to its row space, and any independent optimizer randomness, write the fitting map as $\Psi(\mathbf Z)=(\mathbf A_{\mathcal S},\mathbf B_{\mathcal S})$. Assume this map is $K$-Lipschitz under the product Frobenius norm $(\|\Delta\mathbf A\|_F^2+\|\Delta\mathbf B\|_F^2)^{1/2}$ and that both factor operator norms are bounded by $R$. The constants are uniform over the conditioning variables. The map includes the data dependence of both factors and their singular bases.

Let $\mathbf N_0=\mathbf B_{\mathcal S}\mathbf A_{\mathcal S}\boldsymbol\Sigma^{1/2}$ and $\mathbf N_h=\mathbf B_{\mathcal S,h}^{\mathrm c}\mathbf A_{\mathcal S,h}^{\mathrm c}\boldsymbol\Sigma^{1/2}$ be the original and jointly transformed predictors in this metric. Extend the combined reference transformation by zero at a zero factor. Define the expected excess test risk by $\mathcal R_n(h)=\frac12\mathbb E_{\mathcal S}\|\mathbf N_h-\mathbf B^*\mathbf A^*\boldsymbol\Sigma^{1/2}\|_F^2$. Its difference from expected fresh-example loss is the constant $d\sigma^2/2$. The fit improvement relative to the least-squares reference is $\Delta_n(h)=\frac12\mathbb E_{\mathcal S}[\|\mathbf N_0-\mathbf Z\|_F^2-\|\mathbf N_h-\mathbf Z\|_F^2]$.

\begin{theorem}[Finite-sample risk of joint rebalancing and compensation]
\label{thm:pbv4-generalization}
Under the data and fitting-map conditions above, fix $0<\bar\kappa<1$ and take $0\le h\rho_A,h\rho_B\le\bar\kappa$. A constant $C_{\bar\kappa}$ depending only on $\bar\kappa$ satisfies
\begin{equation}
 \begin{aligned}
 \mathcal R_n(h)
 &\le\mathcal R_n(0)-\Delta_n(h)+C_{\bar\kappa}RK\sqrt{\|\boldsymbol\Sigma\|_{\mathrm{op}}}
       (\rho_A+\rho_B)h\,
       \frac{\sigma^2d^2}{n-d-1}.
 \end{aligned}
\label{eq:pbv4-generalization}
\end{equation}
\end{theorem}

This comparison separates improved fit from the statistical cost of changing a data-dependent predictor. It follows from the Gaussian unbiased-risk identity, with the sensitivity of the full two-factor transformation retained \citep{stein1981estimation,candes2013sure}. The upper bound is below the baseline risk once the fit gain exceeds the displayed estimation term. A stable partial-recovery model gives a setting in which this eventually occurs.

\Needspace{9\baselineskip}
\begin{corollary}[Generalization improvement under stable partial recovery]
\label{cor:pbv4-generalization-improvement}
Suppose the factors are produced by a fixed bounded $K$-Lipschitz map $\Psi(\mathbf Z)$ with no other sample dependence. If its output at $\mathbf Z_* =\mathbf B^*\mathbf A^*\boldsymbol\Sigma^{1/2}$ satisfies Assumption~\ref{ass:pbv4-partial-recovery} with sufficiently small error, then, for each fixed sufficiently small $h>0$, some $n_0>d+1$ satisfies
\begin{equation}
 \mathcal R_n(h)<\mathcal R_n(0),\qquad n\ge n_0.
\label{eq:pbv4-generalization-improvement}
\end{equation}
\end{corollary}

The least-squares reference approaches the noiseless mapping as the sample grows. Stable fitting transfers the noiseless prediction benefit to sufficiently large samples, while the statistical term vanishes. At finite sample sizes, compensation can increase sensitivity as well as useful signal. The comparison concerns expected test risk and does not claim a smaller gap between training and test risk at every step. 

% Main method section. Input after motivation.tex; proofs are deferred.
\section{\polishrev{LIFT with Adaptive Spectral Rebalancing}}
\label{sec:method}

\begin{revision}
\polishrev{We design LIFT to adapt the parameter geometry through which subsequent examples produce learning signals. After an ordinary optimizer step, a joint map redistributes relative spectral energy and supplies bounded radial scale. For a selected matrix $\mathbf W_t\in\mathbb R^{m\times n}$, let $\mathbf O_t$ be the direction returned by the base optimizer, including any momentum, preconditioning, or matrix normalization. With learning rate $\eta_t\ge0$, the task displacement is $\mathbf D_t=\eta_t\mathbf O_t$, excluding weight decay. For $\lambda_{\mathbf W}\ge0$, we start from}
\begin{equation}
 \widetilde{\mathbf W}_t=(1-\eta_t\lambda_{\mathbf W})\mathbf W_t-\mathbf D_t.
\label{eq:method-base}
\end{equation}
\polishrev{The intervention uses this displacement and the current parameter matrix, independently of the rule that produces the optimizer direction. Unselected parameters retain their ordinary updates. We suppress matrix indices and apply the formulas to each selected logical matrix. Appendix~\ref{app:lift-method-proofs} gives the proofs and supplementary optimization properties.}
\end{revision}

\subsection{Spectral Rebalancing}
\label{subsec:method-shape}

\polishrev{For $R_t=\|\widetilde{\mathbf W}_t\|_F>0$, write $\mathbf X_t=\widetilde{\mathbf W}_t/R_t$. Given nonnegative coefficients $a,b$ with $b<1+a$, we rebalance the matrix using}
\begin{equation}
 \mathcal R_{a,b}(\widetilde{\mathbf W}_t)
 =R_t\frac{(1+a)\mathbf X_t-b\mathbf X_t\mathbf X_t^\top\mathbf X_t}
 {\|(1+a)\mathbf X_t-b\mathbf X_t\mathbf X_t^\top\mathbf X_t\|_F}.
\label{eq:method-shape}
\end{equation}
\polishrev{Normalizing the input makes the cubic term depend on relative spectral energy. We then restore the Frobenius norm $R_t$ and set the radial scale through the compensation budget below. The same construction applies to rectangular matrices.}

If $p_i=\sigma_i(\widetilde{\mathbf W}_t)^2/R_t^2$, each singular amplitude is multiplied by $(1+a-bp_i)/[\sum_kp_k(1+a-bp_k)^2]^{1/2}$. Smaller positive directions receive a larger relative multiplier. Their original singular vectors are retained, and zero amplitudes remain zero. The map equals $\Phi_\kappa$ from Eq.~\eqref{eq:pbv4-shaping-map}, with $\kappa=b/(1+a)$. Thus the linear coefficient affects the effective shaping strength after normalization, rather than providing a separate norm increase.

\begin{newrevision}
\polishrev{Theorem~\ref{thm:feedback-gradient} identifies when this change strengthens the next gradient's projection along a fixed correction direction per unit remaining error. Theorem~\ref{thm:feedback-future-risk} then connects that signal to the next prediction correction. The conditions control interference from dominant data patterns, since a weak amplitude alone does not identify a useful predictive relationship. Moreover, the immediate risk comparison shows when increasing incomplete responses improves the current prediction.}
\end{newrevision}

\subsection{Adaptive Energy Compensation}
\label{subsec:method-comp}

\polishrev{We supply radial energy while keeping its displacement within the scale of the main update. We use two budgets, the task displacement $\|\mathbf D_t\|_F$ and the radial reference $\eta_t\lambda_{\mathbf W}R_t$ set by weight decay. Both describe perturbation scales associated with the training step. We combine them through a fraction that adapts to their relative size, without prescribing a compensation ratio for each matrix. With a numerical guard $\varepsilon>0$, the resulting candidate is}
\begin{equation}
 \widehat{\mathbf W}_t
 =\left(1+\eta_t\lambda_{\mathbf W}
     \frac{\|\mathbf D_t\|_F}
     {\|\mathbf D_t\|_F+\eta_t\lambda_{\mathbf W}R_t+\varepsilon}\right)
       \mathcal R_{a,b}(\widetilde{\mathbf W}_t).
\label{eq:method-candidate}
\end{equation}
Denote the parenthesized factor by $c_t=1+\alpha_t\eta_t\lambda_{\mathbf W}$, where $\alpha_t=\|\mathbf D_t\|_F/(\|\mathbf D_t\|_F+\eta_t\lambda_{\mathbf W}R_t+\varepsilon)$. The radial displacement satisfies
\begin{equation}
 \begin{aligned}
 \|\widehat{\mathbf W}_t-\mathcal R_{a,b}(\widetilde{\mathbf W}_t)\|_F
 &=\frac{\|\mathbf D_t\|_F\,\eta_t\lambda_{\mathbf W}R_t}
 {\|\mathbf D_t\|_F+\eta_t\lambda_{\mathbf W}R_t+\varepsilon} \le\min\{\|\mathbf D_t\|_F,\eta_t\lambda_{\mathbf W}R_t\}.
 \end{aligned}
\label{eq:method-compensation-budget}
\end{equation}
Thus compensation cannot exceed either the current task displacement or the decay-sized radial reference. Its magnitude follows their relative scale and vanishes when the task displacement, learning rate, or decay is zero. \begin{newrevision}
The bound $1\le c_t\le1+\eta_t\lambda_{\mathbf W}$ places compensation in the nonnegative radial family analyzed in Section~\ref{subsec:feedback-return}. Together with sufficiently small shaping, it allows the feedback results to apply without a fixed compensation ratio between matrices or a prescribed ratio between shaping and radial strengths (Corollary~\ref{cor:method-adaptive-feedback}).
\end{newrevision}

\begin{newrevision}
\polishrev{The joint map changes the relative support across directions and the absolute response scale. In the model of Section~\ref{sec:pullback-example}, both affect the returned corrective gradient and its predictive effect. Since the useful radial range depends on the remaining prediction deficit, we regulate compensation using the current training displacement.}
\end{newrevision}

In the two-layer example, take $\mathbf A,\mathbf B$ as the post-update reference factors and let $\mathbf A_h,\mathbf B_h$ be their shaped versions from Section~\ref{subsec:pbv4-local-prediction}. Apply Eq.~\eqref{eq:method-candidate} separately with learning rate $\eta$, decay coefficients $\lambda_A,\lambda_B\ge0$, and the corresponding main displacements. Write the resulting factors as $\widehat{\mathbf A}_{h,\eta}=c_A(\eta)\mathbf A_h$ and $\widehat{\mathbf B}_{h,\eta}=c_B(\eta)\mathbf B_h$.

\begin{proposition}[Local benefit of adaptive compensation]
\label{prop:method-adaptive-compensation}
Under Assumption~\ref{ass:pbv4-partial-recovery}, there exist $\epsilon_0,h_0,\eta_0>0$ such that, for $\epsilon<\epsilon_0$, $0<h<h_0$, and $0<\eta<\eta_0$, whenever at least one factor receives nonzero compensation,
\begin{equation}
 f(\widehat{\mathbf A}_{h,\eta},\widehat{\mathbf B}_{h,\eta})
 <f(\mathbf A_h,\mathbf B_h)
 <f(\mathbf A,\mathbf B).
\label{eq:method-adaptive-compensation-benefit}
\end{equation}
\end{proposition}

\subsection{Training Schedule and Parameter Sensitivity}
\label{subsec:method-controls}
\label{subsec:method-depth}
\label{subsec:method-time}
\label{subsec:method-gate}

\noindent\textbf{Training schedule.}
\begin{revision}
\polishrev{The state in Section~\ref{subsec:pbv4-local-prediction} describes a stage at which dominant patterns are approximately fitted and weaker responses remain incomplete. Random initialization does not yet encode this structure. Therefore, we first allow ordinary training to develop predictive structure and then introduce LIFT gradually. Observations of spectral concentration during Transformer training also motivate this choice \citep{liu2026spectrallifecycle}.}
\end{revision}

Let $T$ be the training horizon and choose a start time $t_s$ and peak time $t_p$ with $0<t_s<t_p<T$. The shared intervention envelope is
\begin{equation}
 u(t)=
 \begin{cases}
 0,&t<t_s,\\
 (t-t_s)/(t_p-t_s),&t_s\le t<t_p,\\
 \tfrac12[1+\cos(\pi(t-t_p)/(T-t_p))],&t_p\le t\le T.
 \end{cases}
\label{eq:method-envelope}
\end{equation}
For a peak reference learning rate $\eta_{\max}>0$, set $\gamma_t=\gamma_{\max}u(t)\eta_t/\eta_{\max}$. The initial interval leaves training unchanged, the linear rise introduces spectral shaping gradually, and the cosine decline reduces it during final refinement. Learning-rate coupling also reduces shaping as the main step becomes small. If $\gamma_t=0$, both shaping and compensation are inactive.

\noindent\textbf{Depth and module sensitivity.}
\polishrev{Parameters at different depths and in different modules can differ in their sensitivity to the intervention. We use a shared depth profile and compute a protection coefficient for each matrix. For $L$ blocks indexed by $\ell=0,\ldots,L-1$, set $d_\ell=2[1-(\ell+1/2)/L]$ and use $a=d_\ell c_a\gamma_t$, $b=d_\ell\gamma_t$, with shared $c_a\ge3$. This assigns more shaping to earlier blocks and ensures $\kappa<1/c_a\le1/3$.}

For each candidate, compute $J_t=\langle\mathbf D_t,\widehat{\mathbf W}_t-\widetilde{\mathbf W}_t\rangle_F$ and $B_t=\eta_t\lambda_{\mathbf W}\max\{0,-\langle\mathbf D_t,\widetilde{\mathbf W}_t\rangle_F\}$. A positive $J_t$ indicates opposition to the main move $-\mathbf D_t$. Set $s_t=1$ for $J_t\le0$, and $s_t=\min\{1,B_t/J_t\}$ otherwise. The final matrix is
\begin{equation}
 \mathbf W_{t+1}=
 \begin{cases}
 \widetilde{\mathbf W}_t,&s_t=0,\\
 c_t\mathcal R_{s_ta,s_tb}(\widetilde{\mathbf W}_t),&s_t>0.
 \end{cases}
\label{eq:method-final}
\end{equation}
For $s_t>0$, recompute the shape map with the scaled coefficients and retain $c_t$. A zero $s_t$ or a failed norm guard keeps the base update. Both depth allocation and matrix-specific protection are included in the reported experiments.

\begin{algorithm}[t]
\caption{\rev{An ordinary optimizer step with LIFT}}
\label{alg:lift}
\label{alg:pullback}
\small
\begin{algorithmic}[1]
\REQUIRE Selected matrices $\{\mathbf W_t\}_{\mathbf W\in\mathcal I}$,
\rev{base optimizer state},
\polishrev{block indices $\ell(\mathbf W)$ and depth weights $\{d_\ell\}$,}
learning rate $\eta_t$, decay coefficients $\{\lambda_{\mathbf W}\}$,
and LIFT hyperparameters.

\STATE \rev{Compute batch gradients and base directions
$\widehat{\mathbf G}_t\leftarrow\nabla\widehat f_t$,
$\mathbf O_t\leftarrow\mathsf{BaseOpt}(\widehat{\mathbf G}_t,\mathrm{state}_t)$.}

\STATE Compute the scheduled strength
$\gamma_t\leftarrow\gamma_{\max}u(t)\eta_t/\eta_{\max}$,
with $u(t)$ given by Eq.~\eqref{eq:method-envelope}.

\FOR{each selected matrix $\mathbf W\in\mathcal I$}
    \STATE Obtain the main displacement
    $\mathbf D_t\leftarrow\eta_t\mathbf O_t$.

    \STATE Apply the base update
    $\widetilde{\mathbf W}_t
    \leftarrow(1-\eta_t\lambda_{\mathbf W})\mathbf W_t-\mathbf D_t$
    \hfill Eq.~\eqref{eq:method-base}

    \STATE Initialize
    $\mathbf W_{t+1}\leftarrow\widetilde{\mathbf W}_t$
    and compute $R_t\leftarrow\|\widetilde{\mathbf W}_t\|_F$.

    \IF{$\gamma_t>0$ and $R_t>\varepsilon$}
        \STATE Allocate the shaping strength
        $a\leftarrow d_{\ell(\mathbf W)}c_a\gamma_t$,
        $b\leftarrow d_{\ell(\mathbf W)}\gamma_t$.

        \STATE Rebalance the spectrum
        $\mathbf W_t^{\mathrm{sh}}
        \leftarrow\mathcal R_{a,b}(\widetilde{\mathbf W}_t)$
        \hfill Eq.~\eqref{eq:method-shape}

        \STATE Compute the compensation fraction
        $\displaystyle
        \alpha_t\leftarrow
        \frac{\|\mathbf D_t\|_F}
        {\|\mathbf D_t\|_F+\eta_t\lambda_{\mathbf W}R_t+\varepsilon}$.

        \STATE Form the compensated candidate
        $c_t\leftarrow1+\alpha_t\eta_t\lambda_{\mathbf W}$,
        $\widehat{\mathbf W}_t\leftarrow c_t\mathbf W_t^{\mathrm{sh}}$
        \hfill Eq.~\eqref{eq:method-candidate}

        \STATE Measure opposition to the main update
        $J_t\leftarrow
        \langle\mathbf D_t,
        \widehat{\mathbf W}_t-\widetilde{\mathbf W}_t\rangle_F$.

        \STATE Compute the protection budget
        $B_t\leftarrow\eta_t\lambda_{\mathbf W}
        \max\{0,-\langle\mathbf D_t,\widetilde{\mathbf W}_t\rangle_F\}$.

        \STATE Initialize the acceptance coefficient
        $s_t\leftarrow1$.
        \IF{$J_t>0$}
            \STATE Reduce the coefficient
            $s_t\leftarrow\min\{1,B_t/J_t\}$.
        \ENDIF

        \IF{$s_t>0$}
            \STATE Recompute the accepted update
            $\mathbf W_{t+1}\leftarrow
            c_t\mathcal R_{s_ta,s_tb}(\widetilde{\mathbf W}_t)$
            \hfill Eq.~\eqref{eq:method-final}
        \ENDIF
    \ENDIF
\ENDFOR
\STATE \textbf{return} $\{\mathbf W_{t+1}\}_{\mathbf W\in\mathcal I}$.

\end{algorithmic}
\end{algorithm}

\Needspace{12\baselineskip}
\section{Experiments}
\label{sec:experiments}

\begin{revision}
\polishrev{We evaluate LIFT on LLaMA models with 130M, 350M, and 1.3B parameters, Qwen2.5-0.5B and Qwen3-0.6B, and a Mixtral style mixture of experts (MoE) model with approximately 3.65B total parameters and 1.10B active parameters per token. We organize the results around the smaller LLaMA models, the Qwen models, and the larger dense and MoE models. These comparisons test whether LIFT improves prediction on unseen data across model scales, dense architectures, and sparse expert routing within matched training budgets.}
\end{revision}

\subsection{Experimental Setup}
\label{subsec:exp-setup}

\noindent\textbf{Models and data.}
\begin{revision}
\polishrev{We pretrain the LLaMA, Qwen, and Mixtral style models on C4 using Megatron-LM. The smaller LLaMA and Qwen runs use unpadded sequences. The larger dense and MoE runs truncate and pad individual documents.}
\end{revision}

\noindent\textbf{Optimization and LIFT settings.}
\begin{revision}
All reported comparisons use Muon as the common base optimizer, with momentum 0.95, Nesterov updates, and five Newton--Schulz iterations. The LIFT branch adds the parameter intervention to this otherwise matched training configuration.
\end{revision} The auxiliary AdamW optimizer uses betas $(0.9,0.95)$ and epsilon $10^{-8}$. We set weight decay to 0.1 and the gradient-clipping threshold to 1.0. The learning rate follows a cosine decay to zero after a warmup covering 10\% of training. Training uses BF16 mixed precision with FP32 master weights.

For LIFT, we set $\gamma_{\max}=0.015$ and $c_a=6.25$. The shared intervention envelope starts at $0.2T$, rises linearly to its peak at $0.3T$, and then decays along a cosine curve to zero at $T$, where $T$ is the total number of training steps. The intervention strength is coupled to the learning rate as specified in Section~\ref{subsec:method-controls}. We use Frobenius normalization together with the adaptive compensation, depth allocation, and update-alignment protection defined in Section~\ref{sec:method}.

\subsection{Pretraining Results}
\label{subsec:exp-main}

\noindent\textbf{LLaMA models at 130M and 350M.}
We first evaluate LIFT on LLaMA-style dense models at the 130M and 350M scales. For the 130M and 350M models, we set the peak Muon learning rates to $0.016$ and $0.008$, respectively, and the auxiliary AdamW rates to $0.0032$ and $0.0024$. We train for 20,000 and 60,000 steps, with 2,000 and 6,000 warmup steps followed by cosine learning-rate decay to zero. Both configurations use a global batch size of 256 and a sequence length of 256, processing approximately 1.31B and 3.93B tokens, respectively. Muon and LIFT use the same learning rates and training budgets for each model.

\begin{figure}[t]
\centering
\begin{subfigure}[t]{0.24\linewidth}
 \centering\includegraphics[width=\linewidth]{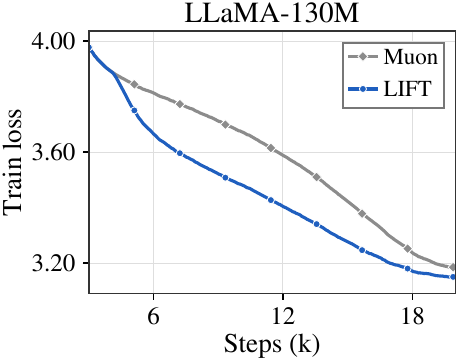}
 \caption{130M training.}
\end{subfigure}\hfill
\begin{subfigure}[t]{0.24\linewidth}
 \centering\includegraphics[width=\linewidth]{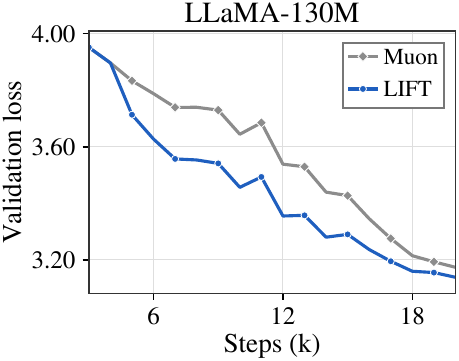}
 \caption{130M validation.}
\end{subfigure}\hfill
\begin{subfigure}[t]{0.24\linewidth}
 \centering\includegraphics[width=\linewidth]{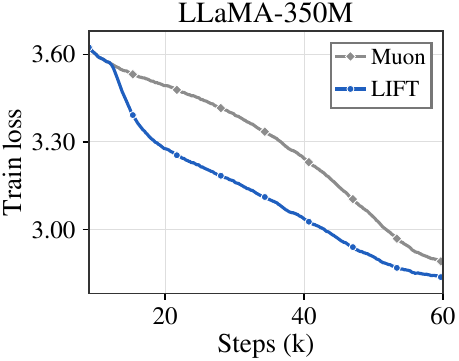}
 \caption{350M training.}
\end{subfigure}\hfill
\begin{subfigure}[t]{0.24\linewidth}
 \centering\includegraphics[width=\linewidth]{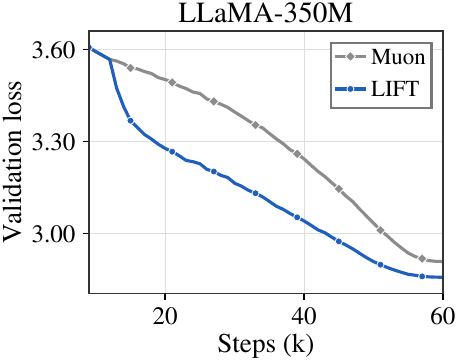}
 \caption{350M validation.}
\end{subfigure}
\caption{Training and validation loss on LLaMA models. The first two panels show LLaMA-130M and the last two show LLaMA-350M. Gray and blue denote Muon and LIFT, respectively.}
\label{fig:llama-pretraining}
\end{figure}

\polishrev{Figure~\ref{fig:llama-pretraining} shows lower training and validation loss with LIFT on both LLaMA scales. The curves separate after the intervention begins, and the difference remains at the end of training. Table~\ref{tab:losses} reports final validation loss reductions of $0.03526$ at 130M and $0.05155$ at 350M.}
\polishrev{The validation results show that the gain extends beyond fitting the training data. Our comparisons use matched training budgets and Muon as the common base optimizer.}

\begin{table}[t]
\centering
\small
\caption{\rev{Training and validation language-model loss for all six configurations. Training loss is the mean over the final 500 training steps. Validation loss is the last periodic evaluation. $\Delta$ is LIFT minus Muon. Bold marks the lower loss. $^\dagger$ The MoE has 1.10B active and 3.65B total parameters.}}
\label{tab:losses}
\begin{tabular}{lrrrrrr}
\toprule
 & \multicolumn{3}{c}{Training loss} & \multicolumn{3}{c}{Validation loss}\\
\cmidrule(lr){2-4}\cmidrule(lr){5-7}
Model & Muon & LIFT & $\Delta$ & Muon & LIFT & $\Delta$\\
\midrule
LLaMA-130M & 3.18276 & \textbf{3.14942} & $-0.03334$ & 3.17334 & \textbf{3.13808} & $-0.03526$\\
LLaMA-350M & 2.88463 & \textbf{2.83241} & $-0.05222$ & 2.90865 & \textbf{2.85710} & $-0.05155$\\
\addlinespace[2pt]
Qwen2.5-0.5B & 3.10743 & \textbf{3.05357} & $-0.05385$ & 3.12736 & \textbf{3.07290} & $-0.05447$\\
Qwen3-0.6B & 3.16980 & \textbf{3.14489} & $-0.02490$ & 3.16435 & \textbf{3.14506} & $-0.01929$\\
\addlinespace[2pt]
\rev{LLaMA-1.3B} & \rev{2.74967} & \rev{\textbf{2.72355}} & \rev{$-0.02612$} & \rev{2.76344} & \rev{\textbf{2.73791}} & \rev{$-0.02553$}\\
\rev{MoE-1.10B$^\dagger$} & \rev{2.69046} & \rev{\textbf{2.66549}} & \rev{$-0.02496$} & \rev{2.69279} & \rev{\textbf{2.66964}} & \rev{$-0.02315$}\\
\bottomrule
\end{tabular}
\end{table}

\noindent\textbf{Qwen models.}
\polishrev{We next evaluate Qwen2.5-0.5B and Qwen3-0.6B to examine whether the improvement extends beyond the LLaMA family. Their peak Muon learning rates are $0.0065$ and $0.004$, and the auxiliary AdamW rates are $0.00136$ and $0.0008$, respectively. We train for 80,000 and 100,000 steps, using 8,000 and 10,000 warmup steps followed by cosine learning-rate decay to zero. With a global batch size of 256 and a sequence length of 256, the two configurations process approximately 5.24B and 6.55B tokens. Each Muon and LIFT pair shares the same learning rates and training budget.}

\begin{figure}[t]
\centering
\begin{subfigure}[t]{0.24\linewidth}
 \centering\includegraphics[width=\linewidth]{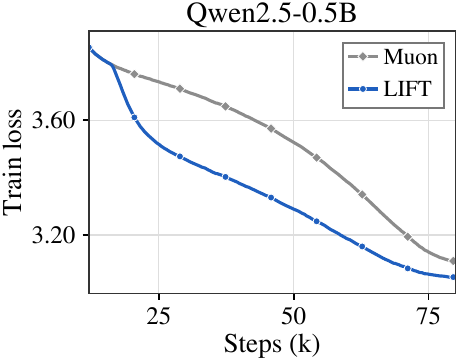}
 \caption{0.5B training.}
\end{subfigure}\hfill
\begin{subfigure}[t]{0.24\linewidth}
 \centering\includegraphics[width=\linewidth]{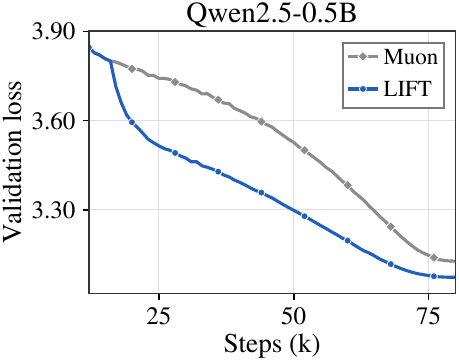}
 \caption{0.5B validation.}
\end{subfigure}\hfill
\begin{subfigure}[t]{0.24\linewidth}
 \centering\includegraphics[width=\linewidth]{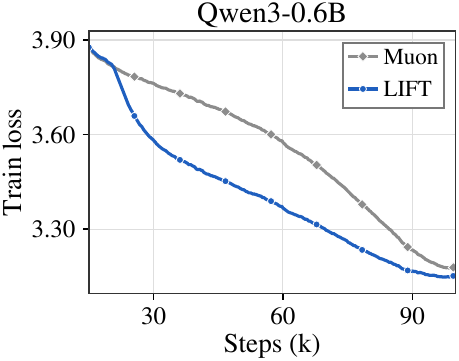}
 \caption{0.6B training.}
\end{subfigure}\hfill
\begin{subfigure}[t]{0.24\linewidth}
 \centering\includegraphics[width=\linewidth]{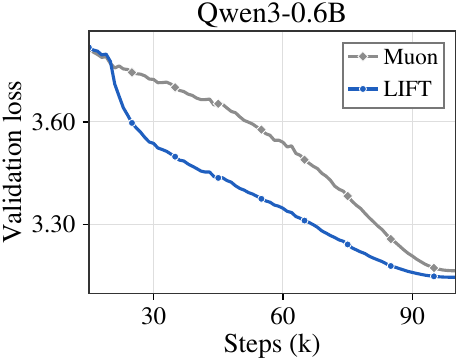}
 \caption{0.6B validation.}
\end{subfigure}
\caption{Training and validation loss on Qwen models. The first two panels show Qwen2.5-0.5B and the last two show Qwen3-0.6B. Gray and blue denote Muon and LIFT, respectively.}
\label{fig:qwen-pretraining}
\end{figure}

\polishrev{Figure~\ref{fig:qwen-pretraining} shows lower training and validation loss on both Qwen models. The final validation loss decreases by $0.05447$ on Qwen2.5-0.5B and $0.01929$ on Qwen3-0.6B, as reported in Table~\ref{tab:losses}. Thus, the same shared LIFT settings also improve prediction on these dense architectures.}
\polishrev{Together, the LLaMA and Qwen comparisons show a prediction benefit across the two dense model families.}

\begin{revision}
\noindent\textbf{Billion-scale LLaMA and MoE models.}
\label{subsec:exp-moe}
\polishrev{We next examine a LLaMA-style model with 1.34B parameters, referred to as LLaMA-1.3B, and a Mixtral-style MoE with 3.65B total and approximately 1.10B active parameters per token. The MoE uses 24 layers, eight experts in each layer, and Top-2 routing. The peak Muon learning rates are $0.005$ for LLaMA and $0.003$ for MoE. The auxiliary AdamW rates are $0.0008$ and $0.0005$, respectively. We train LLaMA for 60,000 steps with 6,000 warmup steps and MoE for 73,000 steps with 7,300 warmup steps, followed in both cases by cosine decay to zero. Both use a global batch size of 128 and a sequence length of 1,024. Documents are truncated or padded to this length, yielding budgets of approximately 7.86B and 9.57B sequence positions, respectively, including padding.}

\polishrev{Within each model, the two branches share the data, initialization, learning rates, and training budget. For MoE, LIFT acts on attention and expert weight matrices. Router parameters remain under AdamW. Additional architecture settings are given in Appendix~\ref{app:billion-config}.}
\end{revision}

\begin{figure}[t]
\centering
\begin{revision}
\begin{subfigure}[t]{0.24\linewidth}
 \centering\includegraphics[width=\linewidth]{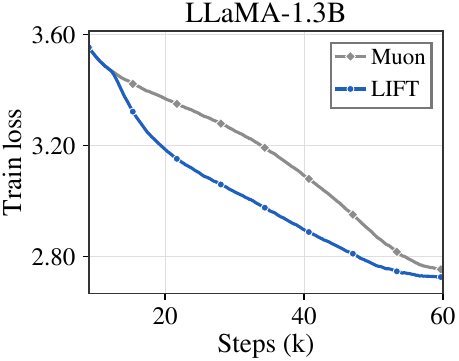}
 \caption{\rev{1.3B training.}}
\end{subfigure}\hfill
\begin{subfigure}[t]{0.24\linewidth}
 \centering\includegraphics[width=\linewidth]{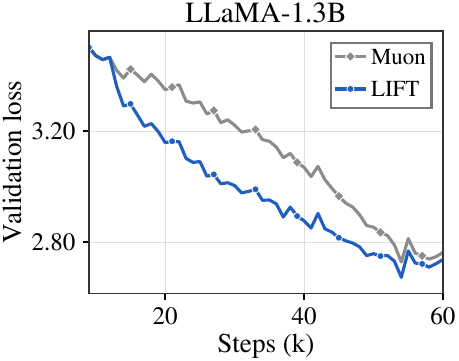}
 \caption{\rev{1.3B validation.}}
\end{subfigure}\hfill
\begin{subfigure}[t]{0.24\linewidth}
 \centering\includegraphics[width=\linewidth]{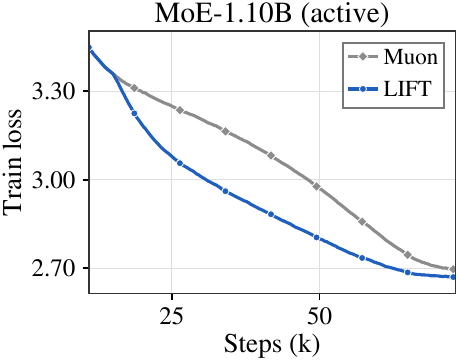}
 \caption{\rev{MoE training.}}
\end{subfigure}\hfill
\begin{subfigure}[t]{0.24\linewidth}
 \centering\includegraphics[width=\linewidth]{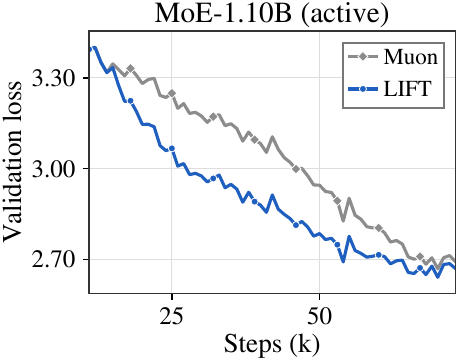}
 \caption{\rev{MoE validation.}}
\end{subfigure}
\caption{\rev{Training and validation loss for LLaMA-1.3B and the MoE with 1.10B active parameters per token. The first two panels show the dense model and the last two show MoE. Gray and blue denote Muon and LIFT, respectively.}}
\label{fig:billion-pretraining}
\end{revision}
\end{figure}

\begin{revision}
\polishrev{Figure~\ref{fig:billion-pretraining} shows lower training and validation loss on LLaMA-1.3B and the MoE. The differences appear after the intervention begins and remain at the end of training. Table~\ref{tab:losses} reports training loss reductions of $0.02612$ for the dense model and $0.02496$ for MoE, with validation loss reductions of $0.02553$ and $0.02315$. These results extend the observed gain to the 1.3B dense scale and to sparse expert routing.}
\end{revision}

\subsection{\newrev{Downstream Evaluation}}
\label{subsec:exp-downstream}

\begin{cyclerevision}
\polishrev{We next evaluate downstream transfer for the five dense model pairs and the MoE pair. Table~\ref{tab:downstream-selected} reports the same eight tasks for every model, including HellaSwag~\citep{zellers2019hellaswag}, SWAG~\citep{zellers2018swag}, PIQA~\citep{bisk2020piqa}, ARC-Challenge and ARC-Easy~\citep{clark2018arc}, OpenBookQA~\citep{mihaylov-etal-2018-suit}, COPA~\citep{roemmele2011copa}, and WiC~\citep{pilehvar-camacho-collados-2019-wic}. They cover continuation, physical commonsense, question answering, causal reasoning, and word meaning. We select these tasks for presentation and report an extended subset in Appendix~\ref{app:downstream-full}. The row labeled Avg. is the unweighted average over the eight displayed tasks. }
\end{cyclerevision}

\begin{table}[t]
\centering
\begin{polishrevision}
\small
\setlength{\tabcolsep}{3pt}
\caption{\polishrev{Downstream scores (\%, higher is better) on the same eight selected tasks for all six models. Avg. is the unweighted average over these tasks. Bold marks the higher score in each pair. The MoE column gives active parameters, with 3.65B total parameters. Additional selected suites are reported in Table~\ref{tab:downstream-full}.}}
\label{tab:downstream-selected}
\begin{tabular}{l*{12}{r}}
\toprule
 & \multicolumn{2}{c}{LLaMA-130M} & \multicolumn{2}{c}{LLaMA-350M} & \multicolumn{2}{c}{Qwen2.5-0.5B} & \multicolumn{2}{c}{Qwen3-0.6B} & \multicolumn{2}{c}{LLaMA-1.3B} & \multicolumn{2}{c}{MoE-1.10B}\\
\cmidrule(lr){2-3}\cmidrule(lr){4-5}\cmidrule(lr){6-7}\cmidrule(lr){8-9}\cmidrule(lr){10-11}\cmidrule(lr){12-13}
Benchmark & Muon & LIFT & Muon & LIFT & Muon & LIFT & Muon & LIFT & Muon & LIFT & Muon & LIFT\\
\midrule
HellaSwag & 29.25 & \textbf{29.37} & 33.60 & \textbf{33.98} & 37.40 & \textbf{38.62} & 42.06 & \textbf{42.44} & 41.22 & \textbf{41.63} & 43.17 & \textbf{43.58}\\
SWAG & 44.78 & \textbf{45.21} & 51.34 & \textbf{52.94} & 52.54 & \textbf{54.18} & 57.61 & \textbf{58.25} & 55.46 & \textbf{56.16} & 57.03 & \textbf{57.23}\\
PIQA & 60.99 & \textbf{62.02} & 64.85 & \textbf{65.45} & 65.56 & \textbf{66.92} & \textbf{67.90} & 67.85 & 67.30 & \textbf{67.41} & 69.10 & \textbf{69.91}\\
ARC-Challenge & 21.93 & \textbf{22.53} & 23.63 & \textbf{24.40} & \textbf{23.46} & 22.78 & \textbf{24.74} & 23.63 & 23.98 & \textbf{24.57} & 24.49 & \textbf{25.60}\\
ARC-Easy & \textbf{36.28} & 35.98 & 39.65 & \textbf{41.37} & 39.02 & 39.02 & \textbf{42.09} & 42.05 & \textbf{43.01} & 42.76 & \textbf{44.44} & 44.07\\
OpenBookQA & 25.00 & \textbf{25.80} & \textbf{27.20} & 26.60 & 28.20 & \textbf{28.60} & 28.20 & \textbf{30.00} & \textbf{28.20} & 27.60 & 28.80 & \textbf{29.00}\\
COPA & 55.00 & \textbf{59.00} & 57.00 & \textbf{63.00} & \textbf{66.00} & 64.00 & 67.00 & \textbf{69.00} & \textbf{63.00} & 62.00 & 65.00 & \textbf{67.00}\\
WiC & 48.43 & \textbf{49.06} & \textbf{48.90} & 48.59 & 49.37 & 49.37 & \textbf{48.28} & 47.18 & 47.34 & \textbf{48.90} & \textbf{47.65} & 47.49\\
\midrule
Avg. & 40.21 & \textbf{41.12} & 43.27 & \textbf{44.54} & 45.19 & \textbf{45.44} & 47.24 & \textbf{47.55} & 46.19 & \textbf{46.38} & 47.46 & \textbf{47.99}\\
\bottomrule
\end{tabular}
\end{polishrevision}
\end{table}

\begin{cyclerevision}
\polishrev{LIFT improves 32 of the 48 task and model comparisons, with two ties. HellaSwag and SWAG improve on all six models. PIQA improves on five models, with a $0.05$ percentage point decrease on Qwen3-0.6B. The average increases by $0.91$ points on LLaMA-130M, $1.27$ on LLaMA-350M, $0.24$ on Qwen2.5-0.5B, $0.32$ on Qwen3-0.6B, and $0.19$ on LLaMA-1.3B. For MoE, the same eight task average rises from $47.46\%$ to $47.99\%$, a gain of $0.53$ percentage points. LIFT improves six of these eight tasks, including a $2.00$ point gain on COPA and a $1.11$ point gain on ARC-Challenge. These results extend the observed downstream gain to sparse expert routing.}

\polishrev{Together with the validation results, these scores indicate improved prediction on unseen data and gains on several downstream tasks. Individual task outcomes still vary. Measurements of the gradient components in Section~\ref{sec:pullback-example} would be needed to assess the feedback mechanism in these models.}
\end{cyclerevision}

\subsection{Additional Analyses}
\label{subsec:exp-additional}

\noindent\textbf{Learning-rate sensitivity.}
\label{subsec:exp-lr}
We assess learning-rate sensitivity on LLaMA-130M using the same 20,000-step training budget and a 2,000-step warmup. We test peak Muon learning rates $\{0.008,0.016,0.024\}$ and set the auxiliary AdamW rate to $0.2$ times the Muon rate. All other optimizer and LIFT settings follow Section~\ref{subsec:exp-setup}.

\begin{table}[t]
\centering
\small
\caption{Learning-rate sensitivity on LLaMA-130M. Each row compares Muon and LIFT at the same peak learning rates and training budget.}
\label{tab:lr-search}
\begin{tabular}{rrrrrr}
\toprule
\multicolumn{2}{c}{Peak learning rate} & \multicolumn{2}{c}{Training loss} & \multicolumn{2}{c}{Validation loss}\\
\cmidrule(lr){1-2}\cmidrule(lr){3-4}\cmidrule(lr){5-6}
Muon & AdamW & Muon & LIFT & Muon & LIFT\\
\midrule
0.008 & 0.0016 & 3.16509 & \textbf{3.15758} & 3.15509 & \textbf{3.14781}\\
0.016 & 0.0032 & 3.18422 & \textbf{3.15173} & 3.17478 & \textbf{3.14013}\\
0.024 & 0.0048 & 3.20471 & \textbf{3.15667} & 3.19537 & \textbf{3.14716}\\
\bottomrule
\end{tabular}
\end{table}

LIFT improves both training and validation loss at all three tested rates (Table~\ref{tab:lr-search}). Among these completed candidates, the lowest training loss for Muon occurs at $0.008$, while that for LIFT occurs at $0.016$. Selecting each method separately by its lowest training loss gives $3.16509$ for Muon and $3.15173$ for LIFT, a reduction of $0.01337$. Their corresponding validation losses are $3.15509$ and $3.14013$. Thus the gain persists when each method selects its preferred rate within the same tested grid.

\noindent\textbf{Consistency across training seeds.}
\label{subsec:exp-seeds}
\polishrev{We repeat the LLaMA-130M comparison with training seeds 42, 43, and 44, fixing the Muon and auxiliary AdamW peak learning rates at $0.016$ and $0.0032$, respectively. The training budget and evaluation data remain fixed. Table~\ref{tab:multiseed} reports the means and sample standard deviations over the paired runs. Appendix~\ref{app:seed-records} gives the individual outcomes.}

\begin{table}[t]
\begin{minipage}[t]{0.49\textwidth}
\vspace{0pt}
\centering
\footnotesize
\caption{LLaMA-130M results over three training seeds. Values are mean $\pm$ sample standard deviation. Paired differences are LIFT minus Muon within the same seed.}
\label{tab:multiseed}
\setlength{\tabcolsep}{3pt}
\begin{tabular}{@{}lcc@{}}
\toprule
 & Training loss & Validation loss\\
\midrule
Muon & $3.18594\pm0.00148$ & $3.17506\pm0.00201$\\
LIFT & $\mathbf{3.15247}\pm0.00067$ & $\mathbf{3.13946}\pm0.00072$\\
Paired difference & $-0.03346\pm0.00086$ & $-0.03561\pm0.00177$\\
\bottomrule
\end{tabular}
\end{minipage}\hfill
\begin{minipage}[t]{0.47\textwidth}
\vspace{0pt}
\centering
\footnotesize
\caption{Weight-decay controls on LLaMA-130M. Only Transformer weight decay is varied. The embedding and output-head decay remains $0.1$. All three runs use Muon without LIFT.}
\label{tab:wd-controls}
\begin{tabular}{@{}lr@{}}
\toprule
Transformer weight decay & Training loss\\
\midrule
$0$ & 3.18170\\
$0.01$ & \textbf{3.16068}\\
$0.1$ & 3.18422\\
\bottomrule
\end{tabular}
\end{minipage}
\end{table}

Both training and validation loss improve in every seed. The mean paired reductions are $0.03346$ for training loss and $0.03561$ for validation loss, with sample standard deviations of $0.00086$ and $0.00177$, respectively. The repeated improvement supports the consistency of LIFT under this controlled 130M configuration.

\noindent\textbf{Weight-decay controls.}
\polishrev{Our analysis relates learning to both the relative spectral support and the absolute scale of the current parameters. A weight decay step changes this scale by shrinking all singular values by the same factor. We examine this radial effect on LLaMA-130M by varying Transformer weight decay over $\{0,0.01,0.1\}$ in the Muon baseline, while keeping embedding and output-head decay at $0.1$.}

\polishrev{Table~\ref{tab:wd-controls} shows that reducing Transformer decay from $0.1$ to $0.01$ lowers training loss from $3.18422$ to $3.16068$, whereas removing it gives $3.18170$. The intermediate decay therefore works better than either endpoint. LIFT reaches $3.15173$ in the corresponding configuration in Table~\ref{tab:lr-search}. These results are consistent with the role of parameter scale in our analysis and with a benefit from adjusting scale together with spectral shape. In LIFT, this joint adjustment redistributes spectral energy while tying radial expansion to the current task update.}

\begin{newrevision}
\polishrev{The comparisons show lower validation loss and transfer to the selected downstream tasks. Identifying the predictive relationships behind these gains requires measurements of the returned gradient signals.}
\end{newrevision}

\section{Related Work}
\label{sec:related}

\begin{polishrevision}
\noindent\textbf{Predictive patterns and learning dynamics.}
\polishrev{Learning dynamics can favor some predictive components over others. Deep linear networks exhibit different learning rates across modes and transitions from slow to rapid progress \citep{saxe2014exact}. Gradient starvation describes how learning some features can suppress the acquisition of other predictive features under cross entropy training \citep{pezeshki2021gradient}. Moreover, analyses of data with multiple views connect incomplete feature recovery to the benefits of ensembling and distillation \citep{allenzhu2023towards}. Work on matrix factorization also connects the parameterization to implicit regularization \citep{gunasekar2017implicit}. We study how a parameter intervention changes the gradient returned by a subsequent batch and how that gradient corrects prediction. Our analysis keeps the same data model for the feedback comparison, immediate prediction effects, and test risk.}

\noindent\textbf{Matrix geometry in optimizer updates.}
\polishrev{Matrix preconditioning uses structure beyond coordinatewise gradient scaling. Shampoo maintains preconditioners along tensor dimensions \citep{gupta2018shampoo}, and SOAP applies Adam in the eigenbasis of a Shampoo preconditioner \citep{vyas2024soap}. Muon uses approximate polar factors of momentum matrices for hidden layer updates \citep{jordan2024muon,liu2025muon}. Moreover, Muon$^p$ applies fractional powers to update singular values, retaining amplitude information between full flattening and gradient descent \citep{dong2026muonp}. AdamW separately applies radial shrinkage through decoupled weight decay \citep{loshchilov2019decoupled}. These methods motivate attention to the geometry and scale of training updates. We focus on the parameter matrices through which subsequent gradients are formed. LIFT uses the actual base displacement to regulate this intervention, and our pretraining comparisons use Muon as the common base optimizer.}

\noindent\textbf{Control of parameter spectra.}
\polishrev{Weight spectra have also been controlled through regularization and reparameterization. Orthogonality regularizers encourage structured weight geometry during training \citep{bansal2018orthogonality}. POET learns orthogonal transformations of fixed random weights, and POET-X scales this approach with lower memory and computational costs \citep{qiu2025poet,qiu2026poetx}. Pion formulates optimizer updates through left and right orthogonal transformations that preserve the weight spectrum \citep{shi2026pion}. PC Layer reshapes weight spectra through polynomial parameterization \citep{wang2026pclayer}. ORCA applies soft orthogonality regularization during an initial training phase and later removes it \citep{liu2026orca}. Together, these studies examine how weight geometry and its evolution affect training. We investigate when changing that geometry improves the corrective signal from subsequent data. LIFT couples relative spectral redistribution with a radial budget determined by the current training displacement.}
\end{polishrevision}

\section{Discussion and Conclusion}
\label{sec:conclusion}

\begin{revision}
\polishrev{Learning from subsequent data depends on how the current parameters transmit its task signals. We introduce LIFT to adapt this geometry through a joint spectral and radial intervention. A shared schedule and local allocation controls regulate its application after a base optimizer step.}

\end{revision}
\begin{cyclerevision}
\polishrev{We analyze the feedback between parameter intervention and subsequent learning in a model with two independently trained matrices and correlated inputs. Under controlled covariance interference, the intervention strengthens the next gradient's corrective projection per unit remaining error and improves the fractional correction after the next SGD step. The analysis permits different recovery errors and retains both the changed residual and sampling variability. Moreover, an initially zero response can learn more from the next batch without an immediate prediction change. Separate results establish immediate prediction benefits and compare test risk under a stable fitting map. Extending the feedback comparison to full training trajectories requires control of the evolving responses and covariance interference.}

\polishrev{Our six C4 comparisons show lower training and validation loss across five dense models from 130M to 1.3B parameters and a MoE with 3.65B total and 1.10B active parameters per token. HellaSwag and SWAG improve on all six model configurations, as does the average score on the eight selected tasks. For MoE, the average increases by $0.53$ percentage points under the reported 2-shot evaluation. The loss improvement also holds across the learning rates and seeds tested on LLaMA-130M. Measurements of the returned gradient components would help assess how the analyzed mechanism appears in pretrained networks.}
\end{cyclerevision}

\bibliographystyle{plainnat}
\bibliography{references}
\clearpage
\appendix
% Detailed appendix proofs for the current Sections 2 and 3.
% Insert this file after \appendix in the main manuscript.
% Requires the manuscript's amsmath/amssymb/amsthm packages and lemma environment.
% Includes the latest single-matrix, exact-Muon convergence theorem
% labelled thm:lift-convergence, rather than the superseded Section 4 theorem.

\section{Proofs for Section~\ref{sec:pullback-example}}
\label{app:lift-proofs}
\label{app:lift-motivation-proofs}

\polishrev{For the two-layer problem, write $\mathbf M_*=\mathbf B^*\mathbf A^*$ and $\mathbf M=\mathbf B\mathbf A$. These abbreviations refer to predictors. We continue to optimize the two factors independently. For matrices of the same size, use $\langle\mathbf U,\mathbf V\rangle_F=\operatorname{tr}(\mathbf U^\top\mathbf V)$ and $\langle\mathbf U,\mathbf V\rangle_{\boldsymbol\Sigma}=\langle\mathbf U\boldsymbol\Sigma^{1/2},\mathbf V\boldsymbol\Sigma^{1/2}\rangle_F$. The associated norm is $\|\mathbf U\|_{\boldsymbol\Sigma}=\|\mathbf U\boldsymbol\Sigma^{1/2}\|_F$. Constants introduced in a proof are local to that proof.}

\subsection{Data Model, Population Risk, and Gradient Dynamics}
\label{app:lift-data}

\noindent\textbf{The covariance construction.}
In the latent-factor construction of Section~\ref{subsec:pbv4-formulation}, all Gaussian variables have mean zero and are independent. Therefore $\mathbb E\mathbf x=\mathbf0$ and
\begin{equation}
 \mathbb E[\mathbf x\mathbf x^\top]
 =\lambda_0\mathbf I_d+\sum_{k=1}^r\nu_k\mathbf u_k\mathbf u_k^\top
 =\boldsymbol\Sigma.
\label{eq:app-lift-covariance}
\end{equation}
The sum is Gaussian because it is a linear transformation of jointly Gaussian variables. Thus the construction has exactly the distribution stated in the main text. Moreover, $\boldsymbol\Sigma\succeq\lambda_0\mathbf I_d\succ\mathbf0$, whether or not the pattern directions are orthogonal.

\noindent\textbf{Population risk.}
Substituting $\mathbf y=\mathbf M_*\mathbf x+\boldsymbol\xi$ into the sample loss gives
\begin{equation}
 \begin{aligned}
 f(\mathbf A,\mathbf B)
 &=\frac12\mathbb E\| (\mathbf M-\mathbf M_*)\mathbf x-\boldsymbol\xi\|_2^2\\
 &=\frac12\operatorname{tr}\!\left[
       (\mathbf M-\mathbf M_*)\boldsymbol\Sigma
       (\mathbf M-\mathbf M_*)^\top\right]+\frac{d\sigma^2}{2}.
 \end{aligned}
\label{eq:app-lift-population-risk}
\end{equation}
The mixed term vanishes by independence and zero mean of the noise, while $\mathbb E\|\boldsymbol\xi\|_2^2=d\sigma^2$. Expanding $\boldsymbol\Sigma$ proves Eq.~\eqref{eq:pbv4-risk}. In particular, every comparison of predictors has the same additive noise constant.

\noindent\textbf{Gradients and fresh batches.}
Differentiation of the sample loss yields
\begin{equation}
 \begin{aligned}
 \nabla_{\mathbf A}F
 &=\mathbf B^\top(\mathbf B\mathbf A\mathbf x-\mathbf y)\mathbf x^\top,\\
 \nabla_{\mathbf B}F
 &=(\mathbf B\mathbf A\mathbf x-\mathbf y)\mathbf x^\top\mathbf A^\top.
 \end{aligned}
\label{eq:app-lift-sample-gradients}
\end{equation}
\polishrev{All entries have finite expectations under the Gaussian model. Taking expectations gives $\nabla_{\mathbf A}f=\mathbf B^\top(\mathbf M-\mathbf M_*)\boldsymbol\Sigma$ and $\nabla_{\mathbf B}f=(\mathbf M-\mathbf M_*)\boldsymbol\Sigma\mathbf A^\top$. A fresh batch is independent of the current training history, conditional on that history. Therefore, averaging Eq.~\eqref{eq:app-lift-sample-gradients} gives conditionally unbiased gradients.}

For population gradient flow, the product rule gives
\begin{equation}
 \frac{\mathrm d\mathbf M}{\mathrm dt}
 =-\mathbf B\mathbf B^\top(\mathbf M-\mathbf M_*)\boldsymbol\Sigma
  -(\mathbf M-\mathbf M_*)\boldsymbol\Sigma\mathbf A^\top\mathbf A.
\label{eq:app-lift-product-flow}
\end{equation}
\polishrev{Multiplying by $\mathbf u_{B,i}^\top$ and $\mathbf v_{A,j}$ at the reference state, and using their eigenvector relations with $\mathbf B\mathbf B^\top$ and $\mathbf A^\top\mathbf A$, proves Eq.~\eqref{eq:pbv4-flow}. We take this instantaneous product derivative in the fixed current bases.}

Finally, expanding the two separate SVDs gives $m_{ij}=\beta_i\alpha_j\mathbf v_{B,i}^\top\mathbf u_{A,j}$. Since $\mathbf U_B$ and $\mathbf V_A$ are orthogonal,
\begin{equation}
 \|\mathbf M-\mathbf M_*\|_F^2
 =\|\mathbf U_B^\top(\mathbf M-\mathbf M_*)\mathbf V_A\|_F^2
 =\sum_{i,j}(m_{ij}-t_{ij})^2.
\label{eq:app-lift-response-coordinates}
\end{equation}
This identity concerns the background Frobenius term of the risk. The additional pattern terms retain the covariance weights in Eq.~\eqref{eq:pbv4-risk}.

\subsection{Spectral Identities and the Size of a Shaping Step}
\label{app:lift-spectral-identities}

\begin{lemma}[Directional gains and shaping displacement]
\label{lem:app-lift-shape}
For any nonzero rectangular matrix $\mathbf W$, let $R=\|\mathbf W\|_F$ and let $p_i=\sigma_i(\mathbf W)^2/R^2$. For $0\le\kappa<1$, $\Phi_\kappa$ preserves $R$, rank, and the original singular directions. The multiplier in each such direction is
\begin{equation}
 g_i(\kappa)
 =\frac{1-\kappa p_i}{[\sum_kp_k(1-\kappa p_k)^2]^{1/2}},
 \qquad
 g_i'(0)=\sum_kp_k^2-p_i.
\label{eq:app-lift-directional-gain}
\end{equation}
Writing $q_W=\sum_i p_i^2$ and $v_W=\sum_i p_i(p_i-q_W)^2$, the displacement satisfies
\begin{equation}
 \|\Phi_\kappa(\mathbf W)-\mathbf W\|_F
 \le\frac{\kappa R\sqrt{v_W}}{1-\kappa q_W}
 \le\frac{\kappa R}{1-\kappa}.
\label{eq:app-lift-shape-displacement}
\end{equation}
\newrev{The operator displacement also satisfies $\|\Phi_\kappa(\mathbf W)-\mathbf W\|_{\mathrm{op}}\le\kappa\|\mathbf W\|_{\mathrm{op}}/(1-\kappa)$.}
For $a,b\ge0$ and $b<1+a$, the map in Eq.~\eqref{eq:method-shape} equals $\Phi_{b/(1+a)}$.
\end{lemma}

\begin{proof}
Put $\mathbf X=\mathbf W/R$. In a compact SVD, the matrix $\mathbf X-\kappa\mathbf X\mathbf X^\top\mathbf X$ has singular amplitudes $\sqrt{p_i}(1-\kappa p_i)$. They are positive precisely where the original amplitudes are positive, since $1-\kappa p_i\ge1-\kappa>0$. Its squared Frobenius norm is $\sum_i p_i(1-\kappa p_i)^2$. Normalizing it and restoring $R$ proves the gain formula and the norm, rank, and direction assertions. The statement refers to the original singular directions, without requiring their order to remain unchanged for every $\kappa<1$.

The denominator equals one at zero, and its derivative there is $-q_W$. Differentiating the quotient proves $g_i'(0)=q_W-p_i$. For two positive amplitudes with $p_i<p_j$, the ratio of their multipliers is $(1-\kappa p_i)/(1-\kappa p_j)>1$ when $\kappa>0$. An originally zero amplitude remains zero.
\newrev{The normalizing denominator lies in $[1-\kappa,1]$, so $1-\kappa\le g_i(\kappa)\le1/(1-\kappa)$. Thus $|g_i-1|\le\kappa/(1-\kappa)$, which proves the operator displacement bound used in the supplementary convergence argument.}

For the displacement bound, observe that
\begin{equation}
 \sum_i p_i(1-\kappa p_i)^2
 =(1-\kappa q_W)^2+\kappa^2v_W.
\label{eq:app-lift-normalizer-variance}
\end{equation}
The two matrices have equal Frobenius norm $R$, and their normalized inner product is $(1-\kappa q_W)/[(1-\kappa q_W)^2+\kappa^2v_W]^{1/2}$. Hence
\begin{equation}
 \frac{\|\Phi_\kappa(\mathbf W)-\mathbf W\|_F^2}{R^2}
 =2\left[1-\frac{1-\kappa q_W}
 {\sqrt{(1-\kappa q_W)^2+\kappa^2v_W}}\right]
 \le\frac{\kappa^2v_W}{(1-\kappa q_W)^2}.
\label{eq:app-lift-displacement-calculation}
\end{equation}
The inequality uses $2[1-(1+x)^{-1/2}]\le x$ for $x\ge0$. Since $q_W\le1$ and $v_W\le1$, taking square roots proves Eq.~\eqref{eq:app-lift-shape-displacement}. At $\mathbf W=\mathbf0$, the continuous zero extension has zero displacement.

Finally, factor $1+a$ out of both the numerator and its norm in Eq.~\eqref{eq:method-shape}. The resulting effective strength is $\kappa=b/(1+a)$, proving the equivalence.
\end{proof}

Applying this lemma to the separate SVDs of $\mathbf A$ and $\mathbf B$ gives
\begin{equation}
 \mathbf u_{B,i}^\top\mathbf B_h\mathbf A_h\mathbf v_{A,j}
 =g_{B,i}(h\rho_B)g_{A,j}(h\rho_A)m_{ij},
\label{eq:app-lift-shaped-response}
\end{equation}
which proves Eq.~\eqref{eq:pbv4-shaped-response}. The hidden directions enter only through the original coefficient $m_{ij}$, so no alignment between the two hidden singular bases is used.

\begin{cyclerevision}
\subsection{\newrev{The Actual Next-Batch Gradient and a Local Criterion}}
\label{app:feedback-gradient}

All comparisons in this subsection use the single data model in Eq.~\eqref{eq:pbv4-data}. The current factors are nonzero and are conditioned on throughout. Put $\mathbf R=\mathbf M_*-\mathbf M$ and $\boldsymbol\Sigma_{\mathrm p}=\boldsymbol\Sigma-\lambda_0\mathbf I_d$. The latter is a fixed positive semidefinite data matrix. The outer bases $\mathbf U_B,\mathbf V_A$ and the hidden bases $\mathbf V_B,\mathbf U_A$ are fixed at the reference state, with no alignment between the two hidden bases.

\noindent\textbf{Exact batch identities.}
For batch inputs and noises $\mathbf X_b,\boldsymbol\Xi_b\in\mathbb R^{d\times q}$, define $\widehat{\mathbf C}=\mathbf X_b\mathbf X_b^\top/q$ and $\widehat{\mathbf H}=(\mathbf R\mathbf X_b+\boldsymbol\Xi_b)\mathbf X_b^\top/q$. If $\Delta\mathbf M=\bar{\mathbf B}\bar{\mathbf A}-\mathbf M$, then the same batch has residual signal
\begin{equation}
 \widehat{\mathbf H}^{\mathrm L}
 =\widehat{\mathbf H}-\Delta\mathbf M\widehat{\mathbf C}.
\label{eq:app-feedback-residual-change}
\end{equation}
The sample-gradient identities in Eq.~\eqref{eq:app-lift-sample-gradients} give $\widehat{\mathbf G}_A^{\mathrm L}=-\bar{\mathbf B}^\top\widehat{\mathbf H}^{\mathrm L}$ and $\widehat{\mathbf G}_B^{\mathrm L}=-\widehat{\mathbf H}^{\mathrm L}\bar{\mathbf A}^\top$, proving Eq.~\eqref{eq:feedback-exact-next-gradient}. Subtracting the unintervened gradients gives the exact decomposition
\begin{equation}
 \begin{aligned}
 \widehat{\mathbf G}_A^{\mathrm L}-\widehat{\mathbf G}_A
 &=-(\bar{\mathbf B}-\mathbf B)^\top\widehat{\mathbf H}
       +\bar{\mathbf B}^\top\Delta\mathbf M\widehat{\mathbf C},\\
 \widehat{\mathbf G}_B^{\mathrm L}-\widehat{\mathbf G}_B
 &=-\widehat{\mathbf H}(\bar{\mathbf A}-\mathbf A)^\top
       +\Delta\mathbf M\widehat{\mathbf C}\bar{\mathbf A}^\top.
 \end{aligned}
\label{eq:app-feedback-gradient-decomposition}
\end{equation}
\polishrev{The first terms describe the altered transmission of the original batch residual signal. The second terms account for the changed residual. These identities hold for each realized batch, not only in expectation. Independence and zero mean of the label noise give $\mathbb E\widehat{\mathbf H}=\mathbf R\boldsymbol\Sigma$ and $\mathbb E\widehat{\mathbf H}^{\mathrm L}=(\mathbf R-\Delta\mathbf M)\boldsymbol\Sigma$.}

\noindent\textbf{A response-specific parameter direction.}
For fixed $(i,j)$, differentiate the scalar prediction coefficient $\mathbf u_{B,i}^\top\mathbf B\mathbf A\mathbf v_{A,j}$ with respect to its two independent parameters. Its gradients are
\begin{equation}
 \mathbf J_{A,ij}=\beta_i\mathbf v_{B,i}\mathbf v_{A,j}^\top,
 \qquad
 \mathbf J_{B,ij}=\alpha_j\mathbf u_{B,i}\mathbf u_{A,j}^\top.
\label{eq:app-feedback-response-direction}
\end{equation}
The first-order predictor change along this pair is
\begin{equation}
 \mathbf B\mathbf J_{A,ij}+\mathbf J_{B,ij}\mathbf A
 = (\beta_i^2+\alpha_j^2)\mathbf u_{B,i}\mathbf v_{A,j}^\top.
\label{eq:app-feedback-isolated-response}
\end{equation}
Thus it changes only the selected response to first order. At the intervened state the same fixed parameter pair still changes only that response, with multiplier $\beta_i\bar\beta_i+\alpha_j\bar\alpha_j$. This uses the preserved separate singular vectors and imposes no equality between $\mathbf U_A$ and $\mathbf V_B$.

For $r_{ij}=t_{ij}-m_{ij}$ and $z_{ij}=\mathbf u_{B,i}^\top\mathbf R\boldsymbol\Sigma\mathbf v_{A,j}$, projection of the mean gradients gives $-\mathbf v_{B,i}^\top\mathbb E\widehat{\mathbf G}_A\mathbf v_{A,j}=\beta_i z_{ij}$ and $-\mathbf u_{B,i}^\top\mathbb E\widehat{\mathbf G}_B\mathbf u_{A,j}=\alpha_j z_{ij}$. Consequently,
\begin{equation}
 \chi_{ij}^{\mathrm L}
 = (\beta_i\bar\beta_i+\alpha_j\bar\alpha_j)
       \frac{\mathbf u_{B,i}^\top\bar{\mathbf R}\boldsymbol\Sigma\mathbf v_{A,j}}
            {t_{ij}-\bar m_{ij}},
 \qquad
 \chi_{ij}^{0}=(\beta_i^2+\alpha_j^2)\frac{z_{ij}}{r_{ij}},
\label{eq:app-feedback-return-factorization}
\end{equation}
where $\bar{\mathbf R}=\mathbf M_*-\bar{\mathbf B}\bar{\mathbf A}$. These are directional alignments of the actual next gradient with the fixed corrective direction in Eq.~\eqref{eq:app-feedback-response-direction}, normalized by the unfinished prediction error.

We derive the local criterion for an arbitrary remaining prediction error. Let $\mathbf v=(v_A,v_B,w_A,w_B)\in\mathbb R_+^4$ and move along $(\kappa_A,\kappa_B,\delta_A,\delta_B)=h\mathbf v$. Put $q_A=\sum_j(p_j^A)^2$, $q_B=\sum_i(p_i^B)^2$, and define the relative amplitude derivatives $a_j=v_A(q_A-p_j^A)+w_A$ and $b_i=v_B(q_B-p_i^B)+w_B$. With $\mathbf L_A=\mathbf V_A\operatorname{diag}(a_j)\mathbf V_A^\top$ and $\mathbf L_B=\mathbf U_B\operatorname{diag}(b_i)\mathbf U_B^\top$, differentiation gives
\begin{equation}
 \mathbf A'_0=\mathbf A\mathbf L_A,\qquad
 \mathbf B'_0=\mathbf L_B\mathbf B,\qquad
 \mathbf D_{\mathbf v}=\mathbf M'_0
       =\mathbf L_B\mathbf M+\mathbf M\mathbf L_A.
\label{eq:app-feedback-map-derivative}
\end{equation}
Write $k_{ij}=\beta_i^2+\alpha_j^2$ and $w_{ij}(\mathbf v)=\beta_i^2b_i+\alpha_j^2a_j$. For a matrix $\mathbf V$, the notation $[\mathbf V]_{ij}$ in the rest of this subsection means $\mathbf u_{B,i}^\top\mathbf V\mathbf v_{A,j}$.

\begin{lemma}[Exact first-order criterion for returned correction]
\label{lem:feedback-local-criterion}
Suppose $k_{ij}>0$, $r_{ij}\ne0$, and $z_{ij}/r_{ij}>0$. Along the preceding intervention direction,
\begin{equation}
 \frac{\chi_{ij}'(0,\mathbf v)}{\chi_{ij}^{0}}
 =\frac{w_{ij}(\mathbf v)}{k_{ij}}
    -\frac{[\mathbf D_{\mathbf v}\boldsymbol\Sigma]_{ij}}{z_{ij}}
    +\frac{[\mathbf D_{\mathbf v}]_{ij}}{r_{ij}}.
\label{eq:app-feedback-exact-criterion}
\end{equation}
The returned corrective coefficient has strictly positive first-order growth exactly when the right-hand side is positive.
\end{lemma}

\begin{proof}
In Eq.~\eqref{eq:app-feedback-return-factorization}, the derivative of the amplitude factor at zero is $w_{ij}(\mathbf v)$, while the residual numerator has derivative $-[\mathbf D_{\mathbf v}\boldsymbol\Sigma]_{ij}$ and the residual denominator has derivative $-[\mathbf D_{\mathbf v}]_{ij}$. The product and quotient rules give
\begin{equation}
 \chi_{ij}'(0,\mathbf v)
 =w_{ij}(\mathbf v)\frac{z_{ij}}{r_{ij}}
 -k_{ij}\frac{[\mathbf D_{\mathbf v}\boldsymbol\Sigma]_{ij}}{r_{ij}}
 +k_{ij}\frac{z_{ij}[\mathbf D_{\mathbf v}]_{ij}}{r_{ij}^2}.
\label{eq:app-feedback-general-return-derivative}
\end{equation}
Dividing by $\chi_{ij}^{0}=k_{ij}z_{ij}/r_{ij}>0$ proves the result. This criterion applies to any current target residual and any positive definite covariance. It is an identity, not an assumption that the intervention is already beneficial.
\end{proof}

\subsection{Primitive Conditions for Stronger Gradient Feedback}

\begin{proof}[Proof of Theorem~\ref{thm:feedback-gradient}]
All targets and current factors are fixed in this proof. No common recovery fraction is assumed. Put $k_{ij}=\alpha_j^2+\beta_i^2$ and $L_0=\|\mathbf A\|_{\mathrm{op}}\|\mathbf B\|_{\mathrm{op}}$. Normalize a nonnegative intervention direction $\mathbf v=(v_A,v_B,w_A,w_B)$ by $\|\mathbf v\|_1=1$, and use $a_j,b_i,\mathbf D_{\mathbf v}$ from Eq.~\eqref{eq:app-feedback-map-derivative}.

\noindent\textbf{Bounds from current parameters and data.}
Since $|q_A-p_j^A|,|q_B-p_i^B|\le1$, the defining diagonal matrices obey $\|\mathbf L_A\|_{\mathrm{op}}\le v_A+w_A$ and $\|\mathbf L_B\|_{\mathrm{op}}\le v_B+w_B$. Consequently,
\begin{equation}
 \|\mathbf D_{\mathbf v}\|_{\mathrm{op}}\le L_0,
 \qquad
 k_{ij}\mu_{ij}\le w_{ij}(\mathbf v)\le k_{ij},
 \qquad(i,j)\in\mathcal I.
\label{eq:app-feedback-cone-bounds}
\end{equation}
For the middle bounds, the coefficients of $v_A,v_B$ in $w_{ij}$ are $\alpha_j^2(q_A-p_j^A)$ and $\beta_i^2(q_B-p_i^B)$. Their minimum is $k_{ij}\mu_{ij}$. The coefficients of $w_A,w_B$ are $\alpha_j^2,\beta_i^2$, each at least that minimum and no greater than $k_{ij}$. Positivity on $\mathcal I$ also gives $0\le a_j+b_i\le1$. Thus
\begin{equation}
 [\mathbf D_{\mathbf v}]_{ij}=(a_j+b_i)m_{ij},
 \qquad |[\mathbf D_{\mathbf v}]_{ij}|\le|m_{ij}|.
\label{eq:app-feedback-entry-bound}
\end{equation}
These bounds remain valid when $m_{ij}=0$.

\polishrev{Write $d_j=(\mathbf v_{A,j}^{\top}\boldsymbol\Sigma_{\mathrm p}\mathbf v_{A,j})^{1/2}$ and $e_{ij}^{\mathrm p}=[\mathbf R\boldsymbol\Sigma_{\mathrm p}]_{ij}$. Expanding the pattern covariance gives $\delta_{i,\mathrm p}=\|\mathbf u_{B,i}^{\top}\mathbf R\boldsymbol\Sigma_{\mathrm p}^{1/2}\|_2$. Therefore, Cauchy--Schwarz gives}
\begin{equation}
 |e_{ij}^{\mathrm p}|\le\delta_{i,\mathrm p}d_j,
 \qquad
 |[\mathbf D_{\mathbf v}\boldsymbol\Sigma_{\mathrm p}]_{ij}|
 \le L_0\|\boldsymbol\Sigma_{\mathrm p}\mathbf v_{A,j}\|_2.
\label{eq:app-feedback-outputwise-pattern-bounds}
\end{equation}
The first estimate only uses the dominant-pattern error in the selected output direction. Other output rows need not be fitted.

\noindent\textbf{The residual change and the transmission gain.}
Since $z_{ij}=\lambda_0r_{ij}+e_{ij}^{\mathrm p}$, substituting into Eq.~\eqref{eq:app-feedback-general-return-derivative} gives the exact cancellation
\begin{equation}
 \chi'_{ij}(0,\mathbf v)
 =\lambda_0w_{ij}(\mathbf v)
  -k_{ij}\frac{[\mathbf D_{\mathbf v}\boldsymbol\Sigma_{\mathrm p}]_{ij}}{r_{ij}}
  +e_{ij}^{\mathrm p}\left[
       \frac{w_{ij}(\mathbf v)}{r_{ij}}
       +\frac{k_{ij}[\mathbf D_{\mathbf v}]_{ij}}{r_{ij}^2}\right].
\label{eq:app-feedback-covariance-leakage}
\end{equation}
The background part of the changed residual has canceled from the normalized coefficient. The remaining terms retain all covariance-mediated residual changes.

Let $B_{ij}$ denote the left-hand side of Eq.~\eqref{eq:feedback-primitive-margin}, only within this proof. The preceding estimates imply
\begin{equation}
 \chi'_{ij}(0,\mathbf v)
 \ge k_{ij}(\lambda_0\mu_{ij}-B_{ij})>0.
\label{eq:app-feedback-primitive-derivative-margin}
\end{equation}
Define $\gamma_* =\min_{(i,j)\in\mathcal I}k_{ij}(\lambda_0\mu_{ij}-B_{ij})>0$. This is a minimum over a finite nonempty set. Moreover, $\mu_{ij}\le1/2$, since the minimum of the two weighted slopes is at most half their sum and that sum is at most $k_{ij}$. The primitive condition implies $|e_{ij}^{\mathrm p}/r_{ij}|\le\delta_{i,\mathrm p}d_j/|r_{ij}|<\lambda_0\mu_{ij}\le\lambda_0/2$. Hence $z_{ij}/r_{ij}>\lambda_0/2$ and $\chi_{ij}^{0}>0$.

\noindent\textbf{From positive derivatives to finite interventions.}
The four-parameter map is smooth near zero at the fixed nonzero factors. Since $\mathcal I$ is finite and each $r_{ij}\ne0$, choose a closed intervention box small enough that every $|\bar r_{ij}|$ remains at least $|r_{ij}|/2$. On this box the coefficients $\chi_{ij}$ are smooth. Equation~\eqref{eq:app-feedback-primitive-derivative-margin}, applied to each coordinate unit vector, bounds every partial derivative at zero below by $\gamma_*$. Continuity gives a smaller box on which they are all at least $\gamma_*/2$.

Choose $\zeta_0$ so that every nonnegative coefficient vector with $\zeta\le\zeta_0$ lies in that box. Integrating the derivatives along its segment from zero gives
\begin{equation}
 \chi_{ij}^{\mathrm L}-\chi_{ij}^{0}
 \ge\frac{\gamma_*}{2}
 (\kappa_A+\kappa_B+\delta_A+\delta_B)
 =\frac{\gamma_*}{2}\zeta>0.
\label{eq:app-feedback-uniform-gain}
\end{equation}
This proves the result uniformly over relative allocations. It requires no differentiability of a rule selecting the coefficients from the preceding training history.
\end{proof}

\noindent\textbf{The exact condition and the conservative data bound.}
\polishrev{Lemma~\ref{lem:feedback-local-criterion} gives a necessary and sufficient condition for strictly positive first-order growth along an actual intervention direction. To obtain positive first-order growth in every nonnegative direction, it is necessary and sufficient that the four coordinate derivatives in that lemma are positive. The primitive condition bounds their possibly favorable signed terms by norms. Therefore, the norm bound is sufficient but need not be necessary. Zero first-order growth can also leave higher-order gains, so the signed test is not a necessary condition for every finite intervention benefit.}

For comparison with a common partial-recovery description, suppose $r_{ij}=(1-s)m_{ij}/s$, $m_{ij}\ne0$, and $\mathbf R\boldsymbol\Sigma_{\mathrm p}=\mathbf0$. The four current-parameter predictor derivatives are
\begin{equation}
 \begin{aligned}
 \mathbf D_1&=\mathbf M\left(q_A\mathbf I-\frac{\mathbf A^{\top}\mathbf A}{\|\mathbf A\|_F^2}\right),
 &\mathbf D_2&=\left(q_B\mathbf I-\frac{\mathbf B\mathbf B^{\top}}{\|\mathbf B\|_F^2}\right)\mathbf M,\\
 \mathbf D_3&=\mathbf M,
 &\mathbf D_4&=\mathbf M.
 \end{aligned}
\label{eq:app-feedback-coordinate-derivatives}
\end{equation}
Their transmission derivatives are $w_{ij,1}=\alpha_j^2(q_A-p_j^A)$, $w_{ij,2}=\beta_i^2(q_B-p_i^B)$, $w_{ij,3}=\alpha_j^2$, and $w_{ij,4}=\beta_i^2$. With $[x]_+=\max\{x,0\}$, the exact uniform recovery threshold is
\begin{equation}
 s_0=\min_{(i,j)\in\mathcal I,\,1\le a\le4}
 \frac{\lambda_0w_{ij,a}}
 {\lambda_0w_{ij,a}+k_{ij}
       \left[[\mathbf D_a\boldsymbol\Sigma_{\mathrm p}]_{ij}/m_{ij}\right]_+}.
\label{eq:app-feedback-sharp-threshold}
\end{equation}
\polishrev{Indeed, Eq.~\eqref{eq:app-feedback-covariance-leakage} reduces to $\lambda_0w_{ij,a}-k_{ij}s[\mathbf D_a\boldsymbol\Sigma_{\mathrm p}]_{ij}/[(1-s)m_{ij}]$. A favorable or zero signed covariance term needs no restriction below one. A positive term gives the displayed threshold. Thus $s<s_0$ suffices in that specialization. Theorem~\ref{thm:feedback-gradient} permits different errors across responses and does not require $m_{ij}\ne0$ or exact pattern recovery.}

If $\boldsymbol\Sigma_{\mathrm p}\mathbf v_{A,j}=\mathbf0$, then $[\bar{\mathbf R}\boldsymbol\Sigma]_{ij}=\lambda_0\bar r_{ij}$ for every target and every intervention preserving the singular directions. Equation~\eqref{eq:app-feedback-return-factorization} proves the exact formula stated in the main text. No fit requirement remains on any other response in this special direction.

\subsection{Sampling Variability of the Returned Residual Signal}

\begin{lemma}[Finite-batch residual variance]
\label{lem:feedback-batch-variance}
Fix a current residual matrix $\mathbf R$ and unit output/input directions $\mathbf u,\mathbf v$. Let $\widehat z=\mathbf u^\top\widehat{\mathbf H}\mathbf v$ and $z=\mathbf u^\top\mathbf R\boldsymbol\Sigma\mathbf v$. For a fresh Gaussian batch of size $q$,
\begin{equation}
 \operatorname{Var}(\widehat z)
 =\frac{(\mathbf u^\top\mathbf R\boldsymbol\Sigma\mathbf R^\top\mathbf u+\sigma^2)
                  (\mathbf v^\top\boldsymbol\Sigma\mathbf v)+z^2}{q}.
\label{eq:feedback-batch-variance}
\end{equation}
\end{lemma}

\begin{proof}
For one example set $a=\mathbf u^\top\mathbf R\mathbf x$, $b=\mathbf v^\top\mathbf x$, and $\varepsilon=\mathbf u^\top\boldsymbol\xi$. The first two variables are centered jointly Gaussian, and $\varepsilon$ is independent with variance $\sigma^2$. Their product signal is $(a+\varepsilon)b$, with mean $z$. The Gaussian fourth-moment identity gives $\mathbb E[a^2b^2]=\mathbb E[a^2]\mathbb E[b^2]+2z^2$. The independent-noise contribution is $\sigma^2\mathbb E[b^2]$, and the mixed term vanishes. Subtracting $z^2$ and averaging independent examples proves the formula.
\end{proof}

\polishrev{At an intervened state, the projection of the negative gradient on the fixed response direction equals $(\beta_i\bar\beta_i+\alpha_j\bar\alpha_j)\widehat z$. Therefore, its variance contains the square of the transmission factor. Increasing transmission alone does not improve signal-to-noise ratio. The next proof retains the associated finite-step cost rather than discarding it.}

\subsection{Prediction Correction by the Next Joint Stochastic Step}
\label{app:feedback-future-risk}

\begin{proof}[Proof of Theorem~\ref{thm:feedback-future-risk}]
\polishrev{Write $z_{ij}^{\mathrm L}=[\bar{\mathbf R}\boldsymbol\Sigma]_{ij}$ and retain $\bar r_{ij}=t_{ij}-\bar m_{ij}$. The first-order corrective rate of the intervened predictor is $k_{ij}^{\mathrm L}=(\bar\beta_i^2+\bar\alpha_j^2)z_{ij}^{\mathrm L}/\bar r_{ij}$. Without intervention it is $k_{ij}^0=(\beta_i^2+\alpha_j^2)z_{ij}/r_{ij}=\chi_{ij}^0$. Here the $k$ quantities denote corrective rates.}

For sufficiently small strengths, every positive weak amplitude on $\mathcal I$ is nondecreasing, because its shaping derivative at zero is strictly positive and the radial additions are nonnegative. Theorem~\ref{thm:feedback-gradient} implies $z_{ij}^{\mathrm L}/\bar r_{ij}>0$. Consequently,
\begin{equation}
 \begin{aligned}
 k_{ij}^{\mathrm L}-k_{ij}^{0}
 &=\chi_{ij}^{\mathrm L}-\chi_{ij}^{0}
  +\bigl[\bar\beta_i(\bar\beta_i-\beta_i)
          +\bar\alpha_j(\bar\alpha_j-\alpha_j)\bigr]
                     \frac{z_{ij}^{\mathrm L}}{\bar r_{ij}}\\
 &\ge\frac{\gamma_*}{2}\zeta.
 \end{aligned}
\label{eq:app-feedback-correction-rate-gain}
\end{equation}
The first term is the stronger returned gradient in a fixed parameter direction. The second is its increased effect on prediction through the partner factors.

\noindent\textbf{Exact simultaneous-update expansion.}
The two actual factor updates multiply to
\begin{equation}
 \bar{\mathbf B}^{+}\bar{\mathbf A}^{+}
 =\bar{\mathbf M}+\eta\widehat{\mathbf Z}^{\mathrm L}
                      +\eta^2\widehat{\mathbf T}^{\mathrm L},
 \quad
 \begin{cases}
 \widehat{\mathbf Z}^{\mathrm L}
 =\bar{\mathbf B}\bar{\mathbf B}^{\top}\widehat{\mathbf H}^{\mathrm L}
       +\widehat{\mathbf H}^{\mathrm L}\bar{\mathbf A}^{\top}\bar{\mathbf A},\\
 \widehat{\mathbf T}^{\mathrm L}
 =\widehat{\mathbf H}^{\mathrm L}\bar{\mathbf M}^{\top}
                              \widehat{\mathbf H}^{\mathrm L}.
 \end{cases}
\label{eq:app-feedback-exact-joint-step}
\end{equation}
The mean of the projected entry $Z_{ij}^{\mathrm L}$ is $k_{ij}^{\mathrm L}\bar r_{ij}$, proving Eq.~\eqref{eq:feedback-next-correction}. Projecting $\widehat{\mathbf T}^{\mathrm L}$ gives $T_{ij}^{\mathrm L}$. The exact residual is $\bar r_{ij}-\eta Z_{ij}^{\mathrm L}-\eta^2T_{ij}^{\mathrm L}$, so
\begin{equation}
 \frac{\mathbb E[(t_{ij}-\bar m_{ij}^{+})^2]}{\bar r_{ij}^2}
 =1-2\eta k_{ij}^{\mathrm L}+\eta^2Q_{ij}^{\mathrm L}(\eta),
\label{eq:app-feedback-normalized-risk-expansion}
\end{equation}
where
\begin{equation}
 Q_{ij}^{\mathrm L}(\eta)
 =\frac{\mathbb E[(Z_{ij}^{\mathrm L})^2]
       -2\bar r_{ij}\mathbb ET_{ij}^{\mathrm L}
       +2\eta\mathbb E[Z_{ij}^{\mathrm L}T_{ij}^{\mathrm L}]
       +\eta^2\mathbb E[(T_{ij}^{\mathrm L})^2]}{\bar r_{ij}^2}.
\label{eq:app-feedback-risk-remainder}
\end{equation}
The same expressions at zero intervention define $Q_{ij}^0$. Thus the calculation retains both batch variability and the bilinear product of the simultaneous updates.

\noindent\textbf{A uniform bound when the intervention also vanishes.}
\polishrev{For a fixed Gaussian batch size $q\ge1$, entries of $\widehat{\mathbf H}^{\mathrm L}$ are polynomials of degree at most two in the inputs and noises. Entries of $\widehat{\mathbf Z}^{\mathrm L}$ and $\widehat{\mathbf T}^{\mathrm L}$ have degree at most two and four, respectively. Therefore, the expectations in Eq.~\eqref{eq:app-feedback-risk-remainder} use finite moments of degree at most eight.}

On the small closed coefficient box in the preceding proof, the factors, their strength derivatives and the inverse residual denominators are bounded. The moment coefficients can be differentiated under expectation using a dominating Gaussian polynomial. Their derivatives are uniformly bounded for $0\le\eta\le1$. Hence some $C_Q<\infty$ satisfies
\begin{equation}
 |Q_{ij}^{\mathrm L}(\eta)-Q_{ij}^{0}(\eta)|\le C_Q\zeta,
 \qquad (i,j)\in\mathcal I.
\label{eq:app-feedback-stochastic-difference-bound}
\end{equation}
Bounding this difference, rather than the two remainders separately, is essential for a step-size bound independent of arbitrarily small $\zeta$. Subtracting the two exact expansions gives
\begin{equation}
 \frac{\mathbb E[(t_{ij}-\bar m_{ij}^{+})^2]}{\bar r_{ij}^2}
 -\frac{\mathbb E[(t_{ij}-m_{ij}^{+})^2]}{r_{ij}^2}
 \le-\gamma_*\eta\zeta+C_Q\eta^2\zeta.
\label{eq:app-feedback-finite-step-gain}
\end{equation}
This is strictly negative if $0<\eta\le\gamma_*/[2(C_Q+1)]$.

Finally, let $k_{\min}=\min_{\mathcal I}k_{ij}^{0}>0$ and $C_0=\max_{\mathcal I,\,0\le\eta\le1}|Q_{ij}^{0}(\eta)|<\infty$. Taking
\begin{equation}
 \eta_0\le\min\!\left\{1,\frac{\gamma_*}{2(C_Q+1)},
                              \frac{k_{\min}}{C_0+1}\right\}
\label{eq:app-feedback-learning-rate-window}
\end{equation}
also makes the baseline normalized risk less than one. This proves both strict inequalities in Theorem~\ref{thm:feedback-future-risk}. The window can depend on batch size and noise, but not on the relative allocation of the sufficiently small selected intervention coefficients.
\end{proof}

\begin{proof}[Proof of Corollary~\ref{cor:feedback-zero-response}]
The preserved singular directions give $\bar m_{ij}=(1+\delta_A)(1+\delta_B)g_{A,j}(\kappa_A)g_{B,i}(\kappa_B)m_{ij}$. Thus $m_{ij}=0$ implies $\bar m_{ij}=0$. Since $r_{ij}\ne0$, both errors before the next step equal $t_{ij}\ne0$. Multiplying Theorem~\ref{thm:feedback-future-risk} by $t_{ij}^2$ proves the assertion.

\polishrev{For the actual gradient, orient the fixed parameter pair in Eq.~\eqref{eq:app-feedback-response-direction} by $\operatorname{sgn}(t_{ij})$. The negative gradient's mean projection onto this oriented direction equals $|t_{ij}|\chi_{ij}^{\mathrm L}$, compared with $|t_{ij}|\chi_{ij}^{0}$ without intervention. Theorem~\ref{thm:feedback-gradient} gives a strict increase. Both factors and the correction direction are nonzero. The zero response arises from the orthogonality of the two hidden directions.}
\end{proof}

\noindent\textbf{Moment requirements of the feedback argument.}
The two feedback theorems and the zero-response corollary also hold for independent, identically distributed inputs with mean zero, covariance $\boldsymbol\Sigma$ and finite eighth moment, and independent mean-zero label noise with covariance $\sigma^2\mathbf I$ and finite fourth moment. The gradient identities use only the first two moments. For the finite step, the single-example cross residual obeys
\begin{equation}
 \mathbb E\| (\mathbf R\mathbf x+\boldsymbol\xi)\mathbf x^\top\|_F^4
 \le8\|\mathbf R\|_{\mathrm{op}}^4\mathbb E\|\mathbf x\|_2^8
      +8\mathbb E\|\boldsymbol\xi\|_2^4\mathbb E\|\mathbf x\|_2^4<\infty.
\label{eq:app-feedback-moment-extension}
\end{equation}
The same domination applies to coefficient derivatives on the bounded intervention box, completing the proof without Gaussianity. This extension does not assert the Gaussian variance formula of Lemma~\ref{lem:feedback-batch-variance} or the separate Gaussian statistical identity in Section~\ref{subsec:pbv4-generalization} for non-Gaussian data.

\subsection{\newrev{Conditioning on the Training History and Completing a Cycle}}
\label{app:feedback-cycle}

Let $\mathcal F_t$ contain the training history through the ordinary batch-$t$ update, as well as any randomness used to select the intervention. The reference factors, the selected coefficients, the current singular directions, and the intervened state are then $\mathcal F_t$-measurable. Draw batch $t+1$ independently. All preceding sample identities still hold, and the expectations become conditional expectations given $\mathcal F_t$.

For each response direction fixed at that cycle's reference state, Eq.~\eqref{eq:app-feedback-normalized-risk-expansion} gives the exact conditional identity
\begin{equation}
 \mathbb E[(r_{t+1,ij}^{\mathrm{pre}})^2\mid\mathcal F_t]
 = (r_{t,ij}^{\mathrm{post}})^2
   \big[1-2\eta_{t+1}k_{t,ij}^{\mathrm L}
                +\eta_{t+1}^2Q_{t,ij}^{\mathrm L}(\eta_{t+1})\big].
\label{eq:app-feedback-conditional-cycle}
\end{equation}
Here $r^{\mathrm{post}}$ is the error after the current intervention, and $r^{\mathrm{pre}}$ is the error after the next ordinary update and before the next intervention. Both use the directions fixed for this comparison. Under the main hypotheses, the normalized conditional factor is smaller than that of the counterfactual next step from the same reference state without the current intervention. This proves a causal, state-conditioned feedback statement for the actual streaming process.

At the next cycle, the new reference state changes both the signal and the factors that transmit it. If the hypotheses continue to hold, the same conditional comparison applies again. This does not identify the reference state with the state of a separately trained baseline trajectory. Nor does it multiply gains measured in different rotating bases. Such a trajectory comparison requires a common tracked prediction risk and control of the intervening states.

For a fixed data pattern $\mathbf u_k$, define its prediction-error contribution by $\mathcal L_k=\nu_k\|\mathbf R\mathbf u_k\|_2^2/2$. Its next-step first-order decrease under joint SGD is
\begin{equation}
 -\left.\frac{\mathrm d}{\mathrm d\eta}\mathbb E\mathcal L_k(\mathbf A^+,\mathbf B^+)\right|_{\eta=0}
 =\nu_k\left\langle\mathbf R\mathbf u_k,
  (\mathbf B\mathbf B^\top\mathbf R\boldsymbol\Sigma
     +\mathbf R\boldsymbol\Sigma\mathbf A^\top\mathbf A)\mathbf u_k
                   \right\rangle.
\label{eq:app-feedback-fixed-data-pattern}
\end{equation}
\polishrev{This identity follows by differentiating its squared prediction error and using the unbiased mean predictor update. It retains interactions between overlapping patterns. The response theorem describes part of this transmission process. An improvement in every fixed pattern $\mathbf u_k$ would additionally require control of the interactions between patterns. The full population-risk results below include the covariance-weighted pattern contributions.}

\end{cyclerevision}

\subsection{Local Benefit with Imperfectly Learned Responses}
\label{app:lift-local-benefit}

The following estimates derive the useful local correlations directly from Assumption~\ref{ass:pbv4-partial-recovery}. No sign condition on a derived gradient or intervention matrix is added.

\begin{lemma}[Correlations implied by partial recovery]
\label{lem:app-lift-local-correlations}
Fix the current nonzero factors, their separate singular bases, $s\in(0,1)$, and $\rho_A,\rho_B>0$. Put $q_A=\sum_k(p_k^A)^2$, $q_B=\sum_k(p_k^B)^2$, and $a_{ij}=\rho_A(q_A-p_j^A)+\rho_B(q_B-p_i^B)$. Let $\mathbf D$ be the matrix whose coordinates in the output basis $\mathbf U_B$ and input basis $\mathbf V_A$ are $a_{ij}m_{ij}$. Then $\mathbf D=(\mathrm d/\mathrm dh)(\mathbf B_h\mathbf A_h)|_{h=0}$. Under Assumption~\ref{ass:pbv4-partial-recovery},
\begin{equation}
 \begin{aligned}
 \langle\mathbf M_*-\mathbf M,\mathbf D\rangle_{\boldsymbol\Sigma}
 &\ge\lambda_0\frac{1-s}{s}
       \sum_{(i,j)\in\mathcal W}a_{ij}m_{ij}^2\\
 &\quad-\epsilon\left[
     \frac{\lambda_0}{s}\|\mathbf D\|_F
     +\left(\sum_k\nu_k\|\mathbf D\mathbf u_k\|_2^2\right)^{1/2}
                         \right],
 \end{aligned}
\label{eq:app-lift-shaping-correlation}
\end{equation}
and
\begin{equation}
 \begin{aligned}
 \langle\mathbf M_*-\mathbf M,\mathbf M\rangle_{\boldsymbol\Sigma}
 &\ge\lambda_0\frac{1-s}{s}
       \sum_{(i,j)\in\mathcal W}m_{ij}^2\\
 &\quad-\epsilon\left[
     \frac{\lambda_0}{s}\|\mathbf M\|_F
     +\left(\sum_k\nu_k\|\mathbf M\mathbf u_k\|_2^2\right)^{1/2}
                         \right].
 \end{aligned}
\label{eq:app-lift-radial-correlation}
\end{equation}
Both leading positive terms are strictly positive. Thus both correlations remain positive for sufficiently small $\epsilon$. Also, $\|\mathbf M_*\|_F\le(\|\mathbf M\|_F+\epsilon)/s$.
\end{lemma}

\begin{proof}
Differentiating Eq.~\eqref{eq:app-lift-shaped-response} at zero and using Lemma~\ref{lem:app-lift-shape} gives the stated coordinates of $\mathbf D$. For $(i,j)\in\mathcal W$, both $q_A-p_j^A$ and $q_B-p_i^B$ are positive, so $a_{ij}>0$. At least one corresponding $m_{ij}$ is nonzero by assumption. This proves strict positivity of the two leading terms.

The response relations give
\begin{equation}
 t_{ij}-m_{ij}
 =\begin{cases}
    \dfrac{1-s}{s}m_{ij}-\dfrac{e_{ij}}s,
        &(i,j)\in\mathcal W,\\[3pt]
    -e_{ij},&(i,j)\notin\mathcal W.
   \end{cases}
\label{eq:app-lift-response-residual}
\end{equation}
It follows that
\begin{equation}
 \begin{aligned}
 \langle\mathbf M_*-\mathbf M,\mathbf D\rangle_F
 &=\frac{1-s}{s}\sum_{\mathcal W}a_{ij}m_{ij}^2
   -\frac1s\sum_{\mathcal W}e_{ij}a_{ij}m_{ij}
   -\sum_{\mathcal W^c}e_{ij}a_{ij}m_{ij}\\
 &\ge\frac{1-s}{s}\sum_{\mathcal W}a_{ij}m_{ij}^2
       -\frac{\epsilon}{s}\|\mathbf D\|_F.
 \end{aligned}
\label{eq:app-lift-background-shaping}
\end{equation}
The last line uses Cauchy--Schwarz, $s<1$, and $\sum e_{ij}^2\le\epsilon^2$. Replacing $a_{ij}m_{ij}$ by $m_{ij}$ gives the corresponding bound for $\langle\mathbf M_*-\mathbf M,\mathbf M\rangle_F$.

For either $\mathbf V=\mathbf D$ or $\mathbf V=\mathbf M$, the pattern part satisfies
\begin{equation}
 \left|\sum_k\nu_k
   \langle(\mathbf M_*-\mathbf M)\mathbf u_k,
                         \mathbf V\mathbf u_k\rangle\right|
 \le\epsilon
        \left(\sum_k\nu_k\|\mathbf V\mathbf u_k\|_2^2\right)^{1/2}.
\label{eq:app-lift-pattern-error-control}
\end{equation}
Combining this with the background bounds and the covariance decomposition proves Eqs.~\eqref{eq:app-lift-shaping-correlation} and \eqref{eq:app-lift-radial-correlation}. All factors multiplying $\epsilon$ depend only on the fixed reference state and the fixed covariance construction. Consequently, one may choose an $\epsilon_0>0$ so that each correlation is at least half its strictly positive leading term whenever $\epsilon<\epsilon_0$.

Finally, the target coordinates are $(m_{ij}-e_{ij})/s$ on $\mathcal W$ and $m_{ij}-e_{ij}$ elsewhere. Their Frobenius norm is at most $(\|\mathbf M\|_F+\epsilon)/s$, proving the last assertion.
\end{proof}

\begin{proof}[Proof of Theorem~\ref{thm:pbv4-shaping-benefit}]
Set $\mathbf M_h=\mathbf B_h\mathbf A_h$. Choose $\epsilon_0\le1$ using Lemma~\ref{lem:app-lift-local-correlations}, and denote the positive leading term in Eq.~\eqref{eq:app-lift-shaping-correlation} by $\delta_{\mathrm{sh}}$. For $\epsilon<\epsilon_0$,
\begin{equation}
 \left.\frac{\mathrm d}{\mathrm dh}f(\mathbf A_h,\mathbf B_h)\right|_{h=0}
 =-\langle\mathbf M_*-\mathbf M,\mathbf D\rangle_{\boldsymbol\Sigma}
 \le-\frac{\delta_{\mathrm{sh}}}{2}<0.
\label{eq:app-lift-negative-shaping-derivative}
\end{equation}
To make the permitted $h$ uniform over the allowed deviations, fix $\bar h>0$ with $\bar h\max\{\rho_A,\rho_B\}<1$. The spectral normalizers stay positive on $[0,\bar h]$, and $\mathbf M_h$ has continuous derivatives of every order there. Let $C_a=\sup_{0\le h\le\bar h}\|\mathbf M_h^{(a)}\|_F$ for $a=0,1,2$. These constants depend only on the current factors and the two strengths. By the target norm bound in the lemma,
\begin{equation}
 \begin{aligned}
 \left|\frac{\mathrm d^2}{\mathrm dh^2}f(\mathbf A_h,\mathbf B_h)\right|
 &\le\|\boldsymbol\Sigma\|_{\mathrm{op}}
 \left[C_1^2+
   \left(C_0+\frac{\|\mathbf M\|_F+1}{s}\right)C_2\right]
 =B_{\mathrm{sh}}.
 \end{aligned}
\label{eq:app-lift-uniform-shaping-remainder}
\end{equation}
Indeed, the second derivative equals $\|\mathbf M_h'\|_{\boldsymbol\Sigma}^2+\langle\mathbf M_h-\mathbf M_*,\mathbf M_h''\rangle_{\boldsymbol\Sigma}$.

Taylor's theorem now gives
\begin{equation}
 f(\mathbf A_h,\mathbf B_h)-f(\mathbf A,\mathbf B)
 \le-\frac{\delta_{\mathrm{sh}}}{2}h
       +\frac{B_{\mathrm{sh}}}{2}h^2.
\label{eq:app-lift-shaping-taylor}
\end{equation}
For example, taking $h_0\le\min\{\bar h,\delta_{\mathrm{sh}}/[2(B_{\mathrm{sh}}+1)]\}$ makes the right side strictly negative for $0<h<h_0$. This proves the theorem with constants uniform over the deviations in the stated range.

If a dominant pattern is exactly fitted at the reference state, its change in loss is $\nu_k\|(\mathbf M_h-\mathbf M)\mathbf u_k\|_2^2/2=O(h^2)$. For an imperfectly fitted pattern, its linear contribution is bounded by Eq.~\eqref{eq:app-lift-pattern-error-control}. These observations justify the discussion following the theorem.
\end{proof}

\subsection{Reference Compensation and Finite Radial Gains}
\label{app:lift-reference-compensation}

\noindent\textbf{Directional gains.}
For $p_{\max}^W=\max_i p_i^W$ and $q_W=\sum_i(p_i^W)^2$, substitution of the definition of $c_W^*$ gives
\begin{equation}
 c_W^*(\kappa)g_{W,i}(\kappa)
 =\frac{1-\kappa p_i^W}{1-\kappa p_{\max}^W}.
\label{eq:app-lift-reference-directional-gain}
\end{equation}
Both numerator and denominator are positive. The ratio is one in an original maximal direction and is larger than one in any smaller positive direction when $\kappa>0$. Zero amplitudes remain zero. Also, each $1-\kappa p_i^W\ge1-\kappa p_{\max}^W$, so their weighted root mean square is at least $1-\kappa p_{\max}^W$. Hence $c_W^*(\kappa)\ge1$. This proves all the directional assertions accompanying Eq.~\eqref{eq:pbv4-compensated-gains}.

\begin{lemma}[Exact comparison for a radial change]
\label{lem:app-lift-radial-comparison}
Fix a nonzero predictor $\mathbf V$ and a scalar $C>0$. With $Q=\|\mathbf V\|_{\boldsymbol\Sigma}^2$ and $S=\langle\mathbf M_*-\mathbf V,\mathbf V\rangle_{\boldsymbol\Sigma}$, the change in population loss is
\begin{equation}
 \frac12\|C\mathbf V-\mathbf M_*\|_{\boldsymbol\Sigma}^2
 -\frac12\|\mathbf V-\mathbf M_*\|_{\boldsymbol\Sigma}^2
 =-(C-1)S+\frac{(C-1)^2}{2}Q.
\label{eq:app-lift-radial-identity}
\end{equation}
For $C>1$, this change is negative exactly when $0<C-1<2S/Q$. Equivalently, if $C_{\mathrm{opt}}=\langle\mathbf V,\mathbf M_*\rangle_{\boldsymbol\Sigma}/Q$, the improving interval is $1<C<2C_{\mathrm{opt}}-1$.
\end{lemma}

\begin{proof}
Write $C\mathbf V-\mathbf M_*=(\mathbf V-\mathbf M_*)+(C-1)\mathbf V$ and expand the squared norm. This proves Eq.~\eqref{eq:app-lift-radial-identity}. Since $Q>0$, division by $C-1>0$ gives the criterion. Finally, $S/Q=C_{\mathrm{opt}}-1$, and differentiation of the quadratic in $C$ verifies the expression for its unconstrained optimal scale.
\end{proof}

\begin{proof}[Proof of Theorem~\ref{thm:pbv4-compensation-benefit}]
Let $\mathbf M_h=\mathbf B_h\mathbf A_h$ and define $S_h=\langle\mathbf M_*-\mathbf M_h,\mathbf M_h\rangle_{\boldsymbol\Sigma}$ and $Q_h=\|\mathbf M_h\|_{\boldsymbol\Sigma}^2$. By Lemma~\ref{lem:app-lift-local-correlations}, choose $\epsilon_0\le1$ so that $S_0$ is at least half the positive leading term in Eq.~\eqref{eq:app-lift-radial-correlation}. By reducing $h_0$ if necessary, there are constants $S_{\min}>0$ and $Q_{\max}<\infty$ for which
\begin{equation}
 S_h\ge S_{\min},\qquad 0<Q_h\le Q_{\max},
 \qquad 0\le h\le h_0.
\label{eq:app-lift-uniform-radial-window}
\end{equation}
These constants can be chosen uniformly for $\epsilon<\epsilon_0$. To see this explicitly, $\mathbf M_h\to\mathbf M$ uniformly on a sufficiently small $h$-interval, and
\begin{equation}
 |S_h-S_0|
 \le\|\boldsymbol\Sigma\|_{\mathrm{op}}
 \left[(\|\mathbf M_*\|_F+2\|\mathbf M\|_F)\|\mathbf M_h-\mathbf M\|_F
        +\|\mathbf M_h-\mathbf M\|_F^2\right].
\label{eq:app-lift-radial-continuity}
\end{equation}
The target norm is uniformly bounded by Lemma~\ref{lem:app-lift-local-correlations}. Also, $\mathbf M\ne\mathbf0$ because at least one weak response is nonzero, and $\boldsymbol\Sigma\succ\mathbf0$. This ensures $Q_h>0$ near zero.

\polishrev{Let $C_*(h)=c_A^*(h\rho_A)c_B^*(h\rho_B)$. A nonzero weak response has $p_j^A>0$ and $p_i^B>0$, with $p_j^A<q_A$ and $p_i^B<q_B$. Thus the positive energies of each factor are not all equal. Since $q_W$ is a weighted average of its positive energies, $p_{\max}^W>q_W$ for each of these factors. Therefore, the directional calculation above gives $C_*(h)>1$ for every sufficiently small $h>0$, while $C_*(h)\to1$ as $h\to0$. More explicitly,}
\begin{equation}
 C_*(h)=1+h\left[\rho_A(p_{\max}^A-q_A)
                         +\rho_B(p_{\max}^B-q_B)\right]+O(h^2),
\label{eq:app-lift-reference-radial-expansion}
\end{equation}
and the displayed linear coefficient is strictly positive.

Reduce $h_0$ so that $C_*(h)-1<2S_{\min}/Q_{\max}$. The compensated product is $\mathbf B_h^{\mathrm c}\mathbf A_h^{\mathrm c}=C_*(h)\mathbf M_h$, so Lemma~\ref{lem:app-lift-radial-comparison} proves $f(\mathbf A_h^{\mathrm c},\mathbf B_h^{\mathrm c})<f(\mathbf A_h,\mathbf B_h)$. Reducing $\epsilon_0,h_0$ to also satisfy Theorem~\ref{thm:pbv4-shaping-benefit} gives the complete strict ordering.

The same radial identity proves the finite-compensation interval stated after the theorem by taking $\mathbf V=\mathbf M_{\mathrm{sh}}$. Equation~\eqref{eq:app-lift-uniform-radial-window} ensures $C_{\mathrm{opt}}>1$ for small shaping strengths, so that interval is nonempty.
\end{proof}

\begin{cyclerevision}
\begin{corollary}[Fresh-sample risk after a complete local cycle]
\label{cor:feedback-complete-cycle}
Fix the nonzero reference factors and $s$ in Assumption~\ref{ass:pbv4-partial-recovery}. There exist $\epsilon_0,\zeta_0,\eta_0>0$ such that $\epsilon<\epsilon_0$, $0<\zeta<\zeta_0$, and $0<\eta<\eta_0$ imply
\begin{equation}
 \mathbb E f(\bar{\mathbf A}^+,\bar{\mathbf B}^+)
 <\mathbb E f(\mathbf A^+,\mathbf B^+).
\label{eq:app-feedback-complete-cycle-risk}
\end{equation}
\end{corollary}

\begin{proof}
We first establish a uniform direct-risk margin for the four-parameter intervention, rather than relying on an equality of the two pre-step predictions. At zero intervention, the derivatives of the predictor in the $\kappa_A,\kappa_B$ directions have response coefficients $(q_A-p_j^A)m_{ij}$ and $(q_B-p_i^B)m_{ij}$, respectively. The two radial directions both have predictor derivative $\mathbf M$. Expanding the risk derivative as $-\langle\mathbf R,\mathbf M'\rangle_{\boldsymbol\Sigma}$ and applying the background and dominant-pattern estimates in Lemma~\ref{lem:app-lift-local-correlations} separately to these directions shows that each of the four derivatives is strictly negative for sufficiently small $\epsilon$. The positive background terms are nonzero because $\mathcal W_+\ne\varnothing$. The admissible targets form a bounded set because $\|\mathbf M_*\|_F\le(\|\mathbf M\|_F+\epsilon)/s$. Continuity on its closure and a sufficiently small closed intervention box then give $d_*>0$ and a smaller intervention neighborhood such that
\begin{equation}
 f(\bar{\mathbf A},\bar{\mathbf B})-f(\mathbf A,\mathbf B)
 \le-d_*\zeta.
\label{eq:app-feedback-direct-cone-margin}
\end{equation}
\polishrev{For clarity, the shaping direction for $\kappa_A$ uses the correlation estimate with $a_{ij}=q_A-p_j^A$, and that for $\kappa_B$ uses $a_{ij}=q_B-p_i^B$. The proof requires strict positivity on $\mathcal W$ and permits either partner strength to be zero.}

The exact product update in Eq.~\eqref{eq:app-feedback-exact-joint-step} gives an expected full-risk polynomial in $\eta$ of degree at most four. Its constant term is the pre-step risk, and the coefficient of $-\eta$ is $\|\nabla_A f\|_F^2+\|\nabla_B f\|_F^2$. The other coefficients are finite Gaussian moments. On this compact set their changes between intervened and reference states are bounded by a constant times $\zeta$, by the polynomial and smoothness argument used for Eq.~\eqref{eq:app-feedback-stochastic-difference-bound}. For $0\le\eta\le1$, this yields a finite $C_f$ with
\begin{equation}
 \left|
 \{\mathbb Ef(\bar{\mathbf A}^+,\bar{\mathbf B}^+)-f(\bar{\mathbf A},\bar{\mathbf B})\}
 -\{\mathbb Ef(\mathbf A^+,\mathbf B^+)-f(\mathbf A,\mathbf B)\}
 \right|\le C_f\eta\zeta.
\label{eq:app-feedback-full-step-continuity}
\end{equation}
\polishrev{Combining the two bounds and choosing $\eta<d_*/[2(C_f+1)]$ proves Eq.~\eqref{eq:app-feedback-complete-cycle-risk}. The additive irreducible noise term is the same for both branches, so this also compares expected loss on a fresh independent test example. This corollary includes the immediate intervention gain. Theorem~\ref{thm:feedback-future-risk} separately compares subsequent learning through normalized errors.}
\end{proof}
\end{cyclerevision}

\subsection{Finite-Sample Generalization of the Joint Intervention}
\label{app:lift-generalization}

The statistical proof keeps the dependence of the fitted factors on the training labels. We first control the full matrix transformation, including changes in its singular directions, and then apply a Gaussian risk identity.

\begin{lemma}[Regularity of the jointly shaped and compensated factor]
\label{lem:app-lift-reference-regularity}
For $0\le\kappa\le\bar\kappa<1$, let $\mathcal T_\kappa(\mathbf W)=c_W^*(\kappa)\Phi_\kappa(\mathbf W)$ at nonzero matrices and set $\mathcal T_\kappa(\mathbf0)=\mathbf0$. The increment $\mathcal U_\kappa=\mathcal T_\kappa-\mathrm{Id}$ is globally Lipschitz in Frobenius norm, with
\begin{equation}
 \operatorname{Lip}(\mathcal U_\kappa)
 \le\frac{10\kappa}{(1-\bar\kappa)^2}.
\label{eq:app-lift-factor-increment-lipschitz}
\end{equation}
Also,
\begin{equation}
 \|\mathcal T_\kappa(\mathbf W)\|_{\mathrm{op}}
 \le\frac{\|\mathbf W\|_{\mathrm{op}}}{1-\kappa},
 \qquad
 \|\mathcal U_\kappa(\mathbf W)\|_{\mathrm{op}}
 \le\frac{\kappa\|\mathbf W\|_{\mathrm{op}}}{1-\kappa}.
\label{eq:app-lift-reference-operator-bounds}
\end{equation}
These statements hold for arbitrary rectangular matrices.
\end{lemma}

\begin{proof}
For $\mathbf W\ne\mathbf0$, write $r=\|\mathbf W\|_F$ and $p_{\max}(\mathbf W)=\|\mathbf W\|_{\mathrm{op}}^2/r^2$. Cancellation of the two normalization factors gives
\begin{equation}
 \mathcal T_\kappa(\mathbf W)
 =\frac{\mathbf W-\kappa\mathbf W\mathbf W^\top\mathbf W/r^2}
             {1-\kappa p_{\max}(\mathbf W)}.
\label{eq:app-lift-reference-explicit}
\end{equation}
Introduce $\mathcal F(\mathbf W)=\mathbf W\mathbf W^\top\mathbf W/r^2$ and $\mathcal K(\mathbf W)=p_{\max}(\mathbf W)\mathbf W-\mathcal F(\mathbf W)$. Thus $\mathcal U_\kappa(\mathbf W)=\kappa\mathcal K(\mathbf W)/(1-\kappa p_{\max}(\mathbf W))$.

We bound derivatives in the Frobenius norm. For a perturbation $\mathbf H$, direct differentiation gives
\begin{equation}
 \begin{aligned}
 D\mathcal F_{\mathbf W}[\mathbf H]
 &=\frac{\mathbf H\mathbf W^\top\mathbf W
       +\mathbf W\mathbf H^\top\mathbf W
       +\mathbf W\mathbf W^\top\mathbf H}{r^2}\\
 &\quad-\frac{2\langle\mathbf W,\mathbf H\rangle_F}{r^4}
              \mathbf W\mathbf W^\top\mathbf W.
 \end{aligned}
\label{eq:app-lift-cubic-derivative}
\end{equation}
Each of the first three terms has norm at most $\|\mathbf H\|_F$, while the last has norm at most $2\|\mathbf H\|_F$. Therefore $\|D\mathcal F\|_{F\to F}\le5$. The squared operator norm is locally Lipschitz, and at its differentiability points the quotient rule gives
\begin{equation}
 |Dp_{\max,\mathbf W}[\mathbf H]|
 \le\frac{4}{r}\|\mathbf H\|_F.
\label{eq:app-lift-max-energy-derivative}
\end{equation}
The bound also holds for the weak derivative. This treatment permits repeated largest singular values.

In the original singular directions, $\mathcal K$ has amplitudes $\sigma_i(\mathbf W)(p_{\max}-p_i)$. Hence $\|\mathcal K(\mathbf W)\|_F\le r$. The product rule and the preceding bounds give $\|D\mathcal K\|_{F\to F}\le4+1+5=10$. Consequently,
\begin{equation}
 \begin{aligned}
 \|D\mathcal U_\kappa\|_{F\to F}
 &\le\frac{10\kappa}{1-\kappa}
       +\frac{4\kappa^2}{(1-\kappa)^2}\\
 &=\frac{\kappa(10-6\kappa)}{(1-\kappa)^2}
 \le\frac{10\kappa}{(1-\bar\kappa)^2}
 \end{aligned}
\label{eq:app-lift-reference-derivative-bound}
\end{equation}
\polishrev{almost everywhere away from zero. The same representation gives $\|\mathcal U_\kappa(\mathbf W)\|_F\le\kappa r/(1-\kappa)$, so the zero extension is continuous. The uniform weak derivative bound implies the global Lipschitz estimate. One can obtain it by integrating on almost every line segment, then passing to arbitrary endpoints by continuity. We split a segment that passes through zero at that point. Thus no differentiability of the fitted SVD is required.}

Finally, Eq.~\eqref{eq:app-lift-reference-explicit} multiplies the original singular amplitude $\sigma_i$ by $(1-\kappa p_i)/(1-\kappa p_{\max})$. Its increment has amplitude $\kappa\sigma_i(p_{\max}-p_i)/(1-\kappa p_{\max})$. Bounding the numerator factors by one proves Eq.~\eqref{eq:app-lift-reference-operator-bounds}.
\end{proof}

\begin{lemma}[Sensitivity of the two-factor predictor increment]
\label{lem:app-lift-product-increment}
Fix $0\le\kappa_A,\kappa_B\le\bar\kappa<1$. On pairs satisfying $\|\mathbf A\|_{\mathrm{op}},\|\mathbf B\|_{\mathrm{op}}\le R$, the map
\begin{equation}
 (\mathbf A,\mathbf B)\longmapsto
 \mathcal T_{\kappa_B}(\mathbf B)\mathcal T_{\kappa_A}(\mathbf A)
 -\mathbf B\mathbf A
\label{eq:app-lift-product-increment-map}
\end{equation}
is Lipschitz under the product Frobenius norm with constant at most $C_{\bar\kappa}R(\kappa_A+\kappa_B)$, where one admissible dimension-independent choice is $C_{\bar\kappa}=32/(1-\bar\kappa)^4$.
\end{lemma}

\begin{proof}
Write $\delta=1-\bar\kappa$ and abbreviate the two increment maps by $\mathcal U_A,\mathcal U_B$. The predictor increment equals
\begin{equation}
 \mathcal U_B(\mathbf B)\mathcal T_{\kappa_A}(\mathbf A)
       +\mathbf B\mathcal U_A(\mathbf A).
\label{eq:app-lift-product-increment-expansion}
\end{equation}
\polishrev{Compare it at $(\mathbf A,\mathbf B)$ and $(\mathbf A',\mathbf B')$, all four factors having operator norm at most $R$. Adding and subtracting terms gives the four differences}
\begin{equation}
 \begin{aligned}
 &[\mathcal U_B(\mathbf B)-\mathcal U_B(\mathbf B')]
                                    \mathcal T_{\kappa_A}(\mathbf A),\\
 &\mathcal U_B(\mathbf B')
             [\mathcal T_{\kappa_A}(\mathbf A)-\mathcal T_{\kappa_A}(\mathbf A')],\\
 &(\mathbf B-\mathbf B')\mathcal U_A(\mathbf A),\qquad
   \mathbf B'[\mathcal U_A(\mathbf A)-\mathcal U_A(\mathbf A')].
 \end{aligned}
\label{eq:app-lift-four-product-differences}
\end{equation}
Lemma~\ref{lem:app-lift-reference-regularity} gives $\operatorname{Lip}(\mathcal U_A)\le10\kappa_A/\delta^2$, $\operatorname{Lip}(\mathcal T_{\kappa_A})\le1+10\kappa_A/\delta^2$, and the corresponding bounds for $\mathbf B$. It also bounds their operator norms by $R/\delta$ and $\kappa_A R/\delta$, respectively. Applying $\|\mathbf H\mathbf V\|_F\le\|\mathbf H\|_F\|\mathbf V\|_{\mathrm{op}}$ and its left-multiplication counterpart to the four terms gives a coefficient on $\|\mathbf B-\mathbf B'\|_F$ at most
\begin{equation}
 R\left(\frac{10\kappa_B}{\delta^3}+\frac{\kappa_A}{\delta}\right),
\label{eq:app-lift-B-sensitivity}
\end{equation}
and a coefficient on $\|\mathbf A-\mathbf A'\|_F$ at most
\begin{equation}
 R\left[\frac{\kappa_B}{\delta}
               \left(1+\frac{10\kappa_A}{\delta^2}\right)
             +\frac{10\kappa_A}{\delta^2}\right].
\label{eq:app-lift-A-sensitivity}
\end{equation}
Each is at most $12R(\kappa_A+\kappa_B)/\delta^3$. Cauchy--Schwarz for the two factor differences then bounds the product-norm Lipschitz constant by $12\sqrt2R(\kappa_A+\kappa_B)/\delta^3$, which is at most the asserted $C_{\bar\kappa}R(\kappa_A+\kappa_B)$.
\end{proof}

We next prove the risk identity used in the comparison.

\begin{lemma}[Gaussian risk identity]
\label{lem:app-lift-gaussian-risk}
Let $\mathbf z\sim\mathcal N(\boldsymbol\theta,\mathbf V)$, where $\mathbf V\succ\mathbf0$, and let $\mathbf H$ be a bounded Lipschitz estimator of the same dimension. Denote its almost-everywhere Jacobian by $\mathbf J_H$. Then
\begin{equation}
 \frac12\mathbb E\|\mathbf H(\mathbf z)-\boldsymbol\theta\|_2^2
 =\frac12\mathbb E\|\mathbf H(\mathbf z)-\mathbf z\|_2^2
   +\mathbb E\operatorname{tr}(\mathbf V\mathbf J_H)
   -\frac12\operatorname{tr}(\mathbf V).
\label{eq:app-lift-gaussian-risk}
\end{equation}
\end{lemma}

\begin{proof}
\polishrev{The Gaussian density has gradient $-\mathbf V^{-1}(\mathbf z-\boldsymbol\theta)$ times the density. Therefore, integration by parts gives}
\begin{equation}
 \mathbb E\langle\mathbf H(\mathbf z),\mathbf z-\boldsymbol\theta\rangle
 =\mathbb E\operatorname{tr}(\mathbf V\mathbf J_H).
\label{eq:app-lift-gaussian-ibp}
\end{equation}
\polishrev{For smooth bounded estimators with bounded derivatives, the boundary terms vanish because of Gaussian decay. For a bounded Lipschitz estimator, convolve with a smooth mollifier and pass to the limit. The mollified maps retain a uniform Lipschitz bound. Their derivatives converge to the weak derivative almost everywhere, and dominated convergence applies under the Gaussian density. This proves Eq.~\eqref{eq:app-lift-gaussian-ibp} in the stated regularity class.}

Expanding $\mathbf H-\boldsymbol\theta=(\mathbf H-\mathbf z)+(\mathbf z-\boldsymbol\theta)$ gives the result, because $\mathbb E\|\mathbf z-\boldsymbol\theta\|_2^2=\operatorname{tr}(\mathbf V)$ and $\mathbb E\langle\mathbf z,\mathbf z-\boldsymbol\theta\rangle=\operatorname{tr}(\mathbf V)$.
\end{proof}

\begin{proof}[Proof of Theorem~\ref{thm:pbv4-generalization}]
\noindent\textbf{Distribution of the least-squares reference.}
Write the sample model as $\mathbf Y=\mathbf M_*\mathbf X+\boldsymbol\Xi$, with $\boldsymbol\Xi$ having independent $\mathcal N(0,\sigma^2)$ entries. Since $n>d+1$ and $\boldsymbol\Sigma\succ\mathbf0$, $\mathbf X$ has full row rank almost surely. Set $\mathbf G=\boldsymbol\Sigma^{-1/2}\mathbf X$, a $d\times n$ standard Gaussian matrix, and put $\mathbf Z_*=\mathbf M_*\boldsymbol\Sigma^{1/2}$. Direct substitution into the least-squares statistic gives
\begin{equation}
 \mathbf Z=\mathbf Z_*+
       \boldsymbol\Xi\mathbf G^\top(\mathbf G\mathbf G^\top)^{-1}.
\label{eq:app-lift-ols-noise}
\end{equation}
Conditional on $\mathbf X$, its rows have independent Gaussian noise with covariance $\sigma^2(\mathbf G\mathbf G^\top)^{-1}$.

\polishrev{Let $\boldsymbol\Pi_X=\mathbf X^\top(\mathbf X\mathbf X^\top)^{-1}\mathbf X$. The label component orthogonal to the row space of $\mathbf X$ is $\mathbf Y(\mathbf I-\boldsymbol\Pi_X)=\boldsymbol\Xi(\mathbf I-\boldsymbol\Pi_X)$. Conditional on $\mathbf X$, this component is independent of $\boldsymbol\Xi\boldsymbol\Pi_X$. Therefore, it is also independent of $\mathbf Z$. Indeed, the two noise projections are jointly Gaussian and have zero cross-covariance. Thus conditioning also on this residual component and on independent optimizer randomness does not change the Gaussian law of $\mathbf Z$.}

Under column-wise vectorization, the conditional noise covariance is
\begin{equation}
 \mathbf V_X
 =\sigma^2\bigl[(\mathbf G\mathbf G^\top)^{-1}\otimes\mathbf I_d\bigr].
\label{eq:app-lift-conditional-covariance}
\end{equation}
Applying the central equality in Lemma~\ref{lem:app-lift-inverse-gram} to $\mathbf G^\top\in\mathbb R^{n\times d}$ gives
\begin{equation}
 \mathbb E\operatorname{tr}(\mathbf V_X)
 =\sigma^2d\,\mathbb E\operatorname{tr}[(\mathbf G\mathbf G^\top)^{-1}]
 =\frac{\sigma^2d^2}{n-d-1}.
\label{eq:app-lift-total-estimation-variance}
\end{equation}

\noindent\textbf{Sensitivity of the data-dependent prediction change.}
Fix all the conditioning variables just described. The assumption supplies a $K$-Lipschitz fitting map $\Psi(\mathbf Z)=(\mathbf A_{\mathcal S},\mathbf B_{\mathcal S})$ whose factor operator norms do not exceed $R$. Set $\kappa_A=h\rho_A$ and $\kappa_B=h\rho_B$. The predictors are
\begin{equation}
 \begin{aligned}
 \mathbf N_0(\mathbf Z)&=\mathbf B_{\mathcal S}\mathbf A_{\mathcal S}
                                      \boldsymbol\Sigma^{1/2},\\
 \mathbf N_h(\mathbf Z)&=\mathcal T_{\kappa_B}(\mathbf B_{\mathcal S})
                       \mathcal T_{\kappa_A}(\mathbf A_{\mathcal S})
                                      \boldsymbol\Sigma^{1/2}.
 \end{aligned}
\label{eq:app-lift-statistical-predictors}
\end{equation}
Both are bounded Lipschitz maps of $\mathbf Z$. By Lemma~\ref{lem:app-lift-product-increment} and the Lipschitz assumption on $\Psi$, the difference $\mathbf N_h-\mathbf N_0$ has Lipschitz constant at most
\begin{equation}
 B_h=C_{\bar\kappa}RK\sqrt{\|\boldsymbol\Sigma\|_{\mathrm{op}}}
                              (\rho_A+\rho_B)h.
\label{eq:app-lift-prediction-increment-sensitivity}
\end{equation}
This is a finite-difference bound for the complete fitted predictor. It does not differentiate a frozen basis or rely on a chain rule at singular-value multiplicities. Its weak Jacobian has operator norm at most $B_h$ almost everywhere.

\noindent\textbf{Risk comparison.}
Apply Lemma~\ref{lem:app-lift-gaussian-risk} conditionally to the vectorizations of the two predictors. Let $\mathbf J_h,\mathbf J_0$ denote their Jacobians with respect to $\operatorname{vec}(\mathbf Z)$. Subtracting the two risk identities and then averaging over the conditioning variables gives the exact relation
\begin{equation}
 \mathcal R_n(h)-\mathcal R_n(0)
 =-\Delta_n(h)
    +\mathbb E\operatorname{tr}[\mathbf V_X(\mathbf J_h-\mathbf J_0)].
\label{eq:app-lift-exact-risk-difference}
\end{equation}
\polishrev{For a positive semidefinite matrix $\mathbf V$ and any square matrix $\mathbf J$, $|\operatorname{tr}(\mathbf V\mathbf J)|\le\operatorname{tr}(\mathbf V)\|\mathbf J\|_{\mathrm{op}}$. We obtain this inequality by diagonalizing $\mathbf V$ and bounding each quadratic form of $\mathbf J$. Therefore, Eqs.~\eqref{eq:app-lift-prediction-increment-sensitivity} and \eqref{eq:app-lift-total-estimation-variance} imply}
\begin{equation}
 \mathcal R_n(h)-\mathcal R_n(0)
 \le-\Delta_n(h)
   +C_{\bar\kappa}RK\sqrt{\|\boldsymbol\Sigma\|_{\mathrm{op}}}
           (\rho_A+\rho_B)h\frac{\sigma^2d^2}{n-d-1}.
\label{eq:app-lift-generalization-result}
\end{equation}
\polishrev{This is the asserted bound. All expectations are finite because the predictors are bounded, the statistic has the finite second moment in Eq.~\eqref{eq:app-lift-total-estimation-variance}, and the conditional derivative bounds are uniform.}

For a fresh independent example, conditional on the fitted predictor, Eq.~\eqref{eq:app-lift-population-risk} gives test loss equal to its excess prediction risk plus $d\sigma^2/2$. Averaging over the sample proves the stated connection to expected test loss.
\end{proof}

\begin{proof}[Proof of Corollary~\ref{cor:pbv4-generalization-improvement}]
The fixed-map assumption means that the same bounded Lipschitz function $\Psi$ is used for every sample size, with no additional dependence on $\mathbf X$, the orthogonal residual, or the optimizer seed. Put $(\mathbf A^\circ,\mathbf B^\circ)=\Psi(\mathbf Z_*)$. Their untransformed predictor is $\mathbf N_0^\circ=\mathbf B^\circ\mathbf A^\circ\boldsymbol\Sigma^{1/2}$, and their transformed predictor is $\mathbf N_h^\circ=\mathcal T_{h\rho_B}(\mathbf B^\circ)\mathcal T_{h\rho_A}(\mathbf A^\circ)\boldsymbol\Sigma^{1/2}$.

By the assumed partial recovery at $\mathbf Z_*$ and Theorem~\ref{thm:pbv4-compensation-benefit}, for every fixed sufficiently small $h>0$ the noiseless gain
\begin{equation}
 \delta_h
 =\frac12\|\mathbf N_0^\circ-\mathbf Z_*\|_F^2
  -\frac12\|\mathbf N_h^\circ-\mathbf Z_*\|_F^2
 >0.
\label{eq:app-lift-noiseless-test-gain}
\end{equation}
\polishrev{Fix such an $h$. Equation~\eqref{eq:app-lift-total-estimation-variance} gives $v_n=\mathbb E\|\mathbf Z-\mathbf Z_*\|_F^2=\sigma^2d^2/(n-d-1)\to0$. The predictor maps $\mathbf N_0(\cdot)$ and $\mathbf N_h(\cdot)$ are Lipschitz, with finite constants $L_0,L_h$ independent of $n$, by boundedness of the factor maps and Lemma~\ref{lem:app-lift-reference-regularity}.}

For $i\in\{0,h\}$, set $b_i=\|\mathbf N_i(\mathbf Z_*)-\mathbf Z_*\|_F$. The fitted-reference residual obeys
\begin{equation}
 \|[\mathbf N_i(\mathbf Z)-\mathbf Z]
       -[\mathbf N_i(\mathbf Z_*)-\mathbf Z_*]\|_F
 \le(L_i+1)\|\mathbf Z-\mathbf Z_*\|_F.
\label{eq:app-lift-reference-residual-continuity}
\end{equation}
Using $|\|\mathbf a+\mathbf b\|^2-\|\mathbf a\|^2|\le2\|\mathbf a\|\|\mathbf b\|+\|\mathbf b\|^2$ and Cauchy--Schwarz, we obtain
\begin{equation}
 \left|\frac12\mathbb E\|\mathbf N_i(\mathbf Z)-\mathbf Z\|_F^2
       -\frac12\|\mathbf N_i(\mathbf Z_*)-\mathbf Z_*\|_F^2\right|
 \le b_i(L_i+1)\sqrt{v_n}+\frac12(L_i+1)^2v_n.
\label{eq:app-lift-fit-gain-convergence}
\end{equation}
Subtracting the two expressions shows $\Delta_n(h)\to\delta_h>0$. The additional statistical term in Theorem~\ref{thm:pbv4-generalization} equals $B_hv_n$ and tends to zero. Choose $n_0>d+1$ so that $\Delta_n(h)\ge\delta_h/2$ and $B_hv_n\le\delta_h/4$ for all $n\ge n_0$. Then
\begin{equation}
 \mathcal R_n(h)-\mathcal R_n(0)
 \le-\frac{\delta_h}{4}<0,
 \qquad n\ge n_0,
\label{eq:app-lift-strict-generalization}
\end{equation}
\polishrev{which proves the corollary. We transfer the prediction risk benefit by continuity. The noisy fitted singular bases need not preserve the noiseless coordinate relations.}
\end{proof}

\subsection{Supplementary Finite-Batch Polar Bottleneck}
\label{app:lift-bottleneck}

\polishrev{For a compact SVD $\mathbf G=\mathbf U\mathbf S\mathbf V^\top$ containing only positive singular values, define its polar direction as $\mathcal P(\mathbf G)=\mathbf U\mathbf V^\top$, with $\mathcal P(\mathbf0)=\mathbf0$. We consider simultaneous exact polar updates with unit scale and no momentum, given by}
\begin{equation}
 \mathbf A^+=\mathbf A-\eta\mathcal P(\widehat{\mathbf G}_{A,t}),
 \qquad
 \mathbf B^+=\mathbf B-\eta\mathcal P(\widehat{\mathbf G}_{B,t}),
 \qquad \eta>0.
\label{eq:pbv4-polar-step}
\end{equation}
\polishrev{Processing is applied to the batch gradient, and the polar direction preserves its rank without adding a null-space completion. Therefore, both the batch size and the current parameters affect the processed learning signal.}

For thresholds $\epsilon_A,\epsilon_B\ge0$, let $\mathbf P_A=\sum_{\alpha_j\le\epsilon_A}\mathbf v_{A,j}\mathbf v_{A,j}^\top$ project onto weak input directions, and let $\mathbf P_B=\sum_{\beta_i\le\epsilon_B}\mathbf u_{B,i}\mathbf u_{B,i}^\top$ project onto weak output directions. Both projectors refer to the pre-update state.

\Needspace{12\baselineskip}
\begin{proposition}[Small Predictive Changes under Polar Updates]
\label{prop:pbv4-polar-bottleneck}
Fix the current factors. Suppose $\mathbf A$ has at least $r_A\ge q+2$ singular values at least $a_0>0$, and $\mathbf B$ has at least $r_B\ge q+2$ singular values at least $b_0>0$. For a fresh batch, Eq.~\eqref{eq:pbv4-polar-step} satisfies
\begin{equation}
 \begin{aligned}
 &\mathbb E\!\left[
   \|\mathbf P_B(\mathbf B^+\mathbf A^+-\mathbf B\mathbf A)\mathbf P_A\|_{\mathrm{op}}
       \,\middle|\,\mathbf A,\mathbf B\right]\\
 &\quad\le
 \frac{\eta q\epsilon_B^2}{b_0\sigma}
 \left[\frac{
   \|(\mathbf B\mathbf A-\mathbf B^*\mathbf A^*)\boldsymbol\Sigma^{1/2}\|_F^2
       +d\sigma^2}{r_B-q-1}\right]^{1/2}
 +\frac{\eta q\epsilon_A^2}{a_0}
 \left[\frac{\operatorname{tr}(\boldsymbol\Sigma)}
              {\lambda_0(r_A-q-1)}\right]^{1/2}
 +\eta^2.
 \end{aligned}
\label{eq:pbv4-polar-bottleneck}
\end{equation}
\end{proposition}

\polishrev{If the error scale, covariance, and strong-direction scales are controlled, taking $\epsilon_A,\epsilon_B=O(\epsilon)$ makes the expected change $O(\eta\epsilon^2+\eta^2)$. Meanwhile, $\|\mathbf P_B\mathbf B\mathbf A\mathbf P_A\|_{\mathrm{op}}\le\epsilon_A\epsilon_B$. Consequently, a target mapping between these subspaces can remain poorly predicted after a step with a small response change. Polar processing has normalized the batch gradient, but the parameters still constrain the predictive effect of that update.}

The strong-direction count controls inverse singular-value moments of Gaussian batch matrices. It is a sufficient finite-batch condition and does not describe the full-gradient limit. The $\eta^2$ term accounts for multiplying two simultaneously updated factors. The result motivates changing the parameters that transmit the next signal, alongside processing the gradient already available.

We first establish the Gaussian inverse moment needed to control the batch subspaces.

\begin{lemma}[Inverse moments of a shifted Gaussian Gram matrix]
\label{lem:app-lift-inverse-gram}
Let $\mathbf Z\in\mathbb R^{p\times q}$ have independent standard Gaussian entries, let $\mathbf H$ be deterministic, and let $\tau>0$. If $p\ge q+2$, then $\mathbf Y=\mathbf H+\tau\mathbf Z$ has full column rank almost surely and
\begin{equation}
 \mathbb E\operatorname{tr}[(\mathbf Y^\top\mathbf Y)^{-1}]
 \le\frac{q}{\tau^2(p-q-1)},\qquad
 \mathbb E\frac1{\sigma_{\min}(\mathbf Y)^2}
 \le\frac{q}{\tau^2(p-q-1)}.
\label{eq:app-lift-inverse-gram}
\end{equation}
The trace inequality is an equality when $\mathbf H=\mathbf0$.
\end{lemma}

\begin{proof}
The matrix has a density on $\mathbb R^{p\times q}$, and the rank-deficient matrices have Lebesgue measure zero. For a column index $j$, condition on all other columns and let $\boldsymbol\Pi_{-j}$ be the orthogonal projector onto their span. The Schur-complement formula gives
\begin{equation}
 [ (\mathbf Y^\top\mathbf Y)^{-1}]_{jj}
 =\frac1{\|(\mathbf I-\boldsymbol\Pi_{-j})\mathbf y_j\|_2^2}.
\label{eq:app-lift-schur-distance}
\end{equation}
The other columns have rank $q-1$ almost surely. In an orthonormal basis of their orthogonal complement, the vector in the denominator has distribution $\boldsymbol\mu+\tau\mathbf g$, where $\mathbf g\sim\mathcal N(\mathbf0,\mathbf I_v)$ and $v=p-q+1\ge3$.

For $a\ge0$, a Gaussian integral gives
\begin{equation}
 \mathbb E e^{-a\|\boldsymbol\mu+\tau\mathbf g\|_2^2}
 =(1+2\tau^2a)^{-v/2}
   \exp\!\left(-\frac{a\|\boldsymbol\mu\|_2^2}{1+2\tau^2a}\right)
 \le(1+2\tau^2a)^{-v/2}.
\label{eq:app-lift-gaussian-laplace}
\end{equation}
Using $z^{-1}=\int_0^\infty e^{-az}\,\mathrm da$ for $z>0$, Tonelli's theorem now gives
\begin{equation}
 \mathbb E\frac1{\|\boldsymbol\mu+\tau\mathbf g\|_2^2}
 \le\int_0^\infty(1+2\tau^2a)^{-v/2}\,\mathrm da
 =\frac1{\tau^2(v-2)}.
\label{eq:app-lift-noncentral-inverse}
\end{equation}
This bound is uniform in the conditioned columns. Applying it to Eq.~\eqref{eq:app-lift-schur-distance} and summing over $j$ proves the trace bound. The reciprocal squared smallest singular value is the largest eigenvalue of the inverse Gram matrix and is at most its trace. If $\mathbf H=\mathbf0$, the conditional mean $\boldsymbol\mu$ is zero, so the preceding inequalities for the trace are equalities.
\end{proof}

\begin{proof}[Proof of Proposition~\ref{prop:pbv4-polar-bottleneck}]
Condition on the current factors throughout. Collect the $q$ batch inputs and noises in $\mathbf X_b,\boldsymbol\Xi_b\in\mathbb R^{d\times q}$ and write their residual matrix as $\mathbf R_b=(\mathbf M-\mathbf M_*)\mathbf X_b-\boldsymbol\Xi_b$. The batch gradients are
\begin{equation}
 \widehat{\mathbf G}_A=q^{-1}\mathbf B^\top\mathbf R_b\mathbf X_b^\top,
 \qquad
 \widehat{\mathbf G}_B=q^{-1}\mathbf R_b(\mathbf A\mathbf X_b)^\top.
\label{eq:app-lift-batch-gradients}
\end{equation}
The positive factor $q^{-1}$ does not affect their polar directions. Denote these directions by $\mathbf Q_A$ and $\mathbf Q_B$.

\noindent\textbf{Subspaces retained by polar processing.}
If $\mathbf G=\mathbf L\mathbf T^\top$ with both factors of full column rank $q$, its column space is that of $\mathbf L$ and its row space is that of $\mathbf T$. Its compact polar factor has the same spaces and operator norm one. In particular, for $\mathbf U_L=\mathbf L(\mathbf L^\top\mathbf L)^{-1/2}$, one may write $\mathcal P(\mathbf G)=\mathbf U_L\mathbf K$ with $\|\mathbf K\|_{\mathrm{op}}\le1$. A corresponding representation holds for the row space. The Gaussian rank conditions in the proposition ensure the required full ranks almost surely.

For the first gradient, take $\mathbf L=\mathbf B^\top\mathbf R_b$. It follows that
\begin{equation}
 \begin{aligned}
 \|\mathbf P_B\mathbf B\mathbf Q_A\mathbf P_A\|_{\mathrm{op}}
 &\le
 \frac{\|\mathbf P_B\mathbf B\mathbf B^\top\mathbf R_b\|_{\mathrm{op}}}
      {\sigma_{\min}(\mathbf B^\top\mathbf R_b)}\\
 &\le\frac{\epsilon_B^2\|\mathbf R_b\|_F}
              {\sigma_{\min}(\mathbf B^\top\mathbf R_b)}.
 \end{aligned}
\label{eq:app-lift-first-weak-term}
\end{equation}
The second inequality uses $\|\mathbf P_B\mathbf B\mathbf B^\top\|_{\mathrm{op}}\le\epsilon_B^2$.

Let $\mathbf U_{B,\mathrm s}$ contain $r_B$ left singular vectors of $\mathbf B$ whose singular values are at least $b_0$. Then
\begin{equation}
 \sigma_{\min}(\mathbf B^\top\mathbf R_b)
 \ge b_0\sigma_{\min}(\mathbf U_{B,\mathrm s}^\top\mathbf R_b).
\label{eq:app-lift-strong-B}
\end{equation}
\polishrev{Conditional on $\mathbf X_b$, the matrix on the right is a deterministic shift of an $r_B\times q$ matrix of independent $\mathcal N(0,\sigma^2)$ entries. Consequently, Lemma~\ref{lem:app-lift-inverse-gram} gives}
\begin{equation}
 \mathbb E\frac1{\sigma_{\min}(\mathbf B^\top\mathbf R_b)^2}
 \le\frac{q}{b_0^2\sigma^2(r_B-q-1)}.
\label{eq:app-lift-inverse-B}
\end{equation}
Also, independence and zero mean of the label noise give
\begin{equation}
 \mathbb E\|\mathbf R_b\|_F^2
 =q\left(\|(\mathbf M-\mathbf M_*)\boldsymbol\Sigma^{1/2}\|_F^2
            +d\sigma^2\right).
\label{eq:app-lift-batch-residual-moment}
\end{equation}
Applying Cauchy--Schwarz to Eq.~\eqref{eq:app-lift-first-weak-term} proves
\begin{equation}
 \mathbb E\|\mathbf P_B\mathbf B\mathbf Q_A\mathbf P_A\|_{\mathrm{op}}
 \le\frac{q\epsilon_B^2}{b_0\sigma}
 \left[\frac{\|(\mathbf M-\mathbf M_*)\boldsymbol\Sigma^{1/2}\|_F^2
                   +d\sigma^2}{r_B-q-1}\right]^{1/2}.
\label{eq:app-lift-first-term-bound}
\end{equation}
No independence between the residual norm and the inverse singular value is used here.

\noindent\textbf{The second weak term.}
The row space of $\mathbf Q_B$ is the span of $\mathbf A\mathbf X_b$. Apply the Gram-normalized row-space representation above with $\mathbf L=\mathbf A\mathbf X_b$ to obtain
\begin{equation}
 \begin{aligned}
 \|\mathbf P_B\mathbf Q_B\mathbf A\mathbf P_A\|_{\mathrm{op}}
 &\le\frac{\|\mathbf X_b^\top\mathbf A^\top\mathbf A\mathbf P_A\|_{\mathrm{op}}}
              {\sigma_{\min}(\mathbf A\mathbf X_b)}\\
 &\le\frac{\epsilon_A^2\|\mathbf X_b\|_F}
              {\sigma_{\min}(\mathbf A\mathbf X_b)}.
 \end{aligned}
\label{eq:app-lift-second-weak-term}
\end{equation}
Let $\mathbf V_{A,\mathrm s}$ contain $r_A$ strong right singular vectors of $\mathbf A$. Since $\boldsymbol\Sigma\succeq\lambda_0\mathbf I_d$, the columns of $\mathbf V_{A,\mathrm s}^\top\mathbf X_b$ have covariance $\mathbf C=\mathbf V_{A,\mathrm s}^\top\boldsymbol\Sigma\mathbf V_{A,\mathrm s}\succeq\lambda_0\mathbf I_{r_A}$. Thus this matrix has the distribution $\mathbf C^{1/2}\mathbf Z$, with $\mathbf Z$ standard Gaussian. Consequently,
\begin{equation}
 \mathbb E\frac1{\sigma_{\min}(\mathbf A\mathbf X_b)^2}
 \le\frac{q}{a_0^2\lambda_0(r_A-q-1)}.
\label{eq:app-lift-inverse-A}
\end{equation}
Because $\mathbb E\|\mathbf X_b\|_F^2=q\operatorname{tr}(\boldsymbol\Sigma)$, another application of Cauchy--Schwarz gives
\begin{equation}
 \mathbb E\|\mathbf P_B\mathbf Q_B\mathbf A\mathbf P_A\|_{\mathrm{op}}
 \le\frac{q\epsilon_A^2}{a_0}
       \left[\frac{\operatorname{tr}(\boldsymbol\Sigma)}
                    {\lambda_0(r_A-q-1)}\right]^{1/2}.
\label{eq:app-lift-second-term-bound}
\end{equation}

\noindent\textbf{The simultaneous product update.}
Expanding the two updates at the same reference state yields
\begin{equation}
 \mathbf B^+\mathbf A^+-\mathbf B\mathbf A
 =-\eta\mathbf B\mathbf Q_A-\eta\mathbf Q_B\mathbf A
   +\eta^2\mathbf Q_B\mathbf Q_A.
\label{eq:app-lift-simultaneous-product}
\end{equation}
The last term has operator norm at most $\eta^2$, including after applying the two projectors. Combining Eqs.~\eqref{eq:app-lift-first-term-bound} and \eqref{eq:app-lift-second-term-bound} with the triangle inequality proves Eq.~\eqref{eq:pbv4-polar-bottleneck}. Finally, $\|\mathbf P_B\mathbf B\mathbf A\mathbf P_A\|_{\mathrm{op}}\le\|\mathbf P_B\mathbf B\|_{\mathrm{op}}\|\mathbf A\mathbf P_A\|_{\mathrm{op}}\le\epsilon_B\epsilon_A$, as asserted after the proposition.
\end{proof}

\section{\rev{Additional Analysis and Proofs for Section~\ref{sec:method}}}
\label{app:lift-method-proofs}

\subsection{Adaptive Compensation in the Two-Layer Example}
\label{app:lift-adaptive-compensation}

\noindent\textbf{The two displacement budgets.}
Let $R_t=\|\widetilde{\mathbf W}_t\|_F>0$. By Lemma~\ref{lem:app-lift-shape}, $\|\mathcal R_{a,b}(\widetilde{\mathbf W}_t)\|_F=R_t$. The coefficient in Eq.~\eqref{eq:method-candidate} has the form $c_t=1+\eta_t\lambda_{\mathbf W}\alpha_t$, with
\begin{equation}
 \alpha_t=\frac{\|\mathbf D_t\|_F}
 {\|\mathbf D_t\|_F+\eta_t\lambda_{\mathbf W}R_t+\varepsilon},
 \qquad 0\le\alpha_t<1.
\label{eq:app-lift-adaptive-fraction}
\end{equation}
It follows exactly that
\begin{equation}
 \begin{aligned}
 \|\widehat{\mathbf W}_t-\mathcal R_{a,b}(\widetilde{\mathbf W}_t)\|_F
 &=(c_t-1)R_t\\
 &=\frac{\|\mathbf D_t\|_F\,\eta_t\lambda_{\mathbf W}R_t}
 {\|\mathbf D_t\|_F+\eta_t\lambda_{\mathbf W}R_t+\varepsilon}\\
 &\le\min\{\|\mathbf D_t\|_F,\eta_t\lambda_{\mathbf W}R_t\}.
 \end{aligned}
\label{eq:app-lift-two-budget-proof}
\end{equation}
For the last inequality, dividing the product of two nonnegative numbers by their sum plus a positive guard cannot exceed either number. This proves Eq.~\eqref{eq:method-compensation-budget}. It also proves $1\le c_t\le1+\eta_t\lambda_{\mathbf W}$, the norm identity $\|\widehat{\mathbf W}_t\|_F=c_tR_t$, and the vanishing of compensation when the main displacement, learning rate, or decay is zero. A guarded zero matrix is skipped, as specified by the algorithm.

\begin{proof}[Proof of Proposition~\ref{prop:method-adaptive-compensation}]
Take $\mathbf A,\mathbf B$ as the post-update reference state in the proposition. Choose $\epsilon_0,h_0$ as in the proof of Theorem~\ref{thm:pbv4-compensation-benefit}, small enough to retain the shaping benefit and the uniform radial window in Eq.~\eqref{eq:app-lift-uniform-radial-window}. Thus, for $\mathbf M_h=\mathbf B_h\mathbf A_h$, the quantities $S_h,Q_h$ there satisfy $S_h\ge S_{\min}>0$ and $Q_h\le Q_{\max}$.

Let $c_A(\eta),c_B(\eta)$ be the adaptive coefficients computed from the corresponding main displacements, and put $C(\eta)=c_A(\eta)c_B(\eta)$. The budget calculation just proved gives the uniform bound
\begin{equation}
 0\le C(\eta)-1
 \le(1+\eta\lambda_A)(1+\eta\lambda_B)-1
 =\eta(\lambda_A+\lambda_B)+\eta^2\lambda_A\lambda_B.
\label{eq:app-lift-adaptive-radial-upper}
\end{equation}
This bound holds for every pair of processed displacements, including displacements that depend on $\eta$. Hence its right side tends to zero without a condition on their directions or sizes.

Choose $\eta_0>0$ so that the right side of Eq.~\eqref{eq:app-lift-adaptive-radial-upper} is less than $2S_{\min}/Q_{\max}$ whenever $0<\eta<\eta_0$. Such a choice exists for all fixed finite decay coefficients. If both coefficients are zero, positive compensation is impossible and the strict premise in the proposition does not apply. Otherwise, the premise that at least one factor receives nonzero compensation ensures $C(\eta)>1$. We then have
\begin{equation}
 0<C(\eta)-1<\frac{2S_{\min}}{Q_{\max}}
                 \le\frac{2S_h}{Q_h}.
\label{eq:app-lift-adaptive-improving-window}
\end{equation}
The compensated product is $\widehat{\mathbf B}_{h,\eta}\widehat{\mathbf A}_{h,\eta}=C(\eta)\mathbf M_h$. Lemma~\ref{lem:app-lift-radial-comparison} gives the first strict inequality in Eq.~\eqref{eq:method-adaptive-compensation-benefit}, and Theorem~\ref{thm:pbv4-shaping-benefit} gives the second. Keeping a fixed positive numerical guard $\varepsilon$ does not affect the argument, because the upper bound in Eq.~\eqref{eq:app-lift-adaptive-radial-upper} remains valid.
\end{proof}

\begin{newrevision}
\begin{corollary}[Adaptive coefficients preserve the local feedback conclusions]
\label{cor:method-adaptive-feedback}
Suppose the post-base-update two-factor state satisfies the conditions of Theorem~\ref{thm:feedback-gradient}. For sufficiently small current learning rate, any nontrivial accepted LIFT intervention satisfies its returned-gradient conclusion. A sufficiently small subsequent joint SGD step also satisfies Theorem~\ref{thm:feedback-future-risk}.
\end{corollary}

\begin{proof}
On each accepted factor, the recomputed shape is exactly $\Phi_{\kappa_W}$ with $\kappa_W=s_Wb_W/(1+s_Wa_W)\ge0$. On a skipped factor set $\kappa_W=0$ and $\delta_W=0$. On an accepted factor the radial addition is $\delta_W=c_W-1\ge0$. The compensation budget gives $\delta_W\le\eta_t\lambda_W$. Since $s_W\le1$, the depth weight is less than two, and $u(t)\le1$, the learning-rate coupling gives $\kappa_W\le2\eta_t\gamma_{\max}/\eta_{\max}$. Therefore the actual two-factor intervention obeys
\begin{equation}
 0\le\zeta
 =\kappa_A+\kappa_B+\delta_A+\delta_B
 \le\eta_t\left(
       \frac{4\gamma_{\max}}{\eta_{\max}}+\lambda_A+\lambda_B\right).
\label{eq:app-feedback-adaptive-cone}
\end{equation}
The right-hand side tends to zero with the current learning rate, regardless of the observed task displacement or the relative proportions of compensation and shaping. If the intervention is nontrivial, then $\zeta>0$. For $\eta_t$ small enough it lies in the neighborhood of Theorem~\ref{thm:feedback-gradient}, which proves the first conclusion. The uniform intervention neighborhood and subsequent step-size bound in Theorem~\ref{thm:feedback-future-risk} give the second conclusion. No derivative of the adaptive coefficient-selection rule is required, and a failed guard is included by its zero coefficients.

\polishrev{The first conclusion concerns the next raw gradient, independently of how the preceding base step was obtained. The second concerns the joint SGD correction analyzed in Section~\ref{subsec:feedback-correction}. Extending the comparison to a subsequent nonlinear optimizer transformation requires a separate argument.}
\end{proof}
\end{newrevision}

\subsection{Schedule, Depth Allocation, and the Accepted Map}
\label{app:lift-controls}

\polishrev{For the envelope in Eq.~\eqref{eq:method-envelope}, the initial branch is zero, the linear branch lies in $[0,1]$, and the cosine branch also lies in $[0,1]$. Thus $0\le u(t)\le1$. The depth profile is positive and less than two. Summing it gives}
\begin{equation}
 \frac1L\sum_{\ell=0}^{L-1}d_\ell
 =\frac1L\sum_{\ell=0}^{L-1}
        2\left(1-\frac{\ell+1/2}{L}\right)=1.
\label{eq:app-lift-depth-mean}
\end{equation}
\polishrev{Here $L$ counts the blocks in the depth profile. In the convergence analysis, $L$ denotes the smoothness constant.}

\polishrev{The protection budget is nonnegative. If $J_t\le0$, then $s_t=1$. If $J_t>0$, then $s_t=\min\{1,B_t/J_t\}\in[0,1]$. On a non-skipped branch, Lemma~\ref{lem:app-lift-shape} converts the recomputed map into $\Phi_{\kappa_t}$ with}
\begin{equation}
 \kappa_t=\frac{s_tb}{1+s_ta}
 =\frac{s_td_\ell\gamma_t}{1+c_as_td_\ell\gamma_t},
 \qquad
 0\le\kappa_t\le\frac13,
 \qquad
 \kappa_t\le2\eta_t\frac{\gamma_{\max}}{\eta_{\max}}.
\label{eq:app-lift-accepted-kappa}
\end{equation}
The first bound uses $c_a\ge3$, and the second uses $s_t\le1$, $d_\ell<2$, and $u(t)\le1$. The same bounds hold with $\kappa_t=0$ on inactive or skipped branches. They apply to the recomputed nonlinear map, rather than to a linear interpolation of the initial candidate.

\begin{revision}
\subsection{Supplementary Convergence under Exact Polar Updates}\label{app:lift-convergence}
\label{subsec:method-convergence}

We consider the unconstrained optimization problem $\min_{\mathbf W\in\mathbb R^{m\times n}}f(\mathbf W)$ with a single matrix parameter. Assume that $f$ is bounded below by $f_{\inf}$ and is $L$-smooth with respect to the Frobenius norm, meaning that $\|\nabla f(\mathbf U)-\nabla f(\mathbf V)\|_F\le L\|\mathbf U-\mathbf V\|_F$ for all $\mathbf U,\mathbf V$. The objective may be nonconvex.

We analyze the full-gradient version of Muon with exact polar processing and no momentum. At iteration $t$, let $\mathbf G_t=\nabla f(\mathbf W_t)$. For a compact SVD $\mathbf G=\mathbf U\mathbf S\mathbf V^\top$ containing its positive singular values, define $\mathcal P(\mathbf G)=\mathbf U\mathbf V^\top$, with $\mathcal P(\mathbf0)=\mathbf0$. Given a learning rate $0<\eta_t\le\eta_{\max}$ and a decay coefficient $\lambda\ge0$, the base optimizer forms
\begin{equation}
 \widetilde{\mathbf W}_t
 =(1-\eta_t\lambda)\mathbf W_t
 -\eta_t\mathcal P(\mathbf G_t).
\label{eq:lift-exact-muon}
\end{equation}
\polishrev{LIFT then applies spectral rebalancing, adaptive energy compensation, and protection according to Eqs.~\eqref{eq:method-shape}, \eqref{eq:method-candidate}, and \eqref{eq:method-final}. On an active step with $s_t>0$, the resulting parameter is $\mathbf W_{t+1}=c_t\mathcal R_{s_ta,s_tb}(\widetilde{\mathbf W}_t)$. Otherwise, $\mathbf W_{t+1}=\widetilde{\mathbf W}_t$.}

We retain the depth allocation and training schedule from Section~\ref{subsec:method-controls}. For the matrix under consideration, its fixed depth weight satisfies $0<d_\ell<2$, and the shaping coefficients are $a=d_\ell c_a\gamma_t$ and $b=d_\ell\gamma_t$, with $c_a\ge3$ and $\gamma_t=\gamma_{\max}u(t)\eta_t/\eta_{\max}$. The envelope satisfies $0\le u(t)\le1$. The compensation factor $c_t$ and protection coefficient $s_t$ are computed by the method rather than prescribed independently.

Assume that the parameter trajectory and the post-update reference matrices satisfy $\|\mathbf W_t\|_F,\|\widetilde{\mathbf W}_t\|_F\le R$ for some uniform bound $R>0$. We write $\|\cdot\|_*$ for the nuclear norm, namely the sum of singular values.

\begin{theorem}[Convergence of exact Muon with LIFT]
\label{thm:lift-convergence}
Under the conditions above, choose $0\le\lambda\le1/(4R)$ and $0\le\gamma_{\max}\le\eta_{\max}/(12R)$, with $\eta_{\max}\lambda<1$. For every $T\ge1$, the updates satisfy
\begin{equation}
 \frac{\sum_{t=0}^{T-1}\eta_t
             \|\nabla f(\mathbf W_t)\|_*}
      {\sum_{t=0}^{T-1}\eta_t}
 \le
 \frac{
  2\bigl[f(\mathbf W_0)-f_{\inf}\bigr]
  +9L\min\{m,n\}\sum_{t=0}^{T-1}\eta_t^2
 }{\sum_{t=0}^{T-1}\eta_t}.
\label{eq:lift-stationarity}
\end{equation}
\end{theorem}

The theorem establishes that spectral rebalancing and adaptive compensation can be incorporated while retaining optimization progress on the original objective. The restrictions on shaping strength and decay control their potentially opposing contributions relative to the exact polar step. This allows the compensation and protection coefficients to vary with the current update without assuming that every auxiliary transformation individually decreases the loss.

The bound separates the initial objective gap from the accumulated finite-step error. Increasing the total learning-rate budget reduces the first contribution, while controlling the squared learning rates limits the second. Since the Frobenius norm is bounded by the nuclear norm, the result also guarantees the existence of an iterate with a small Frobenius gradient norm.

For a constant learning rate $\eta_t=\eta_{\max}=\eta_0/\sqrt T$, with $\eta_0$ and $R$ fixed independently of $T$, choose $\gamma_{\max}$ within the range prescribed by the theorem. Equation~\eqref{eq:lift-stationarity} then yields
\begin{equation}
 \min_{0\le t<T}\|\nabla f(\mathbf W_t)\|_F
 \le
 \frac{
  2\bigl[f(\mathbf W_0)-f_{\inf}\bigr]/\eta_0
  +9L\min\{m,n\}\eta_0
 }{\sqrt T}.
\label{eq:lift-convergence-rate}
\end{equation}
\polishrev{Thus LIFT attains an $O(T^{-1/2})$ stationarity rate under the stated assumptions. We obtain this rate by decreasing the main and auxiliary step scales together. The admissible peak shaping strength remains proportional to the peak learning rate.}
\end{revision}

The following decomposition and descent argument prove the preceding convergence statement.

\begin{lemma}[Accepted update decomposition]
\label{lem:app-lift-exact-decomposition}
On an active accepted step, set $\chi_t=c_t$ and take $\kappa_t$ from Eq.~\eqref{eq:app-lift-accepted-kappa}. On an inactive or skipped step, set $\chi_t=1$ and $\kappa_t=0$. With $\Phi_0(\mathbf0)=\mathbf0$, define $\mathbf S_t=\Phi_{\kappa_t}(\widetilde{\mathbf W}_t)-\widetilde{\mathbf W}_t$. Then
\begin{equation}
 \mathbf W_{t+1}-\mathbf W_t
 =-\eta_t\chi_t\mathcal P(\mathbf G_t)
    -\eta_t\lambda_t^{\mathrm{eff}}\mathbf W_t+\chi_t\mathbf S_t,
 \qquad
 \lambda_t^{\mathrm{eff}}
 =\frac{1-\chi_t(1-\eta_t\lambda)}{\eta_t}.
\label{eq:app-lift-exact-decomposition}
\end{equation}
If $\eta_t\lambda<1$, then $1\le\chi_t<2$ and $0\le\lambda_t^{\mathrm{eff}}/\chi_t\le\lambda$.
\end{lemma}

\begin{proof}
The actual accepted matrix is $\chi_t\Phi_{\kappa_t}(\widetilde{\mathbf W}_t)$. Substitute Eq.~\eqref{eq:lift-exact-muon} and add and subtract $\mathbf W_t$ to obtain the decomposition. On an accepted step, $\chi_t=1+\alpha_t\eta_t\lambda$, where $0\le\alpha_t<1$, so
\begin{equation}
 \lambda_t^{\mathrm{eff}}
 =\lambda(1-\alpha_t)+\alpha_t\eta_t\lambda^2.
\label{eq:app-lift-effective-decay}
\end{equation}
Both terms are nonnegative, and $\eta_t\lambda<1$ gives $\lambda_t^{\mathrm{eff}}\le\lambda$. Since $\chi_t\ge1$, the ratio is also at most $\lambda$, while $\chi_t\le1+\eta_t\lambda<2$. On a skipped step, $\lambda_t^{\mathrm{eff}}=\lambda$, $\chi_t=1$, and $\mathbf S_t=\mathbf0$. This includes failed norm guards and the zero reference matrix.
\end{proof}

\begin{proof}[Proof of Theorem~\ref{thm:lift-convergence}]
\noindent\textbf{A bound for the actual auxiliary direction.}
By the trajectory bound, Lemma~\ref{lem:app-lift-shape}, and Eq.~\eqref{eq:app-lift-accepted-kappa},
\begin{equation}
 \begin{aligned}
 \frac{\|\mathbf S_t\|_{\mathrm{op}}}{\eta_t}
 &\le\frac{\kappa_tR}{\eta_t(1-\kappa_t)}
 \le\frac{3R\gamma_{\max}}{\eta_{\max}}
 \le\frac14.
 \end{aligned}
\label{eq:app-lift-shape-quarter-budget}
\end{equation}
The displacement is zero on skipped steps, so the estimate applies to every iteration. Define, only for this proof,
\begin{equation}
 \mathbf H_t=\frac{\mathbf S_t}{\eta_t}
            -\frac{\lambda_t^{\mathrm{eff}}}{\chi_t}\mathbf W_t.
\label{eq:app-lift-relative-auxiliary-direction}
\end{equation}
The parameter range $\lambda R\le1/4$ and Lemma~\ref{lem:app-lift-exact-decomposition} give
\begin{equation}
 \|\mathbf H_t\|_{\mathrm{op}}
 \le\frac14+\lambda\|\mathbf W_t\|_{\mathrm{op}}
 \le\frac14+\lambda R\le\frac12.
\label{eq:app-lift-half-budget}
\end{equation}
\polishrev{Therefore, the auxiliary direction bound follows from the hyperparameter ranges and norm assumption without an additional alignment or descent assumption.}

\noindent\textbf{Retained descent from the exact polar direction.}
\polishrev{For the compact SVD of $\mathbf G_t$, direct multiplication gives $\langle\mathbf G_t,\mathcal P(\mathbf G_t)\rangle_F=\|\mathbf G_t\|_*$. This also holds at the zero gradient. To bound the other inner product, we expand in the singular vectors of $\mathbf G_t$ to obtain}
\begin{equation}
 |\langle\mathbf G_t,\mathbf H_t\rangle_F|
 =\left|\sum_i\sigma_i(\mathbf G_t)
                 \mathbf u_i^\top\mathbf H_t\mathbf v_i\right|
 \le\sum_i\sigma_i(\mathbf G_t)\|\mathbf H_t\|_{\mathrm{op}}
 =\|\mathbf G_t\|_*\|\mathbf H_t\|_{\mathrm{op}}.
\label{eq:app-lift-nuclear-duality}
\end{equation}
\polishrev{Therefore, we can write the decomposition as}
\begin{equation}
 \mathbf W_{t+1}-\mathbf W_t
 =\eta_t\chi_t[-\mathcal P(\mathbf G_t)+\mathbf H_t],
\label{eq:app-lift-normalized-accepted-step}
\end{equation}
and its first-order objective contribution satisfies
\begin{equation}
 \begin{aligned}
 \langle\mathbf G_t,\mathbf W_{t+1}-\mathbf W_t\rangle_F
 &\le-\eta_t\chi_t\|\mathbf G_t\|_*
          +\frac{\eta_t\chi_t}{2}\|\mathbf G_t\|_*\\
 &\le-\frac{\eta_t}{2}\|\mathbf G_t\|_*.
 \end{aligned}
\label{eq:app-lift-first-order-descent}
\end{equation}
This estimate permits an opposing auxiliary component and uses no relation between the objective gradient and the protection statistic $J_t$.

\noindent\textbf{The finite-step remainder.}
The compact polar factor has operator norm at most one. Since $\chi_t<2$, Eqs.~\eqref{eq:app-lift-half-budget} and \eqref{eq:app-lift-normalized-accepted-step} imply $\|\mathbf W_{t+1}-\mathbf W_t\|_{\mathrm{op}}\le3\eta_t$. Every $m\times n$ matrix satisfies $\|\mathbf V\|_F^2\le\min\{m,n\}\|\mathbf V\|_{\mathrm{op}}^2$, so
\begin{equation}
 \|\mathbf W_{t+1}-\mathbf W_t\|_F^2
 \le9\min\{m,n\}\eta_t^2.
\label{eq:app-lift-step-square}
\end{equation}
For completeness, if $\boldsymbol\Delta_t=\mathbf W_{t+1}-\mathbf W_t$, the fundamental theorem of calculus and $L$-smoothness imply
\begin{equation}
 \begin{aligned}
 &f(\mathbf W_t+\boldsymbol\Delta_t)-f(\mathbf W_t)
             -\langle\mathbf G_t,\boldsymbol\Delta_t\rangle_F\\
 &\quad=\int_0^1\langle\nabla f(\mathbf W_t+z\boldsymbol\Delta_t)
                         -\nabla f(\mathbf W_t),\boldsymbol\Delta_t\rangle_F
                                                          \,\mathrm dz\\
 &\quad\le\int_0^1 Lz\|\boldsymbol\Delta_t\|_F^2\,\mathrm dz
       =\frac L2\|\boldsymbol\Delta_t\|_F^2.
 \end{aligned}
\label{eq:app-lift-smoothness-integral}
\end{equation}
Combining this estimate with Eqs.~\eqref{eq:app-lift-first-order-descent} and \eqref{eq:app-lift-step-square} yields
\begin{equation}
 \begin{aligned}
 f(\mathbf W_{t+1})
 &\le f(\mathbf W_t)
   +\langle\mathbf G_t,\mathbf W_{t+1}-\mathbf W_t\rangle_F
   +\frac L2\|\mathbf W_{t+1}-\mathbf W_t\|_F^2\\
 &\le f(\mathbf W_t)
   -\frac{\eta_t}{2}\|\mathbf G_t\|_*
   +\frac{9L}{2}\min\{m,n\}\eta_t^2.
 \end{aligned}
\label{eq:app-lift-one-step-progress}
\end{equation}

\noindent\textbf{Summing the progress bound.}
Sum Eq.~\eqref{eq:app-lift-one-step-progress} over $t=0,\ldots,T-1$. The objective terms telescope, and $f(\mathbf W_T)\ge f_{\inf}$ gives
\begin{equation}
 \sum_{t=0}^{T-1}\eta_t\|\nabla f(\mathbf W_t)\|_*
 \le2[f(\mathbf W_0)-f_{\inf}]
       +9L\min\{m,n\}\sum_{t=0}^{T-1}\eta_t^2.
\label{eq:app-lift-telescoped-progress}
\end{equation}
Division by the positive sum of learning rates proves Eq.~\eqref{eq:lift-stationarity}.

For $\eta_t=\eta_{\max}=\eta_0/\sqrt T$, the sums are $\sum_{t<T}\eta_t=\eta_0\sqrt T$ and $\sum_{t<T}\eta_t^2=\eta_0^2$. Since the smallest nonnegative quantity does not exceed its average, and $\|\nabla f\|_F\le\|\nabla f\|_*$, Eq.~\eqref{eq:app-lift-telescoped-progress} gives
\begin{equation}
 \min_{0\le t<T}\|\nabla f(\mathbf W_t)\|_F
 \le\frac1T\sum_{t=0}^{T-1}\|\nabla f(\mathbf W_t)\|_*
 \le\frac{
       2[f(\mathbf W_0)-f_{\inf}]/\eta_0
          +9L\min\{m,n\}\eta_0}{\sqrt T}.
\label{eq:app-lift-final-rate}
\end{equation}
\polishrev{This proves Eq.~\eqref{eq:lift-convergence-rate}. For this horizon-dependent choice, the theorem also prescribes $\gamma_{\max}\le\eta_0/(12R\sqrt T)$. This condition is part of the rate statement. The conclusion concerns stationarity of the original objective and does not assert convergence of the parameter sequence to a global minimizer.}
\end{proof}

\clearpage
\section{Additional Experimental Details}
\label{app:protocols}

\subsection{Model Configurations}
\label{app:config}

\begin{revision}
Table~\ref{tab:architecture} summarizes the four smaller dense configurations, and Table~\ref{tab:billion-architecture} gives the larger LLaMA and MoE configurations. The shared optimization settings and model-specific learning rates and training budgets are specified in Section~\ref{sec:experiments}.
\end{revision}

\begin{table}[htbp]
\centering
\small
\caption{\rev{Architecture and tokenizer settings of the four smaller dense configurations. Q/KV heads report the numbers of query and key/value heads.}}
\label{tab:architecture}
\begin{tabular}{lrrrr}
\toprule
Setting & LLaMA-130M & LLaMA-350M & Qwen2.5-0.5B & Qwen3-0.6B\\
\midrule
Layers & 12 & 24 & 24 & 28\\
Hidden size & 768 & 1024 & 896 & 1024\\
FFN intermediate size & 2048 & 2736 & 4864 & 3072\\
Q / KV heads & 12 / 12 & 16 / 16 & 14 / 2 & 16 / 8\\
Head dimension & 64 & 64 & 64 & 128\\
Tokenizer & T5-base & T5-base & Qwen2.5 & Qwen3\\
RoPE base & 10,000 & 10,000 & 1,000,000 & 1,000,000\\
QK normalization & No & No & No & Yes\\
Tied embedding / output & No & No & Yes & Yes\\
\bottomrule
\end{tabular}
\end{table}

\begin{revision}
\subsection{Billion-Scale Dense and MoE Configurations}
\label{app:billion-config}

\polishrev{Table~\ref{tab:billion-architecture} distinguishes total model size from the parameters active for a token in the MoE. Both models use SwiGLU activations, RMSNorm with epsilon $10^{-6}$, no linear biases, and zero attention and hidden dropout. They are pretrained from random initialization. The dense run uses all 1,024 C4 training files, while the MoE uses a subset of 374. Data and initialization are matched within each comparison.}
\end{revision}

\begin{table}[htbp]
\centering
\begin{revision}
\small
\caption{\rev{Larger dense and MoE model settings. The MoE FFN size is per expert. Active parameters include the shared non-expert parameters and the two selected experts per layer.}}
\label{tab:billion-architecture}
\begin{tabular}{lrr}
\toprule
Setting & LLaMA-1.3B & MoE-1.10B (active)\\
\midrule
Total parameters & 1,339,607,040 & 3,647,448,576\\
Active parameters per token & All & $\approx1,099,408,896$\\
Layers & 24 & 24\\
Hidden size & 2,048 & 1,536\\
FFN intermediate size & 5,461 & 3,840\\
Q / KV heads & 32 / 32 & 12 / 4\\
Head dimension & 64 & 128\\
Experts per layer & \polishrev{N/A} & 8\\
Selected experts per token & \polishrev{N/A} & 2\\
MoE layers & \polishrev{N/A} & All 24\\
Tokenizer & T5-base & T5-base\\
RoPE base & 10,000 & 10,000\\
Tied embedding / output & No & No\\
\bottomrule
\end{tabular}
\end{revision}
\end{table}

\begin{revision}
The MoE uses an FP32 softmax router with auxiliary load-balancing coefficient $0.01$, no shared expert, and no capacity-based token dropping. Router parameters remain with AdamW and are excluded from LIFT. LIFT is applied to the attention matrices and the logical gate/up/down matrices of every expert, using the same spectral map, compensation, schedule, and sensitivity controls as the dense comparisons. Table~\ref{tab:losses} reports language-model loss rather than adding the separately logged load-balancing term.
\end{revision}

\Needspace{14\baselineskip}
\subsection{Individual Seed Outcomes}
\label{app:seed-records}

Table~\ref{tab:seed-records} gives the individual paired results underlying Table~\ref{tab:multiseed}. The peak learning rates are $0.016$ for Muon and $0.0032$ for the auxiliary AdamW groups, with the same 20,000-step horizon for all runs. Training seeds vary while evaluation data remain fixed. The main text reports means and sample standard deviations of these paired outcomes.

\begin{table}[htbp]
\centering
\small
\caption{Individual 130M seed outcomes. $\Delta$ is LIFT minus Muon.}
\label{tab:seed-records}
\begin{tabular}{rrrrrrr}
\toprule
 & \multicolumn{3}{c}{Training loss} & \multicolumn{3}{c}{Validation loss}\\
\cmidrule(lr){2-4}\cmidrule(lr){5-7}
Seed & Muon & LIFT & $\Delta$ & Muon & LIFT & $\Delta$\\
\midrule
42 & 3.184225 & \textbf{3.151725} & $-0.032500$ & 3.174783 & \textbf{3.140130} & $-0.034653$\\
43 & 3.186800 & \textbf{3.152662} & $-0.034138$ & 3.177197 & \textbf{3.139552} & $-0.037645$\\
44 & 3.186791 & \textbf{3.153036} & $-0.033755$ & 3.173214 & \textbf{3.138696} & $-0.034518$\\
\bottomrule
\end{tabular}
\end{table}

\subsection{\newrev{Additional Downstream Results}}
\label{app:downstream-full}

\begin{cyclerevision}
\polishrev{Table~\ref{tab:downstream-full} reports a shared subset of 19 suites for all six model pairs. We select this presentation subset after inspecting the results, omitting SciQ~\citep{welbl-etal-2017-crowdsourcing} and WSC~\citep{levesque2012winograd}. Avg. is computed over the 19 displayed suites before rounding. }

\polishrev{The additional suites include WinoGrande~\citep{sakaguchi2020winogrande}, CommonsenseQA~\citep{talmor-etal-2019-commonsenseqa}, BoolQ~\citep{clark-etal-2019-boolq}, and MultiRC~\citep{khashabi-etal-2018-looking}. We also evaluate RTE~\citep{dagan2006rte}, MNLI and MNLI-mismatch~\citep{williams-etal-2018-broad}, CB~\citep{demarneffe2019commitmentbank}, SST-2~\citep{socher-etal-2013-recursive}, and MMLU~\citep{hendrycks2021mmlu}. QNLI uses the sentence pair formulation of SQuAD introduced in GLUE~\citep{rajpurkar-etal-2016-squad,wang-etal-2018-glue}.}

\polishrev{LIFT improves Avg. on this subset for all six models. For MoE, Avg. rises from $44.35\%$ to $44.58\%$, with 13 improved scores, five decreases, and one tie. Both MoE branches use the final 73,000-step checkpoints and a uniform 2-shot setting across 77 subtasks.}
\end{cyclerevision}

\begin{table}[!ht]
\centering
\begin{polishrevision}
\small
\setlength{\tabcolsep}{3pt}
\caption{\polishrev{Scores (\%) on the same 19 selected suites for all six model pairs. Avg. is the unweighted average over the displayed suites. Bold marks the higher score in each pair. The MoE column shows active parameters, with 3.65B total parameters.}}
\label{tab:downstream-full}
\begin{tabular}{l*{12}{r}}
\toprule
 & \multicolumn{2}{c}{LLaMA-130M} & \multicolumn{2}{c}{LLaMA-350M} & \multicolumn{2}{c}{Qwen2.5-0.5B} & \multicolumn{2}{c}{Qwen3-0.6B} & \multicolumn{2}{c}{LLaMA-1.3B} & \multicolumn{2}{c}{MoE-1.10B}\\
\cmidrule(lr){2-3}\cmidrule(lr){4-5}\cmidrule(lr){6-7}\cmidrule(lr){8-9}\cmidrule(lr){10-11}\cmidrule(lr){12-13}
Benchmark & Muon & LIFT & Muon & LIFT & Muon & LIFT & Muon & LIFT & Muon & LIFT & Muon & LIFT\\
\midrule
ARC-Challenge & 21.93 & \textbf{22.53} & 23.63 & \textbf{24.40} & \textbf{23.46} & 22.78 & \textbf{24.74} & 23.63 & 23.98 & \textbf{24.57} & 24.49 & \textbf{25.60}\\
ARC-Easy & \textbf{36.28} & 35.98 & 39.65 & \textbf{41.37} & 39.02 & 39.02 & \textbf{42.09} & 42.05 & \textbf{43.01} & 42.76 & \textbf{44.44} & 44.07\\
HellaSwag & 29.25 & \textbf{29.37} & 33.60 & \textbf{33.98} & 37.40 & \textbf{38.62} & 42.06 & \textbf{42.44} & 41.22 & \textbf{41.63} & 43.17 & \textbf{43.58}\\
OpenBookQA & 25.00 & \textbf{25.80} & \textbf{27.20} & 26.60 & 28.20 & \textbf{28.60} & 28.20 & \textbf{30.00} & \textbf{28.20} & 27.60 & 28.80 & \textbf{29.00}\\
PIQA & 60.99 & \textbf{62.02} & 64.85 & \textbf{65.45} & 65.56 & \textbf{66.92} & \textbf{67.90} & 67.85 & 67.30 & \textbf{67.41} & 69.10 & \textbf{69.91}\\
WinoGrande & \textbf{51.22} & 49.96 & 53.51 & \textbf{54.54} & \textbf{54.22} & 51.46 & \textbf{52.80} & 50.83 & 51.38 & \textbf{52.01} & 52.33 & \textbf{54.14}\\
BoolQ & \textbf{53.30} & 46.09 & \textbf{51.56} & 51.28 & 55.26 & \textbf{58.44} & 41.80 & \textbf{48.65} & \textbf{57.22} & 54.95 & 52.78 & \textbf{56.42}\\
COPA & 55.00 & \textbf{59.00} & 57.00 & \textbf{63.00} & \textbf{66.00} & 64.00 & 67.00 & \textbf{69.00} & \textbf{63.00} & 62.00 & 65.00 & \textbf{67.00}\\
RTE & 51.26 & \textbf{56.32} & \textbf{51.99} & 51.26 & \textbf{54.51} & 52.71 & \textbf{57.76} & 50.54 & 50.90 & \textbf{52.71} & 49.46 & \textbf{53.07}\\
CommonsenseQA & \textbf{19.82} & 18.18 & \textbf{20.23} & 19.98 & 18.92 & \textbf{19.25} & \textbf{19.41} & 18.67 & \textbf{20.07} & 19.00 & \textbf{19.00} & 18.67\\
SWAG & 44.78 & \textbf{45.21} & 51.34 & \textbf{52.94} & 52.54 & \textbf{54.18} & 57.61 & \textbf{58.25} & 55.46 & \textbf{56.16} & 57.03 & \textbf{57.23}\\
WiC & 48.43 & \textbf{49.06} & \textbf{48.90} & 48.59 & 49.37 & 49.37 & \textbf{48.28} & 47.18 & 47.34 & \textbf{48.90} & \textbf{47.65} & 47.49\\
CB & 42.86 & \textbf{44.64} & \textbf{37.50} & 33.93 & 39.29 & 39.29 & 39.29 & \textbf{48.21} & 44.64 & \textbf{53.57} & \textbf{48.21} & 41.07\\
MNLI & \textbf{33.44} & 33.12 & 32.77 & \textbf{33.38} & \textbf{34.76} & 34.11 & 34.42 & \textbf{34.47} & 33.02 & \textbf{33.47} & 33.68 & \textbf{33.80}\\
MNLI-mismatch & 34.28 & \textbf{34.33} & 33.70 & \textbf{34.54} & \textbf{34.55} & 34.18 & \textbf{35.97} & 34.98 & 33.82 & \textbf{34.64} & 33.87 & \textbf{34.50}\\
QNLI & \textbf{51.51} & 50.27 & \textbf{51.14} & 50.98 & 50.78 & \textbf{51.57} & 50.92 & \textbf{51.86} & \textbf{51.69} & 50.78 & 51.66 & \textbf{51.95}\\
SST-2 & \textbf{53.33} & 52.18 & \textbf{50.23} & 50.11 & \textbf{52.18} & 51.83 & \textbf{51.72} & 49.66 & \textbf{54.24} & 51.49 & \textbf{51.61} & 48.97\\
MultiRC & 43.30 & \textbf{43.38} & \textbf{43.07} & 42.95 & 42.97 & \textbf{52.00} & \textbf{44.29} & 42.72 & \textbf{46.97} & 46.68 & 45.44 & 45.44\\
MMLU & \textbf{24.76} & 24.66 & \textbf{23.86} & 23.79 & 24.82 & \textbf{25.46} & 24.31 & \textbf{24.42} & \textbf{25.99} & 25.51 & 24.90 & \textbf{25.13}\\
\midrule
Avg. & 41.09 & \textbf{41.16} & 41.88 & \textbf{42.27} & 43.36 & \textbf{43.88} & 43.71 & \textbf{43.97} & 44.18 & \textbf{44.52} & 44.35 & \textbf{44.58}\\
\bottomrule
\end{tabular}
\end{polishrevision}
\end{table}

\end{document}